\documentclass{article}

\usepackage[main, final]{neurips_2026}

\usepackage[utf8]{inputenc}
\usepackage[T1]{fontenc}
\usepackage{booktabs}
\usepackage{amsfonts,amsmath,amssymb,amsthm}
\usepackage{nicefrac}
\usepackage{xcolor}
\usepackage{graphicx}
\usepackage{multirow}
\usepackage{bm}
\usepackage{algorithm}
\usepackage{algpseudocode}
\usepackage{subcaption}
\usepackage{pifont}
\usepackage{makecell}
\usepackage{arydshln}
\usepackage{placeins}
\usepackage{url}
\usepackage{hyperref}
\hypersetup{pdftitle={Trajectory-Consistent Dropout for Uncertainty Decomposition in Hamiltonian Neural Networks},
  pdfauthor={Yuki Tachibana, Stephen J. Roberts}}

\newcommand{\pp}{\mathbf{p}}
\newcommand{\qq}{\mathbf{q}}
\newcommand{\mask}{m}
\newcommand{\Masks}{M}
\newcommand{\epi}{\mathrm{epi}}
\newcommand{\alea}{\mathrm{alea}}
\newcommand{\Var}{\mathrm{Var}}
\newcommand{\E}{\mathbb{E}}
\newcommand{\DT}{\Delta t}
\newcommand{\gctrl}{g}

\newtheorem{corollary}{Corollary}
\theoremstyle{remark}
\newtheorem{remark}{Remark}

\title{Trajectory-Consistent Dropout for Uncertainty Decomposition in Hamiltonian Neural Networks}

\author{%
  Yuki Tachibana \\
  Department of Engineering Science \\
  University of Oxford \\
  OXFIDA Ltd \\
  Oxford, United Kingdom \\
  \texttt{yuki.tachibana@jesus.ox.ac.uk}
  \And
  Stephen J. Roberts \\
  Department of Engineering Science \\
  University of Oxford \\
  Oxford, United Kingdom \\
  \texttt{stephen.roberts@eng.ox.ac.uk}
}

\begin{document}
\maketitle

\begin{abstract}
Hamiltonian Neural Networks (HNNs) produce stable long-horizon rollouts
by integrating a learned Hamiltonian with a symplectic scheme. Monte
Carlo dropout (Fresh-mask MC) conflicts with this per-trajectory
interpretation because resampling the dropout mask inside a leapfrog
integrator means successive sub-steps follow different subnetworks, so a
single MC rollout no longer corresponds to any one sampled Hamiltonian.
We propose \emph{trajectory-consistent dropout}, implemented as
\emph{Fixed-mask MC}, where each stochastic rollout selects one mask
from a finite bank and reuses it across the full integration path. This
restores a coherent per-rollout Hamiltonian sample and makes uncertainty
decomposition operational. Crossing the mask axis with an
initial-condition ensemble separates epistemic uncertainty, the model's
own, from aleatoric uncertainty, the sensitivity to the initial state.
Experiments on classical dynamical systems show three benefits. First,
sampled trajectories conserve energy better over long horizons, with
1.9--4.7 times less physical energy drift than fresh-mask rollouts.
Second, the method achieves a better aleatoric-epistemic decomposition.
Fixed-mask MC recovers the initial-condition noise closest to its true
scale and has the best likelihood at that scale, whereas fresh-mask
baselines fit a larger noise scale that absorbs model error into the
aleatoric term. Third, because model error stays on the epistemic axis,
epistemic uncertainty responds to distribution shift. Out of
distribution on a coupled pendulum, the epistemic share of predictive
variance rises by 0.32 for Fixed-mask MC but by only 0.03 for
Fresh-mask MC, whose epistemic variance is about 19 times smaller. On a
transverse-field Ising model the decomposition carries over to latent
quantum dynamics, while predictive gains remain system-dependent.
Fixed-mask MC thus gives trajectory-consistent, physically interpretable
uncertainty from a single training run.
\end{abstract}

\section{Introduction}
\label{sec:intro}

Hamiltonian Neural Networks~\citep{greydanus2019} parametrise the
Hamiltonian $H_\theta(\pp,\qq)$ and integrate Hamilton's equations over
momentum $\pp$ and position $\qq$, encoding energy conservation as a hard
inductive bias. Compared with unconstrained dynamics models, this bias
improves long-horizon prediction in conservative systems because rollouts
are bounded, reversible, and physically consistent by construction. For
scientific simulation, engineering design, and risk modelling, however,
rollout accuracy is not enough. Downstream decisions also require
\emph{calibrated uncertainty}, including the distinction between
uncertainty about the learned dynamics and sensitivity to an imprecise
initial state. This is critical outside of the training regime, where a
reliable indication of model ignorance is desired.

\paragraph{Why the decomposition matters in practice.}
Uncertainty quantification supports risk assessment, reliability, and
safety decisions in many applications of ML~\citep{nemani2023uqtutorial},
yet a single predictive variance only says that a forecast is uncertain.
It does not explain \emph{why}, and therefore does not provide guidance on
specific areas of improvement. When uncertainty traces back to noisy or
incomplete knowledge of the current state, the response is better
sensing, filtering, or state estimation. When instead it reflects the
model's ignorance about operating conditions it was never trained on,
sharper sensing of the current state cannot fix the problem, and the
appropriate responses are to collect training data in the unfamiliar
regime, revise the model, or abstain from action until confidence is
restored
\citep{kapteyn2022digitaltwins,dechant2014seasonal,michelmore2020autonomous,nguyen2019epistemic,nguyen2022uncertainty}.
For example, consider a satellite whose trajectory is forecast by a
learned surrogate of its orbital dynamics. If the forecast becomes
unreliable, a useful uncertainty estimate should help distinguish whether
the issue is imprecise knowledge of the current position and velocity (a
state-estimation problem) or the spacecraft having entered a perturbation
regime absent from training (a model-coverage problem). This is exactly
the distinction our decomposition targets for Hamiltonian systems,
separating what we do not know about \emph{which state the system is in}
from what we do not know about \emph{how it evolves}.

\paragraph{Conflict with standard dropout.}
Monte Carlo dropout~\citep{gal2016dropout} is the standard single-model
recipe for uncertainty in neural networks, as it requires no extra
parameters, uses a single training pass, and has a well-defined
variational interpretation. Plugging it into an HNN, however, creates a
modelling mismatch that is easy to miss. A leapfrog integrator is
symplectic \emph{for a fixed Hamiltonian}. If the dropout mask is
resampled at every integrator sub-step, each step evaluates a different
Hamiltonian $H_{\mask_t}$. The composite map is still symplectic, but
it no longer discretises any single $H$. Per-step energy errors no longer
share one modified Hamiltonian around which to cancel. Drift can
accumulate with rollout length, and the physics prior that motivated the
HNN is weakened. The controlled
experiments in Section~\ref{sec:expt} test whether this modelling
failure also appears in MSE, uncertainty scoring, calibration, and
energy or norm drift.

\begin{figure}[t]
\centering
\includegraphics[width=\textwidth]{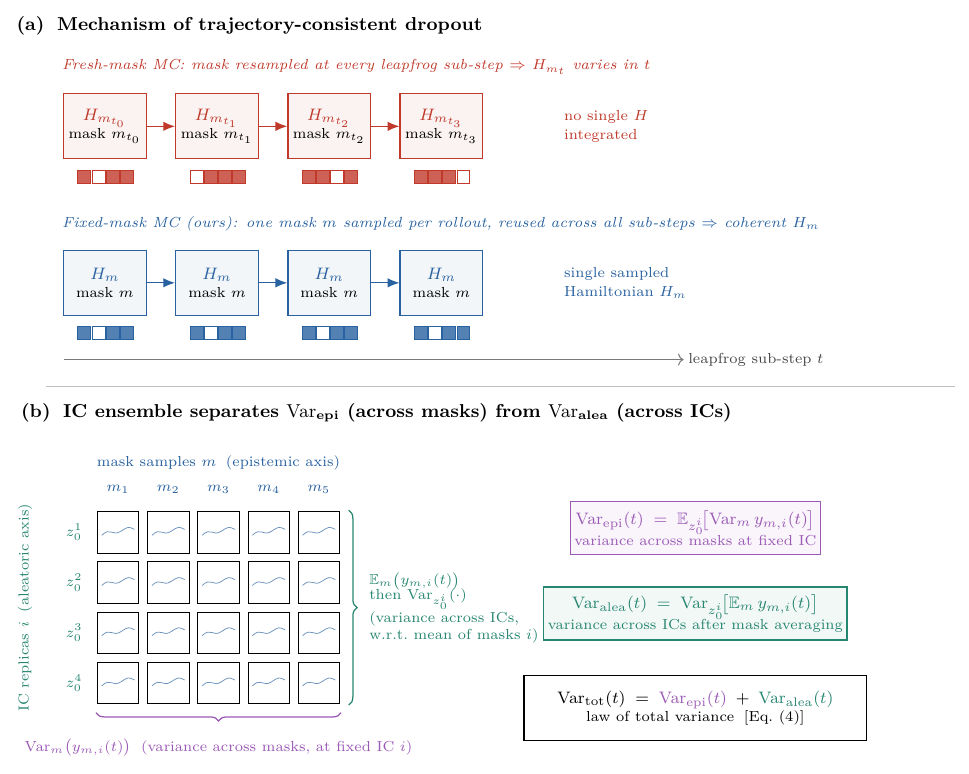}
\caption{Mechanism of trajectory-consistent dropout. Fresh-mask
MC dropout changes the mask inside a rollout, so the
integrator no longer follows a single sampled Hamiltonian. Fixed-mask
dropout samples one mask per rollout, producing a coherent
sampled-Hamiltonian trajectory. The bottom panel shows how the initial
condition (IC) ensemble separates epistemic variance $\Var_\epi$ (across
masks at fixed initial condition) from aleatoric variance $\Var_\alea$
(across initial conditions after mask averaging). See
Equation~\eqref{eq:totalvar}.}
\label{fig:hero}
\end{figure}

\paragraph{Trajectory-consistent dropout.}
We call the resulting construction \emph{trajectory-consistent
dropout}, and report it as Fixed-mask MC in the experiments. Fixing the
dropout mask for an entire rollout makes each stochastic sample a
coherent Hamiltonian system under the integrator assumptions stated in
Corollary~\ref{prop:per-mask}. Figure~\ref{fig:hero} illustrates the
mechanism. Predictive uncertainty then arises from an ensemble over
coherent sampled rollouts rather than from step-wise noise injected into
a single trajectory.

This masking rule is related to locked or variational dropout in
sequence models~\citep{gal2016rnn,merity2018regularizing} and to finite-mask ensemble methods
such as Masksembles~\citep{durasov2021masksembles} and Controlled
Dropout~\citep{hasan2023controlled}. The contribution is not the
fixed mask alone, but the Hamiltonian rollout contract. In a symplectic
integration loop, holding the stochastic realisation fixed is what lets a
sample retain the semantics of one coherent Hamiltonian trajectory.
We therefore frame the contribution as diagnosing an overlooked
incompatibility between per-evaluation dropout and geometric
integration. Section~\ref{sec:related} sets out how this differs from
locked dropout.

\paragraph{Uncertainty should respond to physics.}
Because each mask's rollout is conditionally deterministic given an
initial condition, we can construct an IC noise ensemble with $N$
perturbed initial conditions and $\Masks$ masks per initial condition.
Without IC replicas, rollout variance would conflate mask disagreement
with sensitivity to the starting state. The IC ensemble lets us hold the
starting state fixed while varying the mask, and vice versa. The law of
total variance then separates $\Var_\epi$, the mask
disagreement at a fixed initial condition, from $\Var_\alea$, the
sensitivity of the mean prediction to initial-condition perturbations.
This decomposition addresses a question that fresh-mask dropout answers
less cleanly. Does the model-sample component increase when test-time
physics moves away from the training support? Fresh-mask dropout can
still be decomposed over rollout randomness and IC perturbations, but
its stochastic axis is not a coherent Hamiltonian sample. The
Coupled Pendulum stress test in
Section~\ref{sec:coupled-pendulum-experiment} answers it for both
contracts at matched dropout rate and rollout horizon. Out of
distribution the epistemic share of predictive variance rises by $0.32$
under fixed masks but by only $0.03$ under fresh masks, which attribute
model error to the initial-condition axis and keep about $19\times$ less
variance on the model axis.

The value of this construction is the combination, not either axis
alone. A finite mask bank gives a reusable model-uncertainty axis, and
the IC ensemble gives a reusable state-preparation axis. When the same
mask is held fixed for the whole rollout, the tensor retains the
structure ``which Hamiltonian sample?'' crossed with ``which initial
condition?''. This makes the IC-vs-model split a practical
axis-specific estimator rather than a retrospective explanation.

\paragraph{Contributions.}
First, we introduce Fixed-mask MC for HNN rollouts. A finite mask bank
is sampled once and each trajectory reuses one mask at every leapfrog
sub-step, giving a per-mask Hamiltonian interpretation under the
separable-integrator assumptions of Corollary~\ref{prop:per-mask}.
Second, crossing this mask axis with an initial-condition (IC) ensemble
yields the IC-vs-model decomposition in Equation~\eqref{eq:totalvar}.
Third, we evaluate the contract across a controlled complexity ladder\footnote{Code to reproduce all tables and figures: \url{https://github.com/yukitachibana-eth/hnn-trajectory-dropout}.},
with ten training seeds per single-model method and likelihoods reported both under a
fitted and under the true initial-condition noise scale.
Coupled Pendulum provides the main physics-distance OOD evidence,
Spring Chain tests structured pairwise interactions, and TFIM probes a
harder latent quantum setting. Deep Ensembles remain compute-heavy
accuracy references. Fixed-mask MC provides the single-training-run
mechanism for trajectory-consistent uncertainty.
Finally, an exploratory hidden-parameter benchmark
(Appendix~\ref{app:hidden-param-detection}) shows that per-mask energy
drift flags a hidden mass-ratio shift from short observed prefixes,
whereas predictive variance detects it only weakly under either scheme.

\section{Background}
\label{sec:bg}

\paragraph{Hamiltonian neural networks.}
A separable Hamiltonian system has state $z=(\pp,\qq)\in\mathbb{R}^{2d}$
and satisfies
\begin{equation}
H(\pp,\qq) = T(\pp) + V(\qq),
\qquad
\dot{\pp} = -\nabla_\qq H, \quad \dot{\qq} = \nabla_\pp H.
\label{eq:hamilton}
\end{equation}
An HNN parametrises $H_\theta$ with a neural network and integrates
\eqref{eq:hamilton} with a symplectic scheme. For the formal
symplecticity statement, we use the standard separable
St\"ormer--Verlet (leapfrog) integrator
\begin{equation}
\pp_{1/2} = \pp - \tfrac{\DT}{2}\nabla_\qq H(\pp,\qq),\quad
\qq' = \qq + \DT\,\nabla_\pp H(\pp_{1/2},\qq),\quad
\pp' = \pp_{1/2} - \tfrac{\DT}{2}\nabla_\qq H(\pp_{1/2},\qq').
\label{eq:leapfrog}
\end{equation}

\paragraph{MC dropout as a Bayesian approximation.}
\citet{gal2016dropout} show that a neural network with dropout and
$L_2$ regularisation approximates a variational posterior over
weights, and that predictive uncertainty can be recovered by averaging
forward passes with fresh Bernoulli masks. Concrete
dropout~\citep{gal2017concrete} makes the drop probability learnable,
and Variational dropout~\citep{kingma2015variational,
molchanov2017variational} adds Gaussian noise to the weights directly.
All three families resample the injected noise at every forward pass in
their original formulations.

\paragraph{Fixed-mask and Fresh-mask MC.}
We compare two ways of using dropout masks inside a rollout. Write
$H(z;b)$ for the network Hamiltonian under dropout mask $b$.
\emph{Fresh-mask MC} draws a new dropout mask at every Hamiltonian
evaluation. \emph{Fixed-mask MC} draws
one mask $b^{(m)}$ from a finite bank for each rollout and reuses it
at every leapfrog sub-step, so the stochastic sample is the mask index
$m$, resampled only across rollouts.

\paragraph{Why dropout and leapfrog conflict.}
For separable Hamiltonians, leapfrog is a symplectic composition of
canonical subflows. Standard backward-error analysis then gives
near-conservation of a modified Hamiltonian over bounded time intervals
under the usual smoothness and step-size assumptions. Let $H_k$ denote
the Hamiltonian evaluated at sub-step $k$ of one rollout. The two mask
contracts differ only in this sequence:
\begin{equation}
\begin{aligned}
&\text{Fresh-mask MC:} && H_k(z)=H(z;b_k),
&& b_k\ \text{drawn anew at every sub-step } k,\\
&\text{Fixed-mask MC:} && H_k(z)=H(z;b^{(m)}),
&& \text{the same mask for all } k.
\end{aligned}
\label{eq:mask-contrast}
\end{equation}
Under fixed masks the rollout discretises one time-independent
Hamiltonian, and Corollary~\ref{prop:per-mask} applies. Under fresh
masks every sub-step is still the exact flow of a separable masked
Hamiltonian, so the composite map remains symplectic. What fails is the
interpretation of the whole trajectory. The generator is step-varying
and random, which breaks the time-translation symmetry behind energy
conservation, so no single modified Hamiltonian is nearly conserved and
the sampled energy can drift diffusively (stochastic heating). On the Spring Chain system
(Section~\ref{sec:mass-spring-chain-experiment}), the contrast between
Fresh-mask and Fixed-mask drift of the sampled Hamiltonian (H-drift)
is among the largest observed across systems.

\section{Related work}
\label{sec:related}

\paragraph{Structure-preserving neural dynamics.}
Hamiltonian Neural Networks (HNNs)~\citep{greydanus2019}, Symplectic
Recurrent Neural Networks~\citep{chen2020srnn},
SympNets~\citep{jin2020sympnets}, Lagrangian Neural
Networks~\citep{cranmer2020lnn}, Hamiltonian graph
networks~\citep{sanchez-gonzalez2019hogn}, and port-Hamiltonian neural
extensions~\citep{desai2021phnn} encode physical structure through
Hamiltonian or Lagrangian parametrisations, symplectic integration,
graph structure, or passivity. Adaptable HNNs~\citep{han2021adaptable}
also condition on varying system parameters. These works motivate our
backbone, but their primary objective is accurate structure-preserving
dynamics rather than uncertainty quantification that remains valid
inside a symplectic rollout. We ask a narrower question. Given a learned
Hamiltonian model with dropout-style uncertainty, how should stochastic
samples be used so that each rollout still corresponds to one coherent
Hamiltonian?

\paragraph{Dropout and ensemble uncertainty.}
MC dropout~\citep{gal2016dropout}, locked dropout for recurrent
networks~\citep{gal2016rnn}, Concrete
dropout~\citep{gal2017concrete}, and Variational
dropout~\citep{kingma2015variational,molchanov2017variational}
provide single-model uncertainty estimates by injecting mask or weight
noise. In a generic feed-forward predictor, resampling this noise at
inference is natural. In sequence models, locked
dropout~\citep{gal2016rnn,merity2018regularizing} already shows
that reusing one stochastic realisation across time can be the right
modelling choice. In a leapfrog HNN rollout, however, the consequence is
specifically Hamiltonian. Fresh masks inside the integration loop mean
that the effective Hamiltonian changes within a single trajectory.
We therefore place the fixed-mask rule in the locked-dropout family and
do not claim the masking mechanism as new. Three things differ. First,
the failure mode is geometric. Under fresh masks the leapfrog composite
no longer discretises a single Hamiltonian, so backward-error analysis
no longer supplies one nearly conserved modified energy
(Corollary~\ref{prop:per-mask}). Second, a fixed mask is a coherent
model-sample axis that can be crossed with an initial-condition
ensemble, a decomposition with no counterpart in recurrent locked
dropout. Third, the difference is measurable. Over ten seeds Fixed-mask
MC lowers H-drift relative to Fresh-mask MC by $0.153$ on the Coupled
Pendulum and $1.64$ on the Spring Chain (Holm-adjusted $p<0.05$,
Table~\ref{tab:effect-sizes-classical}). Deep
Ensembles~\citep{lakshminarayanan2017ensembles}
avoid this particular problem because each ensemble member is a
deterministic model, and they are strong accuracy and likelihood
baselines throughout our experiments. Their trade-off is cost. They
obtain uncertainty by training, storing, and evaluating multiple
independent networks. SWAG~\citep{maddox2019swag} offers a cheaper
weight-space approximation, but it does not by itself specify the
trajectory-level masking contract needed for single-Hamiltonian
rollouts.

\paragraph{Finite masks and controlled dropout.}
The closest methodological relatives are
Masksembles~\citep{durasov2021masksembles} and Controlled
Dropout~\citep{hasan2023controlled}, which introduce finite or
structured mask sets as an efficient alternative to independent
ensembles. Our distinction is not the existence of a finite mask bank
alone. The distinction is to treat the mask index as a
trajectory-level Hamiltonian sample. Once a rollout begins, the same
mask is held fixed through every leapfrog sub-step. This converts the
finite mask bank into a stable model-sample axis and makes it possible
to cross that axis with an initial-condition ensemble. The resulting
decomposition is therefore tied to a Hamiltonian trajectory
interpretation instead of only to calibrated predictive intervals.

\paragraph{Bayesian physics-informed and stochastic Hamiltonian models.}
Bayesian PINNs~\citep{yang2021bpinn} place probabilistic inference
inside physics-constrained learning, often with substantially higher
compute cost. Hamiltonian and port-Hamiltonian Gaussian
processes~\citep{beckers2022phgp,ewering2025hamiltongp,leung2025msphsgp}
and related GP formulations provide posterior uncertainty with strong
structure but inherit GP scaling constraints. Recent stochastic
port-Hamiltonian approaches, such as stochastic port-Hamiltonian neural
networks~\citep{sphnn2026}, address a different modelling
question. In those models, stochasticity is part of the physical
dynamics being learned. In contrast, our systems are deterministic
conditional on the control and initial state. The stochasticity
represents model and IC/preparation uncertainty around that deterministic
Hamiltonian rollout.

\paragraph{Calibration and graph uncertainty.}
Post-hoc calibration and graph uncertainty methods are complementary
(Appendix~\ref{app:method-related-details}, with a comparison table).

\section{Method}
\label{sec:method}

\subsection{Notation}
\label{sec:method-notation}

We write a classical phase-space state as $z=(\pp,\qq)$ and the TFIM
latent state as $z=\mathrm{concat}(q,p)$ for $\psi=q+ip$. A selected
finite-bank mask is indexed by $\mask$, and initial-condition (IC) or
state-preparation replicas are indexed by $i$. The decomposition is
operational rather than a claim of exact Bayesian identifiability.
Here, $\Var_\epi$ denotes a model-sample variance proxy across sampled
Hamiltonians, while $\Var_\alea$ denotes initial-condition,
preparation, or reconstruction sensitivity at fixed dynamics. The full
notation table and axis conventions are given in
Appendix~\ref{app:notation-ood}.

\subsection{Fixed-mask dropout}
\label{sec:fixed-mask}

At initialisation we sample a bank
$\{b^{(1)},\dots,b^{(\Masks)}\}$ of $\Masks$ Bernoulli masks per
\texttt{MaskedLinear} layer and store them as buffers. Each rollout
selects one mask index $m\in\{1,\dots,\Masks\}$ and reuses it through
all leapfrog sub-steps. The index is resampled only during training
or across MC samples. This is the modelling contract audited in
Appendix~\ref{app:protocol-lock} and detailed algorithmically in
Appendix~\ref{app:method-related-details}.

\begin{corollary}[Per-mask modified energy]
\label{prop:per-mask}
Fix a mask $b^{(m)}$ from the finite bank and define
$H_m(p,q)=H_\theta(p,q,b^{(m)})$. Assume that (A1) $H_m$ is separable,
$H_m=T_m(p)+V_m(q)$, (A2) $H_m$ is smooth, with derivatives bounded
uniformly over the bank on a compact set containing the rollout, and
(A3) the step size $\Delta t$ is below a threshold set by these bounds
and the horizon $N\Delta t$ is bounded. Then (i) because the mask is
fixed, every sub-step of the rollout evaluates the same Hamiltonian
$H_m$, (ii) the leapfrog map for this fixed $H_m$ is symplectic,
(iii) backward-error analysis~\citep{hairer2006geometric} gives a
modified Hamiltonian $\widetilde H_m=H_m+O(\Delta t^2)$, and (iv)
$\widetilde H_m$ is nearly conserved along the rollout, so
$|H_m(z_N)-H_m(z_0)|=O(\Delta t^2)$, with constants uniform over the
finite mask bank.
\end{corollary}

The proof and full assumptions are given in Appendix~\ref{app:proof}.
Corollary~\ref{prop:per-mask} is standard geometric integration applied
to one fixed parametrisation, and it holds for any fixed
parametrisation of $H_\theta$, including a deterministic HNN. Our
contribution is the contrast with fresh masks, for which step (i)
fails (Equation~\eqref{eq:mask-contrast}). The corollary does not claim
that $H_m$ is the true
physical Hamiltonian or that predictive error is small. It only states
that each stochastic sample has a coherent Hamiltonian rollout
interpretation.

\paragraph{Extensions beyond MC dropout.}
The same construction applies to other stochastic regularisers
provided the random draw is fixed per rollout. Concrete dropout
\citep{gal2017concrete} becomes trajectory-consistent by
pre-sampling $\Masks$ hard Gumbel mask realisations, and Variational
dropout \citep{kingma2015variational,molchanov2017variational} by
pre-sampling $\Masks$ realisations of the Gaussian weight noise. In both
cases the inference-time forward pass selects a single pre-drawn sample
and reuses it for the entire rollout.

\subsection{Initial-condition (IC) noise ensemble and IC-vs-model variance decomposition}
\label{sec:method-decomp}

Because each fixed-mask rollout is conditionally deterministic given
an initial condition (IC), we can draw a clean variance decomposition.
For each test initial condition $z_0$, we construct $N$ perturbed
state-preparation replicas $z_0^{(i)}$ and launch
Algorithm~\ref{alg:rollout} from each. Classical systems use Gaussian
phase-space perturbations, while TFIM uses the latent wavefunction
perturbation described in Appendix~\ref{app:tfim-ic-ensemble}. The law
of total variance then
gives
\begin{equation}
\begin{aligned}
\Var_{\text{total}}(t)
&=\underbrace{\E_{z_0^{(i)}}\Var_\mask[y_{\mask,i}(t)]}_{\Var_\epi(t)}
+\underbrace{\Var_{z_0^{(i)}}\E_\mask[y_{\mask,i}(t)]}_{\Var_\alea(t)},\qquad \Var_{\text{total}}=\langle \Var_{\text{total}}(t)\rangle_{t,d},\\
\Var_\epi&=\langle \Var_\epi(t)\rangle_{t,d},\qquad
\Var_\alea=\langle \Var_\alea(t)\rangle_{t,d},\qquad
\alpha:= \frac{\Var_\epi}{\Var_{\text{total}}}.
\end{aligned}
\label{eq:totalvar}
\end{equation}
Here $\langle\cdot\rangle_{t,d}$ denotes averaging over the evaluation
time grid and state dimensions. Thus the decomposition is pointwise in
time, while the reported $\Var_\epi$, $\Var_\alea$,
$\Var_{\text{total}}$, and $\alpha$ in tables and figures are
trajectory-level summaries.
The $\Var_\epi$ term measures disagreement among masks while holding the
initial condition fixed. We interpret it as a model-sample variance
proxy rather than as an exact posterior epistemic term. The
$\Var_\alea$ term measures sensitivity to initial-condition
perturbation while holding the effective dynamics fixed. In this paper,
``aleatoric'' therefore means state-preparation or reconstruction
sensitivity rather than generic observation noise. Thus larger $\alpha$
means that a larger share of predictive variance is model-sample driven.
Fresh-mask MC also permits a formal
law-of-total-variance decomposition over rollout randomness and IC
perturbations. Its stochastic rollout axis, however, does not correspond
to coherent sampled Hamiltonians, because masks are resampled within the
rollout and couple effects inside every integrator call.

The practical point is that the decomposition is read from crossed
mask and initial-condition axes rather than from a flattened pool of
rollouts. Fixed masks make the model-sample index stable for an entire
trajectory, so averaging over masks estimates dynamics uncertainty and
averaging over initial-condition replicas estimates state-preparation
sensitivity. Appendix~\ref{app:notation-ood} gives the full
axis-preserving reduction used for implementation and TFIM regrouping.

We report IC-ensemble likelihoods under two conventions. In the fitted
convention the IC-noise scale $\hat\sigma$ is inferred on validation
data. In the true-scale convention it is fixed at the data-generating
value $\sigma=0.1$, adding the $\mathcal{N}(0,0.1^2)$
measurement-noise term ($\epsilon=0.10$ for TFIM, without that term). Because a fitted
scale can absorb model error into the aleatoric term, we report
$\hat\sigma$ next to every likelihood.
Appendix~\ref{app:ic-noise-scale-inference} details both conventions.

\section{Experiments}
\label{sec:expt}

\subsection{Controlled complexity ladder}

The experiments form a controlled complexity ladder. Coupled Pendulum
is the cleanest OOD setting because the Hamiltonian depends on one
interpretable control, the mass ratio $r=m_2/m_1$. Spring Chain adds
pairwise interactions through a stiffness/connectivity matrix $K$
(connection-matrix backbone shared by all methods,
Appendix~\ref{sec:method-arch}), making it a structured stress test rather than a one-dimensional
physics-distance claim. TFIM then moves to latent quantum wavefunction
dynamics, with $\psi=q+ip$ and transverse-field control $\gctrl$, to
test whether the same mask-vs-IC decomposition remains auditable in a
harder dynamical system.

\paragraph{Methods and metrics.}
Baselines include a deterministic HNN, a five-member Deep Ensemble,
Fresh-mask MC (Section~\ref{sec:bg}), Concrete
dropout, and Variational dropout. Deep Ensembles are
treated as expensive reference rows rather than as the primary
single-model competitor. Fresh-mask MC is the primary comparator
because per-evaluation resampling is the default behaviour of
off-the-shelf MC-dropout implementations, and hence the failure mode
we diagnose. The comparison is controlled. On each system, every
single-model arm shares the architecture, dropout rate, integrator, data
and training budget, and each model is evaluated with the masks it was
trained with. Concrete
dropout~\citep{gal2017concrete}, Variational
dropout~\citep{kingma2015variational,molchanov2017variational} and Deep
Ensembles~\citep{lakshminarayanan2017ensembles} widen the comparison.
Our central claim is that the mask contract changes
trajectory-level behaviour within MC dropout, the most widely used
single-model uncertainty family. Every single-model arm is trained with ten
seeds (42--51). Table~\ref{tab:main} reports means and Table~\ref{tab:main-full} mean $\pm$ sd. Bold indicates
the best stochastic single-model arm in a column when its paired tests,
all of which involve Fixed-mask MC, are significant. We compare Fixed-mask MC with each other
stochastic single-model arm by paired effect sizes with 95\% percentile bootstrap
confidence intervals, and test them with two-sided paired $t$-tests,
Holm-corrected within three predefined families per system
(Tables~\ref{tab:effect-sizes-classical} and~\ref{tab:effect-sizes-tfim},
protocol in Appendix~\ref{app:protocol-lock}). ``Significantly''
refers to these tests at Holm-adjusted $p<0.05$ unless stated otherwise. Likelihoods follow
Section~\ref{sec:method-decomp}. Sample counts are matched across the stochastic
arms of a system (Appendix~\ref{app:protocol-lock}). We use MSE for
mean squared trajectory-state error over the evaluated rollout. We report
$\Var_\epi$, $\Var_\alea$, and the epistemic fraction $\alpha$ defined
in Equation~\eqref{eq:totalvar}. These are
trajectory-level summaries, the pointwise variances averaged over
rollout time ($t\ge1$) and state dimensions before forming $\alpha$.
Thus high $\alpha$ means that predictive variance is driven more by
mask/model uncertainty than by initial-condition sensitivity.

\subsection{Main quantitative comparison}
\label{sec:expt-main}

Table~\ref{tab:main} summarises the controlled runs for the two
classical systems. Fixed-mask MC is competitive with other single-model
stochastic baselines, but we do not claim a universal advantage on every
predictive metric. On both systems, Fixed-mask MC has a significantly
lower drift of its own sampled Hamiltonian (H-drift) than each other
stochastic method, at the level of the deterministic network ($0.00432$
vs.\ $0.00428$ on the Coupled Pendulum, $0.108$ vs.\ $0.106$ on the
Spring Chain, against $0.157$ and $1.751$ for Fresh-mask MC). On the
Spring Chain it also has a significantly lower OOD MSE ($4.010$) than each
other stochastic method. On the Coupled Pendulum its OOD MSE ($1.032$)
is on par with Concrete ($1.026$) and Fresh-mask MC ($1.097$)
(Table~\ref{tab:effect-sizes-classical}). Fixed
masks matter because they preserve a trajectory-level Hamiltonian
interpretation and enable the decomposition, even when predictive
advantages are system- and metric-dependent.

\paragraph{Fitted IC noise absorbs model error.} The data carry IC noise
$\sigma=0.1$, whereas the IC-ensemble likelihood fits $\hat\sigma$ on
validation data. Fixed-mask MC fits the scale closest to the truth
($\hat\sigma=0.250$ on the Coupled Pendulum, $0.130$ on the Spring
Chain). Fresh-mask MC fits $0.331$ and $0.483$, and the deterministic, Concrete and Variational
models fit $0.252$--$0.351$. On these systems an inflated $\hat\sigma$ lets the aleatoric
(IC) term absorb model error. Under the fitted convention Fixed-mask MC is
still significantly better in $8$ of the $12$ paired NLL comparisons
(Table~\ref{tab:effect-sizes-classical}), but the fresh-mask baselines attribute
almost all predictive variance to the initial state (OOD
$\alpha=0.0326$ and $0.0464$ for Fresh-mask MC, $0.0448$ and
$0.0661$ for Concrete). This is why Fresh-mask MC has a significantly
lower Spring Chain OOD G-NLL under $\hat\sigma$ than Fixed-mask MC
($4.779$ vs.\ $11.78$). At the true $\sigma=0.1$ the ranking reverses.
Fixed-mask MC has a significantly lower ID and OOD G-NLL than each
other stochastic method on both
systems ($0.477$/$4.739$ on the Coupled Pendulum and $0.974$/$11.55$ on
the Spring Chain, against $1.064$/$14.45$ and $5.221$/$33.84$ for
Fresh-mask MC, Table~\ref{tab:effect-sizes-classical}).

\begin{table}[t]
\centering
\small
\setlength{\tabcolsep}{3pt}
\caption{Main comparison on the Coupled Pendulum and the Spring Chain. G-NLL is the Gaussian NLL of the IC $\times$ mask ensemble under two IC-noise conventions, where $\hat\sigma$ is the IC-noise scale fitted per run on validation data, and $\sigma$=0.1 fixes it at the data's true value and adds the $\mathcal{N}(0,0.1^2)$ measurement-noise term. H-drift is the drift of the model's own sampled Hamiltonian along the rollout (a self-consistency measure, not physical energy, with physical drift in Table~\ref{tab:long-horizon-energy}). Cov90 errors are in Table~\ref{tab:ic-noise-conventions}.}
\label{tab:main}
\begin{tabular}{lccccccccc}
\toprule
 & \multicolumn{2}{c}{MSE} &  & \multicolumn{2}{c}{G-NLL ($\hat\sigma$)} & \multicolumn{2}{c}{G-NLL ($\sigma$=0.1)} &  &  \\
\cmidrule(lr){2-3}
\cmidrule(lr){5-6}
\cmidrule(lr){7-8}
Method & ID & OOD & $\hat\sigma$ & ID & OOD & ID & OOD & OOD $\alpha$ & H-drift \\
\midrule
\multicolumn{10}{l}{\emph{Coupled pendulum}} \\
Fresh-mask MC & 0.117 & 1.097 & 0.331 & 0.274 & 3.298 & 1.064 & 14.45 & 0.0326 & 0.157 \\
Concrete & 0.115 & 1.026 & 0.294 & 0.267 & 3.837 & 1.091 & 13.35 & 0.0448 & 0.124 \\
Variational & 0.209 & 1.111 & 0.351 & 0.517 & 2.871 & 1.340 & 7.770 & 0.213 & 0.530 \\
Fixed-mask MC & 0.113 & 1.032 & 0.250 & \textbf{0.224} & 2.774 & \textbf{0.477} & \textbf{4.739} & 0.524 & \textbf{0.00432} \\
\noalign{\vskip 2.5pt}\hdashline[1pt/1pt]\noalign{\vskip 2.5pt}
\textit{Deterministic} & 0.119 & 1.189 & 0.290 & 0.273 & 4.255 & 1.332 & 20.08 & n/a & 0.00428 \\
\textit{Deep ens. $\times$5} & 0.115 & 1.036 & 0.291 & 0.261 & 2.948 & 1.083 & 8.106 & 0.461 & 0.00431 \\
\midrule
\multicolumn{10}{l}{\emph{Spring chain}} \\
Fresh-mask MC & 0.654 & 4.424 & 0.483 & 0.980 & \textbf{4.779} & 5.221 & 33.84 & 0.0464 & 1.751 \\
Concrete & 0.667 & 4.370 & 0.252 & 1.729 & 15.38 & 5.013 & 40.45 & 0.0661 & 1.732 \\
Variational & 1.721 & 4.430 & 0.310 & 1.776 & 7.711 & 3.878 & 17.42 & 0.426 & 4.111 \\
Fixed-mask MC & \textbf{0.613} & \textbf{4.010} & 0.130 & 0.989 & 11.78 & \textbf{0.974} & \textbf{11.55} & 0.833 & \textbf{0.108} \\
\noalign{\vskip 2.5pt}\hdashline[1pt/1pt]\noalign{\vskip 2.5pt}
\textit{Deterministic} & 0.529 & 4.441 & 0.253 & 1.370 & 18.64 & 5.055 & 66.14 & n/a & 0.106 \\
\textit{Deep ens. $\times$5} & 0.538 & 4.105 & 0.216 & 1.576 & 17.24 & 3.812 & 35.62 & 0.271 & 0.106 \\
\bottomrule
\end{tabular}%
\end{table}

\subsection{Coupled Pendulum OOD decomposition}
\label{sec:coupled-pendulum-experiment}

The Coupled Pendulum is the paper's principal evidence because it has
a physically interpretable OOD axis. The mass ratio $r=m_2/m_1$ is
swept beyond the training interval, and the question is whether the
uncertainty decomposition changes in the right direction. In
distribution, uncertainty should be dominated by initial-condition
sensitivity. Better state preparation or measurement would reduce the
uncertainty. As the mass ratio moves away from the training physics,
uncertainty should shift toward the epistemic axis because the learned
Hamiltonian itself is being queried outside its support.

\begin{figure}[t]
\centering
\includegraphics[width=0.98\textwidth]{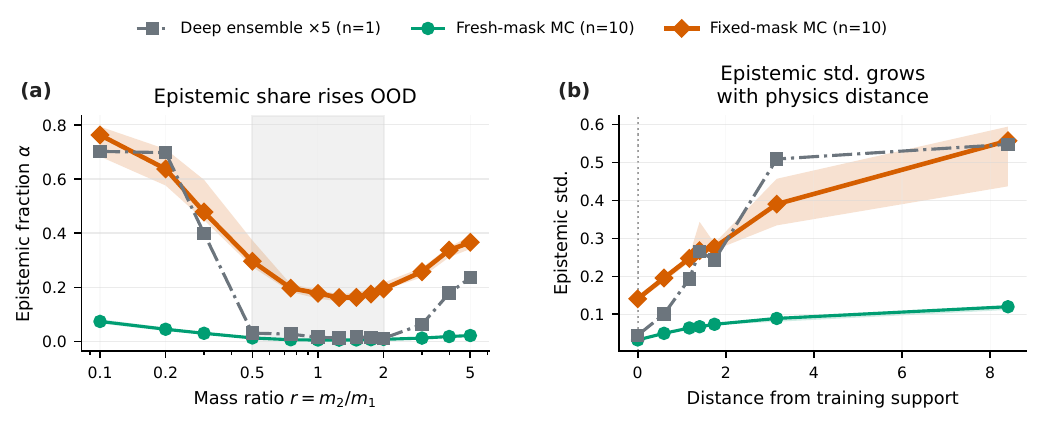}
\caption{Main Coupled Pendulum OOD evidence. The left panel shows the
epistemic fraction
$\alpha$ (Equation~\eqref{eq:totalvar}) over the mass-ratio sweep, and
the right panel shows epistemic standard deviation versus distance from
the training support. The shaded band marks the training support in
mass ratio. Fixed-mask MC gives a stronger single-model epistemic OOD
response than Fresh-mask MC. Deep Ensemble is included as a compute-heavy
reference curve.}
\label{fig:coupled-pendulum-ood}
\end{figure}

Figure~\ref{fig:coupled-pendulum-ood} gives the main OOD decomposition
evidence. The
$\alpha$ panel asks whether the epistemic share increases OOD, and the
physics-distance panel asks whether absolute epistemic uncertainty grows
with distance from the training support. Fixed-mask MC carries about
$19\times$ more variance on the mask axis than Fresh-mask MC, both in
distribution ($\Var_\epi=0.0203$ vs.\ $0.00108$) and OOD ($0.119$ vs.\
$0.00637$, Tables~\ref{tab:decomp} and~\ref{tab:effect-sizes-classical}), while retaining
competitive MSE and H-drift in Table~\ref{tab:main}. Its epistemic
fraction rises from $0.203$ to $0.524$ ($+32.1$ percentage points),
against $0.00753$ to $0.0326$ ($+2.5$) for Fresh-mask MC.
The sharper rise reflects the attribution. Fresh masks absorb model
error into the IC term (fitted $\hat\sigma=0.331$ vs.\ $0.250$), which
holds their $\alpha$ near zero, and the likelihood at the true
$\sigma=0.1$ favours Fixed-mask MC (Appendix~\ref{app:decomp}).

\subsection{Spring Chain structured stress test}
\label{sec:mass-spring-chain-experiment}

Spring Chain is the intermediate complexity step. It tests whether the
decomposition remains informative when the OOD shift changes pairwise
interactions rather than a single scalar mass ratio. Fixed-mask MC gives
the strongest conservation profile among the stochastic methods in Table~\ref{tab:main} and remains
competitive on OOD MSE. Over $1000$-step rollouts, the per-rollout
physical energy error of Fresh-mask MC grows to $4.71\times$ (in
distribution) and $3.46\times$ (OOD) that of Fixed-mask MC, and to
$1.94\times$ and $1.88\times$ on the Coupled Pendulum
(Appendix~\ref{app:energy}). The appendix OOD diagnostic further shows that
epistemic variance is sensitive to support shifts and grows with
distance from the training support. This evidence is less clean than the
Coupled Pendulum result, because a scalar stiffness proxy cannot fully
capture topology-dependent changes in the Hamiltonian mode structure.
Still, it supports the method on a structured interacting system rather
than serving only as a negative boundary case.

\subsection{TFIM latent quantum dynamics}
\label{sec:tfim-experiment}

TFIM tests whether the same mask-vs-state-preparation decomposition can
be applied to latent wavefunction dynamics. The model operates on
$z=\mathrm{concat}(q,p)$ for $\psi=q+ip$, with $\gctrl=h/J$ supplied as
an external control. We treat this as a supporting diagnostic, not as
central evidence for fixed-mask dominance. Appendix~\ref{app:tfim-ic-ensemble}
defines the TFIM version of the IC ensemble.

\begin{figure}[t]
\centering
\includegraphics[width=0.98\textwidth]{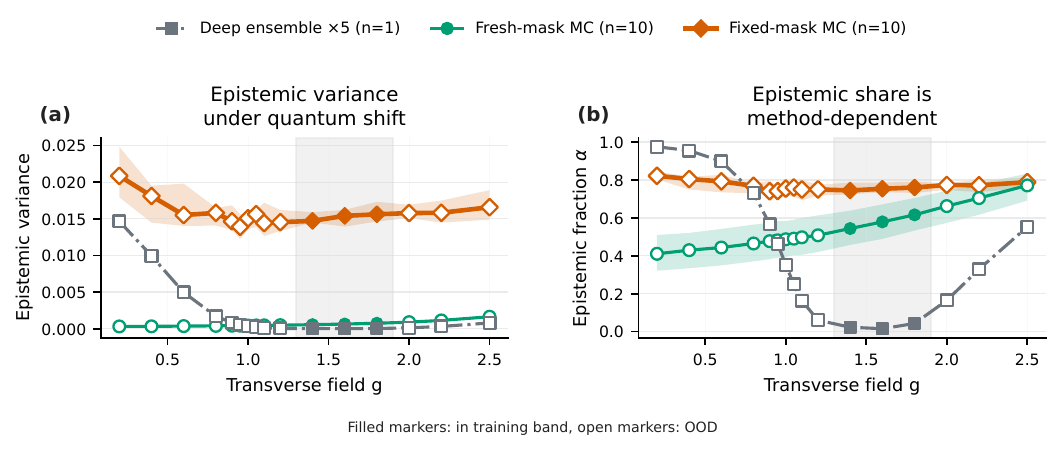}
\caption{TFIM latent-dynamics stress test. The shaded region marks
the training band, filled markers denote in-band controls, and open
markers denote OOD controls. Fixed-mask MC has the largest epistemic
variance and highest average epistemic fraction $\alpha$ in this diagnostic,
showing that the axis-preserving decomposition transfers to latent quantum
dynamics. The same experiment also illustrates the limitation. Fixed-mask
MC is not the universal winner on point prediction or conservation
metrics in this more complex system.}
\label{fig:tfim-nested}
\end{figure}

Figure~\ref{fig:tfim-nested} shows that the mask-vs-IC decomposition
remains visible in a harder latent system. It also states the main
limitation. The quantitative TFIM table is not a fixed-mask performance
win. At the true $\epsilon=0.10$, however, Fixed-mask MC has a
significantly lower OOD G-NLL ($-1.250$ vs.\ $3.343$ for Fresh-mask
MC) and OOD coverage error than each other stochastic arm
(Tables~\ref{tab:tfim-noise-conventions} and~\ref{tab:effect-sizes-tfim}).
Fixed-mask dropout provides trajectory-consistent decomposition,
not a guarantee of best predictive performance on every Hamiltonian
system.

\paragraph{Appendix material.}
The detailed Coupled Pendulum OOD table, full decomposition table,
TFIM quantitative table, efficiency table, Spring Chain OOD plots, and
additional ablations are reported in Appendix~\ref{app:additional-experiments},
Appendix~\ref{app:decomp}, and Appendix~\ref{app:energy}.

\section{Discussion}
\label{sec:discuss}
\paragraph{Relationship to Deep Ensembles.}
A Deep Ensemble produces independently learned Hamiltonians and is a
strong accuracy reference. Its training, storage, and evaluation costs
scale with the number of members. Fixed-mask dropout keeps training and
storage single-model while paying mainly for additional inference
samples. Appendix~\ref{app:efficiency-cost-profile}
(Table~\ref{tab:efficiency}) reports this cost profile. Its crossed
mask and initial-condition axes also make the law-of-total-variance
split a direct tensor reduction rather than a post-hoc aggregate
statistic.

\paragraph{Decision value and a rule of thumb.}
The two axes call for different actions. Large or growing $\Var_\epi$
signals that the model is queried where it has not learned the
dynamics, so the response is to collect data in that regime, revise
the model, or abstain. Large $\Var_\alea$ signals sensitivity to the
initial state, so the response is better sensing or state estimation.
As a rule of thumb, hold the mask fixed for any quantity read along a
trajectory, such as energy drift or per-rollout scores, because
only then does each sample follow one
Hamiltonian. At equal $\Masks$ this needs the same number of rollouts
and network evaluations as fresh-mask sampling. We have not
validated a closed-loop decision policy built on this split.

\paragraph{Limitations and broader impacts.}
Corollary~\ref{prop:per-mask} covers conservative, separable systems
integrated with leapfrog only. Likelihood rankings depend on the
IC-noise convention. On the Coupled Pendulum the physical-energy benefit appears only at long horizons.
The controlled, low-dimensional systems omit trajectory noise,
partial observability, forcing and model mismatch. The split is a
diagnostic next to validation, not a safety guarantee.
Appendix~\ref{app:limitations} gives the full limitations, dissipative
systems, structured OOD distances, invariant architectures and broader
impacts.

\section{Conclusion}
\label{sec:conc}
Fresh-mask MC weakens the trajectory-level Hamiltonian semantics of HNNs by resampling dropout masks inside the integrator, whereas Fixed-mask MC samples one mask per rollout and reuses it at every leapfrog sub-step so that each stochastic trajectory follows a single masked Hamiltonian $H_m$. On both classical systems Fixed-mask MC fits the initial-condition noise closest to its true scale and gives the best likelihood at that scale, whereas the fresh-mask baselines reach competitive fitted-scale likelihood by inflating $\hat\sigma$ and attributing model error to the initial state. The held-out mass-ratio study shows that fixed masks keep model uncertainty on the model axis, where fresh masks count it as initial-state noise, and over long rollouts each sampled trajectory keeps its physical energy far better than under Fresh-mask MC. Spring Chain extends this decomposition to structured pairwise interactions, while TFIM shows that predictive gains remain system-dependent in harder latent dynamics. Fixed-mask MC is therefore a practical single-training-run route to trajectory-consistent uncertainty estimates whose IC-vs-model split can guide whether to improve state estimation, collect new training data, revise the model, or abstain.

\begin{ack}
YT's DPhil is funded by OXFIDA Ltd, which covers tuition fees; YT is also
affiliated with OXFIDA Ltd. We thank Juliusz Ziomek, Masaki Adachi and Masahiro Fujisawa for helpful
discussions and feedback on earlier drafts, and the anonymous reviewers for
their comments. Experiments were run on NVIDIA RTX
A6000 GPUs provided by the Machine Learning Research Group, University of
Oxford.
\end{ack}
\bibliographystyle{plainnat}
\bibliography{references}

\appendix
\FloatBarrier
\section{Proof of Corollary~\ref{prop:per-mask}}
\label{app:proof}

For completeness, we state the assumptions used by
Corollary~\ref{prop:per-mask}. Let
$H_m(p,q) := H_\theta(p,q,b^{(m)})$ for a fixed mask $b^{(m)}$ in the
finite bank $\mathcal{B}=\{b^{(1)},\dots,b^{(\Masks)}\}$. Assume:
\begin{itemize}
  \item[\textup{(A1)}] \textbf{Separability.}
    $H_m(p,q)=T_m(p)+V_m(q)$ for every
    $m\in\{1,\dots,\Masks\}$.
  \item[\textup{(A2)}] \textbf{Smoothness on a compact domain.}
    There exists a compact set
    $\Omega\subset\mathbb{R}^{2d}$ containing the numerical rollout
    such that $H_m\in C^{\infty}(\Omega)$ with
    \[
      \sup_{m\le \Masks}\,\sup_{|\alpha|\le k}
      \bigl\|\partial^{\alpha} H_m\bigr\|_{L^{\infty}(\Omega)}
      \,\le\, C_{\Omega},
    \]
    for some $k\ge 4$ sufficient for the $O(\Delta t^{2})$
    truncation of the modified Hamiltonian.
  \item[\textup{(A3)}] \textbf{Step-size and horizon conditions}
    \citep{hairer2006geometric}. The St\"ormer--Verlet step size
    satisfies $\Delta t\le h_{0}$ with
    $h_{0}\,\|\nabla^{2} H_m\|_{L^{\infty}(\Omega)}<c_{0}$ for the
    universal constant $c_{0}$ of symplectic backward-error analysis,
    and the rollout horizon obeys $N\Delta t\le T_{\max}$ with the numerical
    trajectory remaining in $\Omega$.
\end{itemize}

Given a fixed binary mask $b^{(m)}\in\mathcal{B}$, the functions
$T_m$ and $V_m$ in
$H_m(\pp,\qq)=T_m(\pp)+V_m(\qq)$ are fixed smooth scalar
functions on the rollout domain. The St\"ormer--Verlet step in
Equation~\eqref{eq:leapfrog}, with $H=H_m$, is the composition of
the exact canonical subflows generated by $T_m$ and $V_m$.
Each subflow preserves the canonical symplectic form, and therefore the
composition has Jacobian $J$ satisfying $J^\top\mathbb{J} J=\mathbb{J}$ for the canonical symplectic matrix $\mathbb{J}$. This is
the symplecticity statement. Determinant one or volume preservation
alone would not be sufficient.

Backward-error analysis (see Chapter IX of
\citet{hairer2006geometric}) then yields a modified Hamiltonian
$\tilde H_m = H_m + \DT^2 H_2 + \DT^4 H_4 + \cdots$ that the
numerical trajectory conserves in the sense of an asymptotic series over
bounded time intervals under the usual smoothness and step-size
assumptions. The learned masked-Hamiltonian error is therefore
$|H_m(z_N) - H_m(z_0)| = O(\DT^2)$ over $N\DT\le T_{\max}$, with
constants that depend on derivative norms of $H_m$ and are uniform
over the finite mask bank when those norms are uniformly bounded. This
is a conditional statement. Once the mask is fixed, the sampled neural
Hamiltonian defines the vector field being integrated. The argument does
not require the sampled Hamiltonian to equal the ground-truth physical
Hamiltonian, and it does not make a prediction-error claim.

When the mask is resampled at every step, the step-wise Hamiltonian
$H_{m_t}$ varies with $t$. Each step is still symplectic, so the
composite map is symplectic, but no single $\tilde H$ is conserved
by the numerical trajectory. The modified-Hamiltonian argument breaks
because the backward-error expansion assumes a single smooth vector
field over the rollout. The issue is therefore not merely a larger
variance estimate. The stochastic sample no longer has the interpretation
of one Hamiltonian trajectory.

\begin{remark}[Scope and necessity]
\label{rem:scope}
\mbox{}
\begin{itemize}
  \item \emph{What Corollary~\ref{prop:per-mask} claims.}
    Each stochastic sample is a well-posed Hamiltonian rollout,
    a trajectory of one coherent sampled dynamics under a symplectic
    integrator with controlled $O(\Delta t^{2})$ energy error.
  \item \emph{What it does not claim.}
    Corollary~\ref{prop:per-mask} does not assert that $H_m$
    approximates the true physical Hamiltonian, nor that the predictive
    error of the rollout is small.
  \item \emph{Necessity of fixed masks.}
    If the mask is resampled at any sub-step of the rollout, the
    effective generator becomes step-dependent,
    $H_{m_{0}},H_{m_{1}},\dots,H_{m_{N-1}}$, and the conclusions above
    fail. The composite map remains symplectic but is not the
    discretisation of any single sampled Hamiltonian, and the
    modified-Hamiltonian argument no longer applies.
\end{itemize}
\end{remark}

\FloatBarrier
\section{Extended discussion, limitations and broader impacts}
\label{app:limitations}

\paragraph{Conservative-system assumption.}
Corollary~\ref{prop:per-mask} assumes a fixed separable Hamiltonian and
St\"ormer--Verlet integration. Dissipative, forced or controlled
systems require port-Hamiltonian extensions~\citep{desai2021phnn}. The
fixed-mask idea still transfers as a trajectory-consistency principle,
but the formal symplecticity statement must be replaced by the
appropriate passivity or conservation law. We do not derive a passivity
guarantee for fixed masks. This is future work.

\paragraph{System-dependent OOD distance.}
Spring Chain shows both the promise and the difficulty of structured
OOD evaluation. Epistemic variance responds to support shifts and grows
with pooled physics distance, but a scalar stiffness proxy averages over
topology changes that alter the Hamiltonian mode structure. The
practical recommendation is to select the stochastic family and OOD
distance per system while preferring fixed masks when per-trajectory
consistency or IC-vs-model decomposition is required.

\paragraph{Invariant architectures and norm drift.}
The TFIM norm drift does not originate in the dropout scheme. The
deterministic HNN, which has no masks, also drifts in norm ($0.0123$,
Table~\ref{tab:tfim-main}), because the MLP backbone does not preserve
the norm by construction. The masks change only the size of the drift.
Fixed-mask sampling is complementary to norm-preserving or equivariant
architectures. With the mask fixed, such a network still defines one
Hamiltonian per rollout while keeping its invariant, so the
IC-vs-model decomposition applies unchanged. To keep
equivariance, the mask must be tied across symmetry-related channels.
An untied mask breaks the symmetry of each sampled subnetwork. This is
a design hypothesis that still needs empirical checks.

\paragraph{Limitations and broader impacts.}
Inference cost scales with the number of retained mask samples, as
shown by the $M=100$ and $M=200$ efficiency rows. The formal
symplecticity statement assumes a separable Hamiltonian. We also do not
prove that finite-mask dropout converges to the MC dropout variational
approximation as $\Masks\to\infty$. The paper instead gives empirical
evidence that finite mask banks are sufficient for the reported
decompositions. Likelihood rankings depend on the IC-noise convention,
so we report both conventions and $\hat\sigma$ itself. A better estimate of the IC noise
would move the fitted-scale likelihood towards the true-scale one, where
Fixed-mask MC has the lowest NLL of every stochastic method on both
classical systems. On the Coupled
Pendulum the physical-energy benefit of fixed masks appears only at long horizons
(Appendix~\ref{app:energy}).
The systems are controlled simulations chosen to isolate the mechanism.
State uncertainty enters the decomposition only through the initial
condition, and the per-frame measurement noise on the classical
targets enters only the likelihood. We do not model measurement or
process noise along the trajectory, partial observability, external
forcing, or structural model mismatch (a true system outside the
learned Hamiltonian class). Each adds uncertainty that the two-axis
split does not separate. The systems are also low-dimensional (at most
$32$ state dimensions). Growth of the state space and Monte Carlo error
are separate questions. The mask count is a sampling question
(Table~\ref{tab:mask-bank-size}), while the behaviour of the
decomposition in high-dimensional or macroscopic systems is untested,
and we make no claim there. As for broader impacts, the method targets
scientific and engineering surrogates.

\FloatBarrier
\section{Method and related-work details}
\label{app:method-related-details}

\begin{algorithm}[h]
\caption{Fixed-mask HNN rollout.}
\label{alg:rollout}
\begin{algorithmic}[1]
\Require HNN $H_\theta$ with mask bank
$\{b^{(1)},\dots,b^{(\Masks)}\}$, initial state
$z_0=(\pp_0,\qq_0)$, step size $\DT$, number of steps $N$, sample
count $M_\mathrm{eval}\leq\Masks$.
\For{$\mask = 1,\dots,M_\mathrm{eval}$}
\State Activate mask $\mask$ in every \texttt{MaskedLinear} layer.
\State $(\pp,\qq)\gets(\pp_0,\qq_0)$.
\For{$t = 1,\dots,N$}
\State $\pp_{1/2}\gets \pp - \tfrac{\DT}{2}\nabla_\qq
H_\theta(\pp,\qq,b^{(\mask)})$
\State $\qq' \gets \qq + \DT\,\nabla_\pp H_\theta(\pp_{1/2},\qq,b^{(\mask)})$
\State $\pp' \gets \pp_{1/2} - \tfrac{\DT}{2}\nabla_\qq
H_\theta(\pp_{1/2},\qq',b^{(\mask)})$
\State $(\pp,\qq)\gets(\pp',\qq')$
\EndFor
\State Store trajectory $z^{(\mask)}_{0:N}$.
\EndFor
\State \Return ensemble $\{z^{(\mask)}_{0:N}\}_{\mask=1}^{M_\mathrm{eval}}$.
\end{algorithmic}
\end{algorithm}

\begin{table}[h]
\centering \small
\setlength{\tabcolsep}{3pt}
\caption{Comparison with related uncertainty families. The target niche
is the combination of single-model cost, trajectory-level Hamiltonian
interpretation, and an explicit initial-condition-vs-model decomposition axis.}
\label{tab:related}
\begin{tabular}{p{0.24\linewidth}p{0.11\linewidth}p{0.14\linewidth}p{0.16\linewidth}p{0.13\linewidth}p{0.12\linewidth}}
\toprule
Method & Single model
& Fixed rollout sample
& Hamiltonian interpretation
& IC/model split
& Physics OOD \\
\midrule
MC dropout~\citep{gal2016dropout}
& \ding{51} & \ding{55} & \ding{55} & partial & \ding{55} \\
Concrete dropout~\citep{gal2017concrete}
& \ding{51} & \ding{55} & \ding{55} & partial & \ding{55} \\
Variational dropout~\citep{kingma2015variational,molchanov2017variational}
& \ding{51} & \ding{55} & \ding{55} & partial & \ding{55} \\
Deep Ensembles~\citep{lakshminarayanan2017ensembles}
& \ding{55} & \ding{51} & \ding{51} & aggregate & partial \\
Masksembles~\citep{durasov2021masksembles}
& \ding{51} & partial & \ding{55} & partial & \ding{55} \\
Controlled Dropout~\citep{hasan2023controlled}
& \ding{51} & partial & \ding{55} & partial & \ding{55} \\
Bayesian PINNs~\citep{yang2021bpinn}
& \ding{55} & \ding{51} & PDE-specific & \ding{51} & partial \\
Hamiltonian/Port-Hamiltonian GP~\citep{beckers2022phgp,ewering2025hamiltongp,leung2025msphsgp}
& \ding{55} & \ding{51} & \ding{51} & GP-native & partial \\
Stochastic port-Hamiltonian models~\citep{sphnn2026}
& varies & \ding{51} & \ding{51} & physical noise & partial \\
\midrule
Fixed-mask dropout (ours)
& \ding{51} & \ding{51} & \ding{51} & \ding{51} & \ding{51} \\
\bottomrule
\end{tabular}
\end{table}

\paragraph{Calibration and graph uncertainty.}
Post-hoc calibration methods~\citep{guo2017temperature,kuleshov2018quantile}
and graph and GP-based uncertainty methods~\citep{hasanzadeh2020bgnn,wilson2016dkl} are
complementary to our approach. Calibration can improve interval
coverage after predictions are generated, and graph UQ can be combined
with structured simulators. Neither addresses the issue studied here,
which is to preserve a coherent sampled Hamiltonian across the numerical
integration path while keeping model and IC/preparation uncertainty
separable. Table~\ref{tab:related} gives a compact
comparison.

\subsection{Supporting architecture with a connection matrix}
\label{sec:method-arch}

For the Spring Chain we use a connection-matrix architecture
\begin{equation}
H(\pp,\qq,K) = T(\pp) + \!\!\!\sum_{(i,j)\in\mathrm{edges}(K)}\!\!\!
V_\theta(q_i,\,q_j,\,k_{ij}),
\label{eq:separablehnn}
\end{equation}
where $K$ is a sparse spring-stiffness matrix and $V_\theta$ has input
dimension three. The architecture is chain-length agnostic. A model
trained on $N{=}4$ masses can be evaluated on larger $N$ by applying
the same edge network to additional edges. Fixed-mask dropout is
orthogonal to this architectural choice, and all methods compared on
a given system share the same backbone.

\FloatBarrier
\section{Notation, uncertainty axes, and OOD definitions}
\label{app:notation-ood}

This appendix records the detailed notation and distance definitions
used by the main text.

\subsection{Notation and uncertainty axes}
\label{app:axis-notation}

We write a phase-space state as $z=(\pp,\qq)$ for the classical
systems and use $z=\mathrm{concat}(q,p)$ for the TFIM latent state. A
system-level control variable is denoted by $c$. It is the mass ratio $r$ in
the Coupled Pendulum, the stiffness/topology pair $(k,c)$ in the Spring
Chain, and the transverse field $\gctrl$ in TFIM. The finite mask bank
has $\Masks$ entries and a selected mask index is denoted by $\mask$.
Initial-condition or preparation replicas are indexed by $i$, and
latent/bootstrap replicas inside a given intended initial condition are
indexed by $l$.

The terminology is operational. We use \emph{epistemic} uncertainty for
variation across sampled Hamiltonians, represented by the mask/model
axis $\mask$. We use \emph{aleatoric} uncertainty for variation induced
by the initial-condition, preparation, or reconstruction ensemble,
represented by the initial-condition (IC) axis $i$ and, in TFIM, the
latent/bootstrap axis $l$. Thus ``aleatoric'' means
initial-condition/preparation uncertainty in this paper rather than
direct observation noise on every coordinate.

\begin{table}[h]
\centering \small
\caption{Notation used for stochastic and physical axes. The central
decomposition requires the model-sample axis and the
initial-condition/preparation axis to remain separately identifiable
through the rollout.}
\label{tab:notation}
\begin{tabular}{l>{\raggedright\arraybackslash}p{0.5\linewidth}>{\raggedright\arraybackslash}p{0.32\linewidth}}
\toprule
Symbol & Meaning & Typical role \\
\midrule
$\mask$ & mask/model sample index & epistemic axis \\
$\Masks$ & finite mask-bank size & number of sampled Hamiltonians \\
$i$ & intended initial condition or initial-condition perturbation index & initial-condition/preparation axis \\
$l$ & latent/bootstrap replica index & TFIM reconstruction axis \\
$t$ & time index & rollout horizon \\
$r$ & Coupled Pendulum mass ratio $m_2/m_1$ & OOD control \\
$(k,c)$ & spring stiffness and topology/stratum & structured OOD proxy \\
$\gctrl$ & TFIM transverse field $h/J$ & OOD control \\
$\Var_\epi$ & variance across mask/model samples & model uncertainty \\
$\Var_\alea$ & variance across initial-condition/preparation samples & initial-condition uncertainty \\
$\alpha$ & $\Var_\epi/\Var_{\mathrm{total}}$ & epistemic fraction \\
\bottomrule
\end{tabular}
\end{table}

\begin{algorithm}[h]
\caption{Axis-preserving uncertainty decomposition.}
\label{alg:decomposition}
\begin{algorithmic}[1]
\Require Predictions $y_{\mask,i,l}(t)$ with mask/model index $\mask$,
intended initial-condition index $i$, optional latent/bootstrap index
$l$, and time index $t$.
\State Preserve the mask axis through the full rollout. Do not flatten
$\mask$ into the initial-condition or time axis.
\State Preserve initial-condition/preparation replicas as a separate
axis. In TFIM, regroup flat samples to $(i,l)$ using metadata before
reductions.
\State Estimate model uncertainty by variance over $\mask$ at fixed
initial-condition/preparation sample, then average over
initial-condition/preparation samples.
\State Estimate initial-condition/preparation uncertainty by variance
over initial-condition/preparation samples after averaging over
$\mask$.
\State Report $\Var_\epi$, $\Var_\alea$, and
$\alpha$ (Equation~\eqref{eq:totalvar}) with the aggregation axes
listed in the table or appendix.
\end{algorithmic}
\end{algorithm}

\subsection{Formal OOD definitions}
\label{app:ood-formal}

For all experiments, in-distribution means that the system-level
control variable lies inside the support used for training and model
selection. OOD evaluation changes that control while leaving the
evaluation horizon, mask rule, checkpoint-selection rule, and metric
definitions unchanged.

\paragraph{Coupled Pendulum.}
The control is the mass ratio $r=m_2/m_1$. The in-distribution set is
$\mathcal{R}_{\mathrm{ID}}=[0.5,2.0]$. A rollout is OOD when
$r\notin\mathcal{R}_{\mathrm{ID}}$, and its physics distance is
\[
d_{\mathrm{phys}}^{\mathrm{DP}}(r)
= \sqrt{C_{\mathrm{kin}}\left(1/r-1/r^\star\right)^2
+ C_{\mathrm{force}}\left(r-r^\star\right)^2},
\]
where $r^\star$ is the point of $\mathcal{R}_{\mathrm{ID}}$ closest to
$r$, and $C_{\mathrm{kin}}=1.10$ and $C_{\mathrm{force}}=0.327$ are the
training-set means of $p_2^2$ and $\sin^2 q_2$. The two terms are the
root-mean-square changes in the only $r$-dependent parts of the vector
field, $\dot q_2=p_2/r$ and the gravity force $r\sin q_2$ on the second
pendulum. Therefore every in-distribution point has zero distance, while
OOD points are measured by how much their dynamics differ from those at
the nearest support boundary.

\paragraph{Spring Chain.}
The controls are the spring-stiffness parameter $k$ and the
connection-matrix family or topology stratum $c$. For each stratum, let
$\mathcal{K}_{\mathrm{ID}}(c)$ denote the training-support interval for
$k$. A rollout is OOD when either its topology stratum is held out or
$k\notin\mathcal{K}_{\mathrm{ID}}(c)$. For the plotted stiffness sweep,
the reported distance is
\[
d_{\mathrm{phys}}^{\mathrm{SC}}(k)
= s\,\min_{k^\star\in\mathcal{K}_{\mathrm{ID}}}
\left|k-k^\star\right|,
\]
with $\mathcal{K}_{\mathrm{ID}}=[1,5]$ for every stratum and $s=2.39$
the root-mean-square spring force per unit stiffness over the training
states, so that $d_{\mathrm{phys}}^{\mathrm{SC}}$ is the expected change
in spring force. This distance is a
controlled one-dimensional stiffness proxy. It is physically meaningful
for the stiffness sweep, but it is not a complete Hamiltonian distance
because topology and mode structure can change even when a scalar
stiffness distance is small. This is why the Spring Chain is treated as
a harder structured-system stress test rather than as evidence for a
universal monotone OOD-distance claim.

\paragraph{TFIM.}
The control is the transverse field $\gctrl=h/J$. The in-distribution
set is the training control set $\mathcal{G}_{\mathrm{ID}}$ or its
closed training interval when the grid is dense. A rollout is OOD when
$\gctrl\notin\mathcal{G}_{\mathrm{ID}}$. For strictly positive field
grids, the OOD distance is
\[
d_{\mathrm{phys}}^{\mathrm{TFIM}}(\gctrl)
= \min_{\gctrl^\star\in\mathcal{G}_{\mathrm{ID}}}
\left|\log(\gctrl/\gctrl^\star)\right|.
\]
If a TFIM sweep includes $\gctrl=0$, the same slot is filled by the
normalised absolute distance to the training interval instead of a
log-ratio distance. In all cases $\gctrl$ is a control parameter, not a
dynamical coordinate.

\FloatBarrier
\section{Training details and hyperparameters}
\label{app:hparams}

Unless otherwise stated, methods compared within a
system use the same data split, HNN backbone, optimiser family, and
training budget. The method-specific differences are the uncertainty
mechanism and rollout sampling convention. $T_\mathrm{train}<T_\mathrm{eval}$ because long training rollouts destabilise HNN training. The classical arms use a fixed $T_\mathrm{train}$ and TFIM a short-to-long curriculum ending at $T_\mathrm{train}=15$.
The \texttt{intsin2x} activation is
$\sigma(x)=x/2-\sin(2x)/4+x^2/2=\int_0^x(\sin^2u+u)\,du$.

\paragraph{Classical data generation.}
The Coupled Pendulum has
$H=p_1^2/2+p_2^2/(2r)+(1-\cos q_1)+r(1-\cos q_2)+(q_1-q_2)^2/2$ with
$m_1=1$. Training uses the seven mass ratios $r\in\{0.5,0.75,\ldots,2.0\}$
and OOD evaluation $r\in\{0.1,0.2,0.3,3,4,5\}$. Initial states are drawn
as $q_i\sim\mathcal{U}(-\pi/2,\pi/2)$ and $p_i\sim\mathcal{U}(-0.8,0.8)$.
The Spring Chain has $N=4$ unit masses and
$H=\sum_i p_i^2/2+\tfrac12\sum_{i<j}K_{ij}(q_i-q_j)^2+\tfrac12k(q_1^2+q_N^2)$.
Each connection matrix is one stiffness $k\sim\mathcal{U}(1,5)$ times a
random symmetric adjacency with edge probability $0.7$. Training uses
$20$ matrices with ten distinct adjacency patterns, and testing $10$
newly drawn matrices. Initial states are drawn as
$p_i,q_i\sim\mathcal{U}(-2.5,2.5)$, with both end masses starting at
rest at zero. Both systems are integrated with leapfrog at
$\Delta t=0.1$, and every stored frame, including the initial one,
carries independent $\mathcal{N}(0,0.1^2)$ measurement noise. The IC
ensemble perturbs this observed initial state
(Appendix~\ref{app:ic-noise-scale-inference}), and the $\mathcal{N}(0,0.1^2)$ term
enters only the likelihood, not the variance decomposition.

\begin{table}[t]
\centering
\small
\setlength{\tabcolsep}{2pt}
\caption{System-level training and rollout settings. Width and depth refer to the hidden network
inside the HNN backbone. All rows use the leapfrog integrator.}
\label{tab:hparams-system}
\begin{tabular}{p{0.16\linewidth}p{0.24\linewidth}p{0.27\linewidth}p{0.25\linewidth}}
\toprule
System & Backbone and split & Training settings & Evaluation settings \\
\midrule
Coupled Pendulum &
\texttt{MassRatioSimpleHNN}, conditioned on mass ratio $r=m_2/m_1$. Training covers $r\in[0.5,2.0]$ and OOD evaluates lower and higher held-out ratios. &
AdamW, learning rate $10^{-3}$, batch $128$, $600$ epochs, width $500$, depth $1$, \texttt{intsin2x} activation. &
$T_{\rm train}=10$, $T_{\rm eval}=60$, $\Delta t=0.1$. OOD uses $10$ MC samples and IC-ensemble metrics use $50$ MC samples. \\
\addlinespace
Spring Chain &
\texttt{SeparableHNN}, conditioned on connection matrix $K$. Training covers $k\in[1,5]$ over ten topologies and OOD evaluates softer and stiffer chains. &
AdamW, learning rate $10^{-3}$, batch $256$, $600$ epochs, width $400$, depth $1$, \texttt{intsin2x} activation. &
$T_{\rm train}=10$, $T_{\rm eval}=100$ for OOD metrics, $60$ for IC-ensemble NLL, $\Delta t=0.1$. Evaluation uses $50$ MC samples. \\
\addlinespace
TFIM &
\texttt{TFIMSeparableHNN}, conditioned on operator $A(g)$ and control $g$. Training covers $g\in[1.3,1.9]$ for $L=4$, with held-out controls extending to both sides of this band. &
AdamW, learning rate $10^{-3}$, batch $128$, $400$ epochs, width $100$, depth $1$, \texttt{intsin2x} activation. Horizon curriculum from $T_{\rm train}=10$ to $15$, with the full horizon in the last $100$ epochs. &
$T_{\rm train}=15$, $T_{\rm eval}=41$, $\Delta t=0.05$. State error and drift use $10$ MC samples. IC-ensemble metrics use $50$ MC samples and $20$ hidden state-preparation replicas. \\
\bottomrule
\end{tabular}
\end{table}

\begin{table}[t]
\centering
\small
\setlength{\tabcolsep}{2pt}
\caption{Method-level stochastic settings. All single-model rows use
seeds $42$--$51$ on every system, while Deep Ensemble rows use five
independently trained members.}
\label{tab:hparams-methods}
\begin{tabular}{p{0.18\linewidth}p{0.34\linewidth}p{0.20\linewidth}p{0.20\linewidth}}
\toprule
Method & Stochastic convention & Count & Seeds or members \\
\midrule
Fixed-mask MC &
Dropout probability $p=0.1$, with one finite-bank mask index fixed for each rollout. &
Mask bank $M=200$. &
Seeds $42$--$51$. \\
\addlinespace
Fresh-mask MC &
Dropout probability $p=0.1$, fresh-mask MC dropout baseline. &
Same MC sample counts as Fixed-mask MC within each system. &
Seeds $42$--$51$. \\
\addlinespace
Concrete &
Concrete dropout baseline with stochastic single-model samples. Initialised with p=0.1.&
Same MC sample counts as Fixed-mask MC within each system. &
Seeds $42$--$51$. \\
\addlinespace
Variational &
Variational dropout baseline with multiplicative weight-noise samples. Initialised with p=0.1. &
Same MC sample counts as Fixed-mask MC within each system. &
Seeds $42$--$51$. \\
\addlinespace
Deep Ensemble &
Independent deterministic HNN members. The member index supplies the model-sample axis. &
Five members. &
Members $0,\ldots,4$. \\
\addlinespace
Deterministic HNN &
No stochastic mask or weight noise. &
One model. &
Seeds $42$--$51$. \\
\bottomrule
\end{tabular}
\end{table}

For the classical systems, IC-ensemble NLL and decomposition metrics use
$20$ Gaussian phase-space replicas per initial state, with the
state-preparation noise scale inferred at evaluation as described in
Appendix~\ref{app:calibrator}. For TFIM, the nested decomposition uses
$20$ hidden state-preparation replicas per intended initial state, with
the latent wavefunction convention described in
Appendix~\ref{app:tfim-ic-ensemble}. All TFIM arms were trained for the
full $400$-epoch budget (early stopping, with a $300$-epoch minimum,
never triggered). The TFIM Variational row uses KL weight $10^{-4}$. Controlled
stochastic runs record mean per-seed runtimes of approximately
$1.5$--$2.5$ hours for Coupled Pendulum, $5$--$7$ hours for Spring Chain
and $2.1$--$2.5$ hours for TFIM,
depending on the method. Jobs
were run on shared NVIDIA RTX A6000 GPUs, so these are upper bounds. Runtimes of the
classical Deep Ensemble members were not recorded consistently, so we do not report them.

\FloatBarrier
\section{TFIM protocol details}
\label{app:tfim}

The closed-system TFIM experiment uses the one-dimensional Hamiltonian
\[
H(\gctrl)=-J\sum_i\sigma_i^z\sigma_{i+1}^z-\gctrl J\sum_i\sigma_i^x,
\]
with $J=1$ and $L=4$ throughout. The dataset is generated
by exact dense unitary evolution. For each control value $\gctrl$, the
dense Hamiltonian is built and diagonalised, the initial-state bank is
evolved on the selected time grid, and canonical latent trajectories
are stored for training.

\paragraph{State and split structure.}
Trajectories $z(t)\in\mathbb{R}^{32}$ are stored with metadata for
intended ICs, latent replicas, $\gctrl$ values, and the time grid, in
the grouped layout $(k,i,l,t,d)$, where $k$ indexes $\gctrl$, $i$ indexes intended initial
conditions, $l$ indexes latent replicas or bootstrap reconstructions,
$t$ indexes time, and $d$ is the latent dimension.

\paragraph{Uncertainty scenarios.}
Clean exact data contains no initial-condition perturbation. The
initial-state preparation setting perturbs only the
$t=0$ latent state and exact-evolves each perturbed state. The
shadow-bootstrap reconstruction setting samples random
local-Pauli measurements at $t=0$, bootstrap-resamples the shot record,
reconstructs plausible pure-state representatives, fixes gauge
deterministically, and exact-evolves each reconstruction.

\FloatBarrier
\section{Gaussian IC-ensemble NLL reporting convention}
\label{app:calibrator}

The main tables use a single likelihood convention, Gaussian NLL
computed from the initial-condition (IC) ensemble by moment matching
the predictive mean and variance. This choice is deliberately narrow.
The paper's uncertainty decomposition already crosses a mask axis with
an IC axis, so the likelihood score should be computed from the same
object rather than from a separately fitted calibration family.

Heavier-tailed and mixture predictive families answer a different question, how well a post-hoc marginal
calibrator can fit the empirical predictive samples. That comparison
can be useful for model diagnosis, but it injects calibrator-choice
noise into the result ranking. In particular, a method can look better
or worse depending on whether the diagnostic rewards Gaussian bulk
fit, tail fit, or mixture flexibility.

For this reason, Table~\ref{tab:main} and Table~\ref{tab:tfim-main}
report only IC-ensemble Gaussian NLL, both with the validation-inferred
IC-noise scale described below and with the true scale. Coverage error
under both conventions is retained as a separate interval diagnostic
(Tables~\ref{tab:ic-noise-conventions}
and~\ref{tab:tfim-noise-conventions}), and the decomposition tables report
$\Var_\epi$, $\Var_\alea$, and
$\alpha$ (Equation~\eqref{eq:totalvar}) directly. This keeps the
main evidence aligned with the modelling claim that fixed masks make the
mask and IC axes separately observable during a Hamiltonian rollout.

Table~\ref{tab:id-nll-ic-ensemble-effect} quantifies why the IC ensemble
is the appropriate in-distribution likelihood object for this paper. On
the Coupled Pendulum, Fresh-mask MC's dropout-only Gaussian NLL is very
large because mask variation alone does not represent the observation
and state-preparation spread used by the decomposition. Moment matching
the crossed IC ensemble reduces Fresh-mask MC's ID Gaussian NLL from
$104.82$ to $0.274$. Fixed-mask MC under the same IC-ensemble
convention gives the lowest ID Gaussian NLL.

\begin{table}[t]
\centering
\small
\setlength{\tabcolsep}{3pt}
\caption{Effect of using the IC ensemble for in-distribution Gaussian NLL on the Coupled Pendulum. The dropout-only row evaluates predictive variance from mask samples alone. The IC-ensemble rows use the validation-inferred IC-noise scale and moment-match the crossed IC-by-mask predictive samples used for the paper's decomposition. The reduction column is the decrease from the Fresh-mask MC dropout-only NLL. Larger reductions indicate a larger improvement.}
\label{tab:id-nll-ic-ensemble-effect}
\begin{tabular}{lcccc}
\toprule
Method & \makecell{NLL\\ convention} & ID G-NLL & \makecell{Reduction vs\\ dropout-only} & $\hat\sigma$ \\
\midrule
Fresh-mask MC (dropout-only) & dropout-only & 104.82 {\footnotesize $\pm$4.6} & n/a & n/a \\
Fresh-mask MC (IC ensemble) & IC ensemble & 0.274 {\footnotesize $\pm$0.012} & 104.55 {\footnotesize $\pm$4.6} & 0.331 {\footnotesize $\pm$0.0050} \\
Fixed-mask MC (IC ensemble) & IC ensemble & 0.224 {\footnotesize $\pm$0.011} & 104.60 {\footnotesize $\pm$4.6} & 0.250 {\footnotesize $\pm$0.0029} \\
\bottomrule
\end{tabular}%
\end{table}

\subsection{IC-ensemble construction and noise-scale inference}
\label{app:ic-noise-scale-inference}

All reported IC-ensemble NLLs use the same outer evaluation structure for
the Coupled Pendulum, Spring Chain, and TFIM experiments. For each
evaluation case, we construct an $N\times M$ predictive tensor. The
$N$ axis contains perturbed initial conditions and represents
state-preparation sensitivity. The $M$ axis contains stochastic model
samples and represents model-sample uncertainty. The model-sample axis is
the mask index for Fixed-mask MC, the dropout sample index for the other
stochastic single-model baselines, and the ensemble-member index for Deep
Ensemble where that reference is reported.

\paragraph{Classical IC replicas.}
For the two classical systems, the state is a phase-space vector
$z=(p,q)\in\mathbb{R}^{2d}$. The IC ensemble is formed by perturbing this
observed initial state,
\[
  z_0^{(i)} = z_0 + \epsilon_i,
  \qquad
  \epsilon_i \sim \mathcal{N}(0,\sigma_{\mathrm{IC}}^2 I),
  \qquad i=1,\ldots,N .
\]
This models repeated noisy measurements or state estimates of the same
underlying classical state. In the reported tables, the scalar
perturbation scale is inferred from validation data as described below.

\paragraph{Inferring the IC-noise scale.}
The perturbation scale $\sigma_{\mathrm{IC}}$ is inferred on validation
data rather than fixed by hand. For each evaluated classical run, a
bounded one-dimensional search chooses the value of
$\sigma_{\mathrm{IC}}$ that minimises the IC-ensemble Gaussian NLL on the
validation split. The selected scale is then held fixed for the reported
in-distribution and OOD evaluations.

\paragraph{Two conventions.}
A fitted scale can absorb model error. If the mean rollout is biased, a
larger $\hat\sigma$ widens the predictive distribution and lowers the
NLL, at the price of attributing model error to the initial state. We
therefore also report every likelihood and coverage with $\sigma$ fixed
at the data-generating value $0.1$, adding the $\mathcal{N}(0,0.1^2)$
per-frame measurement noise to the predictive samples
(Table~\ref{tab:ic-noise-conventions}). At the
true scale Fixed-mask MC has a significantly lower G-NLL and Cov90
error than each other stochastic arm in every column, whereas under the
fitted scale Fresh-mask MC has a significantly lower Spring Chain Cov90
error and OOD G-NLL than Fixed-mask MC
(Table~\ref{tab:effect-sizes-classical}).

\begin{table}[p]
\centering
\small
\setlength{\tabcolsep}{2.5pt}
\caption{Likelihood and coverage under the two IC-noise conventions. $\hat\sigma$ denotes IC noise fitted per run on validation data, and $\sigma$=0.1 denotes IC noise fixed at the data's true value, with independent $\mathcal{N}(0,0.1^2)$ measurement noise added to the predictive samples. Cov90 err is the absolute deviation of the empirical 90\% coverage from 0.9. The NLL masks-only columns give the NLL of the mask ensemble alone plus measurement noise (no IC-noise term).}
\label{tab:ic-noise-conventions}
\begin{tabular}{lccccc}
\toprule
 &  & \multicolumn{2}{c}{G-NLL ($\hat\sigma$)} & \multicolumn{2}{c}{G-NLL ($\sigma$=0.1)} \\
\cmidrule(lr){3-4}
\cmidrule(lr){5-6}
Method & $\hat\sigma$ & ID & OOD & ID & OOD \\
\midrule
\multicolumn{6}{l}{\emph{Coupled pendulum}} \\
Fresh-mask MC & 0.331 {\footnotesize $\pm$0.0050} & 0.274 {\footnotesize $\pm$0.012} & 3.298 {\footnotesize $\pm$0.17} & 1.064 {\footnotesize $\pm$0.028} & 14.45 {\footnotesize $\pm$0.88} \\
Concrete & 0.294 {\footnotesize $\pm$0.0041} & 0.267 {\footnotesize $\pm$0.0091} & 3.837 {\footnotesize $\pm$0.13} & 1.091 {\footnotesize $\pm$0.026} & 13.35 {\footnotesize $\pm$0.36} \\
Variational & 0.351 {\footnotesize $\pm$0.026} & 0.517 {\footnotesize $\pm$0.083} & 2.871 {\footnotesize $\pm$0.32} & 1.340 {\footnotesize $\pm$0.21} & 7.770 {\footnotesize $\pm$1.5} \\
Fixed-mask MC & 0.250 {\footnotesize $\pm$0.0029} & \textbf{0.224} {\footnotesize $\pm$0.011} & 2.774 {\footnotesize $\pm$0.17} & \textbf{0.477} {\footnotesize $\pm$0.039} & \textbf{4.739} {\footnotesize $\pm$0.39} \\
\noalign{\vskip 2.5pt}\hdashline[1pt/1pt]\noalign{\vskip 2.5pt}
\textit{Deterministic} & 0.290 {\footnotesize $\pm$0.0030} & 0.273 {\footnotesize $\pm$0.0062} & 4.255 {\footnotesize $\pm$0.30} & 1.332 {\footnotesize $\pm$0.043} & 20.08 {\footnotesize $\pm$1.5} \\
\textit{Deep ens. $\times$5} & 0.291 {\footnotesize (n=1)} & 0.261 {\footnotesize (n=1)} & 2.948 {\footnotesize (n=1)} & 1.083 {\footnotesize (n=1)} & 8.106 {\footnotesize (n=1)} \\
\midrule
\multicolumn{6}{l}{\emph{Spring chain}} \\
Fresh-mask MC & 0.483 {\footnotesize $\pm$0.0083} & 0.980 {\footnotesize $\pm$0.055} & \textbf{4.779} {\footnotesize $\pm$0.19} & 5.221 {\footnotesize $\pm$0.55} & 33.84 {\footnotesize $\pm$0.77} \\
Concrete & 0.252 {\footnotesize $\pm$0.018} & 1.729 {\footnotesize $\pm$0.12} & 15.38 {\footnotesize $\pm$2.3} & 5.013 {\footnotesize $\pm$0.33} & 40.45 {\footnotesize $\pm$2.1} \\
Variational & 0.310 {\footnotesize $\pm$0.058} & 1.776 {\footnotesize $\pm$0.28} & 7.711 {\footnotesize $\pm$1.3} & 3.878 {\footnotesize $\pm$0.51} & 17.42 {\footnotesize $\pm$2.5} \\
Fixed-mask MC & 0.130 {\footnotesize $\pm$0.0022} & 0.989 {\footnotesize $\pm$0.14} & 11.78 {\footnotesize $\pm$1.1} & \textbf{0.974} {\footnotesize $\pm$0.13} & \textbf{11.55} {\footnotesize $\pm$1.1} \\
\noalign{\vskip 2.5pt}\hdashline[1pt/1pt]\noalign{\vskip 2.5pt}
\textit{Deterministic} & 0.253 {\footnotesize $\pm$0.0069} & 1.370 {\footnotesize $\pm$0.051} & 18.64 {\footnotesize $\pm$1.1} & 5.055 {\footnotesize $\pm$0.10} & 66.14 {\footnotesize $\pm$3.1} \\
\textit{Deep ens. $\times$5} & 0.216 {\footnotesize (n=1)} & 1.576 {\footnotesize (n=1)} & 17.24 {\footnotesize (n=1)} & 3.812 {\footnotesize (n=1)} & 35.62 {\footnotesize (n=1)} \\
\bottomrule
\end{tabular}%
\par\smallskip{\footnotesize Seeds 42--51 ($n$=10), mean $\pm$ sd over seeds. Deep ens.\ $\times$5 is a single 5-member ensemble ($n$=1). n/a = not defined for that model (e.g.\ no mask ensemble). Bold indicates the best stochastic single-model arm in a column when its paired tests in Tables~\ref{tab:effect-sizes-classical} and~\ref{tab:effect-sizes-tfim}, all of which involve Fixed-mask MC, are significant (Holm-adjusted $p<0.05$). Paired effect sizes with 95\% confidence intervals are in Table~\ref{tab:effect-sizes-classical} (classical) and Table~\ref{tab:effect-sizes-tfim} (TFIM). Deterministic and deep-ensemble rows (italic, below the dotted rule) are references and are not compared for bold.}
\end{table}
\begin{table}[p]
\centering
\small
\setlength{\tabcolsep}{2.5pt}
\ContinuedFloat
\caption{Likelihood and coverage under the two IC-noise conventions (continued).}
\begin{tabular}{lcccccc}
\toprule
 & \multicolumn{2}{c}{Cov90 err ($\hat\sigma$)} & \multicolumn{2}{c}{Cov90 err ($\sigma$=0.1)} & \multicolumn{2}{c}{NLL masks-only} \\
\cmidrule(lr){2-3}
\cmidrule(lr){4-5}
\cmidrule(lr){6-7}
Method & ID & OOD & ID & OOD & ID & OOD \\
\midrule
\multicolumn{7}{l}{\emph{Coupled pendulum}} \\
Fresh-mask MC & 0.0119 {\footnotesize $\pm$0.0030} & 0.321 {\footnotesize $\pm$0.011} & 0.235 {\footnotesize $\pm$0.0022} & 0.568 {\footnotesize $\pm$0.0092} & 4.038 {\footnotesize $\pm$0.11} & 25.82 {\footnotesize $\pm$1.7} \\
Concrete & 0.0152 {\footnotesize $\pm$0.0032} & 0.352 {\footnotesize $\pm$0.0082} & 0.239 {\footnotesize $\pm$0.0031} & 0.559 {\footnotesize $\pm$0.0052} & 3.209 {\footnotesize $\pm$0.061} & 27.04 {\footnotesize $\pm$1.0} \\
Variational & 0.0246 {\footnotesize $\pm$0.0098} & 0.271 {\footnotesize $\pm$0.030} & 0.287 {\footnotesize $\pm$0.023} & 0.477 {\footnotesize $\pm$0.037} & 2.224 {\footnotesize $\pm$0.31} & 10.23 {\footnotesize $\pm$2.4} \\
Fixed-mask MC & 0.0131 {\footnotesize $\pm$0.0057} & 0.300 {\footnotesize $\pm$0.023} & \textbf{0.157} {\footnotesize $\pm$0.0063} & \textbf{0.407} {\footnotesize $\pm$0.029} & 1.001 {\footnotesize $\pm$0.063} & 6.208 {\footnotesize $\pm$0.60} \\
\noalign{\vskip 2.5pt}\hdashline[1pt/1pt]\noalign{\vskip 2.5pt}
\textit{Deterministic} & 0.0431 {\footnotesize $\pm$0.0025} & 0.402 {\footnotesize $\pm$0.018} & 0.305 {\footnotesize $\pm$0.0055} & 0.620 {\footnotesize $\pm$0.0071} & n/a & n/a \\
\textit{Deep ens. $\times$5} & 0.0214 {\footnotesize (n=1)} & 0.284 {\footnotesize (n=1)} & 0.240 {\footnotesize (n=1)} & 0.438 {\footnotesize (n=1)} & 6.938 {\footnotesize (n=1)} & 21.42 {\footnotesize (n=1)} \\
\midrule
\multicolumn{7}{l}{\emph{Spring chain}} \\
Fresh-mask MC & \textbf{0.0103} {\footnotesize $\pm$0.0072} & \textbf{0.352} {\footnotesize $\pm$0.0097} & 0.227 {\footnotesize $\pm$0.018} & 0.634 {\footnotesize $\pm$0.0066} & 15.33 {\footnotesize $\pm$0.88} & 54.22 {\footnotesize $\pm$1.2} \\
Concrete & 0.0854 {\footnotesize $\pm$0.0096} & 0.539 {\footnotesize $\pm$0.019} & 0.235 {\footnotesize $\pm$0.014} & 0.654 {\footnotesize $\pm$0.0037} & 12.83 {\footnotesize $\pm$0.72} & 85.30 {\footnotesize $\pm$5.8} \\
Variational & 0.125 {\footnotesize $\pm$0.031} & 0.448 {\footnotesize $\pm$0.027} & 0.286 {\footnotesize $\pm$0.020} & 0.570 {\footnotesize $\pm$0.026} & 5.529 {\footnotesize $\pm$0.99} & 24.06 {\footnotesize $\pm$4.3} \\
Fixed-mask MC & 0.0748 {\footnotesize $\pm$0.0091} & 0.527 {\footnotesize $\pm$0.016} & \textbf{0.104} {\footnotesize $\pm$0.0054} & \textbf{0.520} {\footnotesize $\pm$0.016} & 1.395 {\footnotesize $\pm$0.20} & 16.28 {\footnotesize $\pm$1.8} \\
\noalign{\vskip 2.5pt}\hdashline[1pt/1pt]\noalign{\vskip 2.5pt}
\textit{Deterministic} & 0.0821 {\footnotesize $\pm$0.0030} & 0.587 {\footnotesize $\pm$0.0076} & 0.278 {\footnotesize $\pm$0.0066} & 0.709 {\footnotesize $\pm$0.0065} & n/a & n/a \\
\textit{Deep ens. $\times$5} & 0.0844 {\footnotesize (n=1)} & 0.574 {\footnotesize (n=1)} & 0.199 {\footnotesize (n=1)} & 0.651 {\footnotesize (n=1)} & 21.25 {\footnotesize (n=1)} & 129.43 {\footnotesize (n=1)} \\
\bottomrule
\end{tabular}%
\end{table}

\paragraph{Gaussian NLL and coverage.}
For likelihood reporting, the $N\times M$ rollouts are flattened into
one predictive sample set at each time and state coordinate. We
moment-match a Gaussian predictive distribution from that sample set and
evaluate the held-out target under this Gaussian. The reported
IC-ensemble Gaussian NLL averages this score over evaluation cases, time,
and state dimensions. The Cov90 diagnostic uses the same crossed
ensemble but reports empirical central 90\% coverage from the sample
quantiles. The coverage-error columns in
Tables~\ref{tab:ic-noise-conventions} and~\ref{tab:tfim-noise-conventions}
are $|\mathrm{Cov90}-0.90|$.

\paragraph{Relation to the variance decomposition.}
The same crossed tensor also defines the axis-preserving decomposition.
At each time point, the implementation computes mask variation at fixed
IC and IC variation after mask averaging, as in Equation~\eqref{eq:totalvar}.
The scalar $\Var_\epi$, $\Var_\alea$, and $\Var_{\mathrm{total}}$
values reported in tables and figures are then averaged
over the relevant evaluation cases, times, and state dimensions.
Inferring $\sigma_{\mathrm{IC}}$ changes the scale of the IC replicas but
does not alter the mask-sampling protocol or the definition of
$\alpha$ (Equation~\eqref{eq:totalvar}).

\subsection{TFIM IC-ensemble convention}
\label{app:tfim-ic-ensemble}

The TFIM experiment uses the same \(N\times M\) reduction as the classical
systems, but the aleatoric axis has a different physical meaning. The
model state is the real latent vector \(z=\mathrm{concat}(q,p)\)
representing the complex wavefunction \(\psi=q+ip\), and the
transverse-field value \(\gctrl=h/J\) is treated as an external control
rather than as a noisy dynamical coordinate.

\paragraph{Latent state-preparation replicas.}
For an intended normalised quantum initial state
\(|\psi\rangle\in\mathbb{C}^{2^L}\), TFIM replicas are generated in
Hilbert space rather than by adding unconstrained Euclidean noise to the
real latent coordinates. We draw an isotropic circular complex Gaussian
direction
\[
  \eta \sim \mathcal{CN}(0,I_{2^L})
\]
and remove the component parallel to the intended state,
\[
  \eta_\perp
  =
  \eta - \langle \psi|\eta\rangle |\psi\rangle .
\]
For \(\eta_\perp\neq 0\), which holds almost surely under the continuous
Gaussian draw, we define
\[
  t = \frac{\eta_\perp}{\|\eta_\perp\|}.
\]
Thus \(\langle \psi|t\rangle=0\) and \(\|t\|=1\). This projection samples
a random direction in the complex-orthogonal, phase-horizontal subspace at
\(|\psi\rangle\). It removes both the radial component and the physically
irrelevant global-phase direction, rather than perturbing along the full
real tangent space of the unit sphere.

The latent IC replica is then
\[
  |\psi^{(i)}\rangle =
  \frac{|\psi\rangle+\epsilon t_i}
       {\left\lVert |\psi\rangle+\epsilon t_i \right\rVert}.
\]
Because \(t_i\perp \psi\) and \(\|t_i\|=1\), the normalisation factor is
\[
  \left\lVert |\psi\rangle+\epsilon t_i \right\rVert
  =
  \sqrt{1+\epsilon^2}.
\]
Equivalently,
\[
  |\psi^{(i)}\rangle =
  \frac{|\psi\rangle+\epsilon t_i}
       {\sqrt{1+\epsilon^2}} .
\]
This construction keeps the perturbed state on the unit-norm pure-state
manifold. It also gives \(\epsilon\) a direct geometric
interpretation. The fidelity to the intended state is
\[
  |\langle \psi|\psi^{(i)}\rangle|^2
  =
  \frac{1}{1+\epsilon^2},
\]
so the corresponding Fubini--Study angle is
\[
  \theta_{\mathrm{FS}}
  =
  \arctan(\epsilon).
\]
The ensemble therefore models independent imperfect preparations, or
independent latent reconstructions, of the same intended quantum state at
fixed control value.

Thus \(\Var_\alea\) in TFIM should be read as sensitivity to latent
state-preparation or reconstruction uncertainty at fixed \(\gctrl\), not
as process noise in the Schr\"odinger dynamics and not as uncertainty in
the control field. The mask axis, Gaussian NLL convention, and definition
of
$\alpha$ (Equation~\eqref{eq:totalvar}) are otherwise unchanged. The TFIM perturbation strength
\(\epsilon\) is selected before held-out reporting by
minimising validation NLL over a discrete grid of candidate perturbation
strengths. Table~\ref{tab:tfim-noise-conventions} also reports every
metric at the true \(\epsilon=0.10\). This differs from
the continuous classical search, but it
serves the same role of choosing the IC-noise scale before reporting
held-out NLL, coverage, and decomposition statistics.

\begin{table}[t]
\centering
\small
\setlength{\tabcolsep}{3pt}
\caption{TFIM (operator-structured HNN backbone) with a nested IC $\times$ mask ensemble scored with the state-preparation noise $\epsilon$ fitted per run on a validation grid ($\hat\epsilon$) and with $\epsilon$ fixed at the data's true 0.10. Columns are G-NLL, Cov90 error and the mask-ensemble variance fraction $\alpha$, in and out of distribution. TFIM has no per-step observation noise, so no measurement-noise term is added. $\hat\epsilon$ is selected from a discrete grid with step $0.05$.}
\label{tab:tfim-noise-conventions}
\begin{tabular}{lccccccc}
\toprule
 & & \multicolumn{2}{c}{G-NLL} & \multicolumn{2}{c}{Cov90 err} & \multicolumn{2}{c}{$\alpha$} \\
\cmidrule(lr){3-4}
\cmidrule(lr){5-6}
\cmidrule(lr){7-8}
Method & $\epsilon$ & ID & OOD & ID & OOD & ID & OOD \\
\midrule
\multicolumn{8}{l}{\textit{Fitted scale $\hat\epsilon$}} \\
Fresh-mask MC & \makecell{0.140\\ {\footnotesize $\pm$ 0.052}} & \makecell{\textbf{$-$2.276}\\ {\footnotesize $\pm$ 0.13}} & \makecell{2.720\\ {\footnotesize $\pm$ 2.5}} & \makecell{0.0829\\ {\footnotesize $\pm$ 0.012}} & \makecell{0.222\\ {\footnotesize $\pm$ 0.084}} & \makecell{0.551\\ {\footnotesize $\pm$ 0.15}} & \makecell{0.527\\ {\footnotesize $\pm$ 0.16}} \\
Concrete & \makecell{0.265\\ {\footnotesize $\pm$ 0.058}} & \makecell{$-$1.939\\ {\footnotesize $\pm$ 0.13}} & \makecell{0.584\\ {\footnotesize $\pm$ 1.9}} & \makecell{0.0859\\ {\footnotesize $\pm$ 0.014}} & \makecell{0.148\\ {\footnotesize $\pm$ 0.074}} & \makecell{0.211\\ {\footnotesize $\pm$ 0.050}} & \makecell{0.201\\ {\footnotesize $\pm$ 0.055}} \\
Variational & \makecell{0.595\\ {\footnotesize $\pm$ 0.016}} & \makecell{$-$0.611\\ {\footnotesize $\pm$ 0.026}} & \makecell{$-$0.287\\ {\footnotesize $\pm$ 0.040}} & \makecell{\textbf{0.0164}\\ {\footnotesize $\pm$ 0.0076}} & \makecell{0.0925\\ {\footnotesize $\pm$ 0.012}} & \makecell{0.599\\ {\footnotesize $\pm$ 0.013}} & \makecell{0.567\\ {\footnotesize $\pm$ 0.011}} \\
Fixed-mask MC & \makecell{0.585\\ {\footnotesize $\pm$ 0.047}} & \makecell{$-$0.994\\ {\footnotesize $\pm$ 0.047}} & \makecell{$-$0.937\\ {\footnotesize $\pm$ 0.048}} & \makecell{0.0985\\ {\footnotesize $\pm$ 6.8e-4}} & \makecell{0.0897\\ {\footnotesize $\pm$ 0.0064}} & \makecell{0.757\\ {\footnotesize $\pm$ 0.039}} & \makecell{0.768\\ {\footnotesize $\pm$ 0.034}} \\
\noalign{\vskip 2.5pt}\hdashline[1pt/1pt]\noalign{\vskip 2.5pt}
\textit{Deterministic} & \makecell{0.150\\ {\footnotesize $\pm$ 0}} & \makecell{$-$2.456\\ {\footnotesize $\pm$ 0.021}} & \makecell{2.395\\ {\footnotesize $\pm$ 5.5}} & \makecell{0.0282\\ {\footnotesize $\pm$ 0.0068}} & \makecell{0.197\\ {\footnotesize $\pm$ 0.091}} & \makecell{0\\ {\footnotesize $\pm$ 0}} & \makecell{0\\ {\footnotesize $\pm$ 0}} \\
\midrule
\multicolumn{8}{l}{\textit{True scale $\epsilon$=0.10}} \\
Fresh-mask MC & 0.10 & \makecell{\textbf{$-$2.363}\\ {\footnotesize $\pm$ 0.023}} & \makecell{3.343\\ {\footnotesize $\pm$ 2.5}} & \makecell{0.0696\\ {\footnotesize $\pm$ 0.0042}} & \makecell{0.260\\ {\footnotesize $\pm$ 0.041}} & \makecell{0.677\\ {\footnotesize $\pm$ 0.011}} & \makecell{0.657\\ {\footnotesize $\pm$ 0.013}} \\
Concrete & 0.10 & \makecell{$-$2.211\\ {\footnotesize $\pm$ 0.084}} & \makecell{5.339\\ {\footnotesize $\pm$ 5.0}} & \makecell{\textbf{0.0388}\\ {\footnotesize $\pm$ 0.015}} & \makecell{0.327\\ {\footnotesize $\pm$ 0.049}} & \makecell{0.624\\ {\footnotesize $\pm$ 0.049}} & \makecell{0.607\\ {\footnotesize $\pm$ 0.057}} \\
Variational & 0.10 & \makecell{$-$0.618\\ {\footnotesize $\pm$ 0.065}} & \makecell{0.416\\ {\footnotesize $\pm$ 0.098}} & \makecell{0.115\\ {\footnotesize $\pm$ 0.020}} & \makecell{0.258\\ {\footnotesize $\pm$ 0.013}} & \makecell{0.977\\ {\footnotesize $\pm$ 0.0015}} & \makecell{0.973\\ {\footnotesize $\pm$ 0.0014}} \\
Fixed-mask MC & 0.10 & \makecell{$-$1.350\\ {\footnotesize $\pm$ 0.055}} & \makecell{\textbf{$-$1.250}\\ {\footnotesize $\pm$ 0.11}} & \makecell{0.0858\\ {\footnotesize $\pm$ 0.0026}} & \makecell{\textbf{0.0778}\\ {\footnotesize $\pm$ 0.011}} & \makecell{0.988\\ {\footnotesize $\pm$ 0.0020}} & \makecell{0.988\\ {\footnotesize $\pm$ 0.0018}} \\
\noalign{\vskip 2.5pt}\hdashline[1pt/1pt]\noalign{\vskip 2.5pt}
\textit{Deterministic} & 0.10 & \makecell{$-$2.495\\ {\footnotesize $\pm$ 0.046}} & \makecell{8.327\\ {\footnotesize $\pm$ 12}} & \makecell{0.102\\ {\footnotesize $\pm$ 0.013}} & \makecell{0.321\\ {\footnotesize $\pm$ 0.090}} & \makecell{0\\ {\footnotesize $\pm$ 0}} & \makecell{0\\ {\footnotesize $\pm$ 0}} \\
\bottomrule
\end{tabular}%
\end{table}

\paragraph{Scope.}
This convention calibrates only the perturbation scale used to construct
the IC ensemble. It does not alter the learned model, the mask-sampling
protocol, or the evaluation targets.
\FloatBarrier
\section{Additional experimental checks}
\label{app:additional-experiments}

This appendix collects supporting experimental details that are useful
for reproducibility and interpretation, but too specific for the main
paper narrative.

\paragraph{Map of results.}
The detailed
Coupled Pendulum OOD table is in
Appendix~\ref{app:coupled-pendulum-ood-table}. The Spring Chain OOD
figure is in Appendix~\ref{app:spring-chain-ood-support}.
The all-method Coupled Pendulum decomposition figure is in
Appendix~\ref{app:coupled-pendulum-all-methods}. The all-method TFIM
decomposition figure and quantitative table are in
Appendix~\ref{app:tfim-quantitative-summary}. The mask-bank size study
is in Appendix~\ref{app:mask-bank-size} and the cost profile in
Appendix~\ref{app:efficiency-cost-profile}. The full
epistemic/aleatoric decomposition table is in Appendix~\ref{app:decomp},
the expanded drift table and the long-horizon physical energy drift are
in Appendix~\ref{app:energy}, and likelihoods under both noise
conventions are in Appendix~\ref{app:calibrator}.
An exploratory hidden-parameter shift-detection benchmark is in Appendix~\ref{app:hidden-param-detection}. A Poisson-bracket symmetry
diagnostic on TFIM is in Appendix~\ref{app:poisson-bracket}.

\begin{table}[t]
\centering
\small
\setlength{\tabcolsep}{3pt}
\caption{Full version of Table~\ref{tab:main} with mean $\pm$ sd over seeds.}
\label{tab:main-full}
\begin{tabular}{lccccccccc}
\toprule
 & \multicolumn{2}{c}{MSE} &  & \multicolumn{2}{c}{G-NLL ($\hat\sigma$)} & \multicolumn{2}{c}{G-NLL ($\sigma$=0.1)} &  &  \\
\cmidrule(lr){2-3}
\cmidrule(lr){5-6}
\cmidrule(lr){7-8}
Method & ID & OOD & $\hat\sigma$ & ID & OOD & ID & OOD & OOD $\alpha$ & H-drift \\
\midrule
\multicolumn{10}{l}{\emph{Coupled pendulum}} \\
Fresh-mask MC & \makecell{0.117\\ {\footnotesize $\pm$ 0.0058}} & \makecell{1.097\\ {\footnotesize $\pm$ 0.068}} & \makecell{0.331\\ {\footnotesize $\pm$ 0.0050}} & \makecell{0.274\\ {\footnotesize $\pm$ 0.012}} & \makecell{3.298\\ {\footnotesize $\pm$ 0.17}} & \makecell{1.064\\ {\footnotesize $\pm$ 0.028}} & \makecell{14.45\\ {\footnotesize $\pm$ 0.88}} & \makecell{0.0326\\ {\footnotesize $\pm$ 0.0033}} & \makecell{0.157\\ {\footnotesize $\pm$ 0.0076}} \\
Concrete & \makecell{0.115\\ {\footnotesize $\pm$ 0.0035}} & \makecell{1.026\\ {\footnotesize $\pm$ 0.031}} & \makecell{0.294\\ {\footnotesize $\pm$ 0.0041}} & \makecell{0.267\\ {\footnotesize $\pm$ 0.0091}} & \makecell{3.837\\ {\footnotesize $\pm$ 0.13}} & \makecell{1.091\\ {\footnotesize $\pm$ 0.026}} & \makecell{13.35\\ {\footnotesize $\pm$ 0.36}} & \makecell{0.0448\\ {\footnotesize $\pm$ 0.0031}} & \makecell{0.124\\ {\footnotesize $\pm$ 0.0043}} \\
Variational & \makecell{0.209\\ {\footnotesize $\pm$ 0.032}} & \makecell{1.111\\ {\footnotesize $\pm$ 0.046}} & \makecell{0.351\\ {\footnotesize $\pm$ 0.026}} & \makecell{0.517\\ {\footnotesize $\pm$ 0.083}} & \makecell{2.871\\ {\footnotesize $\pm$ 0.32}} & \makecell{1.340\\ {\footnotesize $\pm$ 0.21}} & \makecell{7.770\\ {\footnotesize $\pm$ 1.5}} & \makecell{0.213\\ {\footnotesize $\pm$ 0.051}} & \makecell{0.530\\ {\footnotesize $\pm$ 0.12}} \\
Fixed-mask MC & \makecell{0.113\\ {\footnotesize $\pm$ 0.0046}} & \makecell{1.032\\ {\footnotesize $\pm$ 0.045}} & \makecell{0.250\\ {\footnotesize $\pm$ 0.0029}} & \makecell{\textbf{0.224}\\ {\footnotesize $\pm$ 0.011}} & \makecell{2.774\\ {\footnotesize $\pm$ 0.17}} & \makecell{\textbf{0.477}\\ {\footnotesize $\pm$ 0.039}} & \makecell{\textbf{4.739}\\ {\footnotesize $\pm$ 0.39}} & \makecell{0.524\\ {\footnotesize $\pm$ 0.066}} & \makecell{\textbf{0.00432}\\ {\footnotesize $\pm$ 5.3e-5}} \\
\noalign{\vskip 2.5pt}\hdashline[1pt/1pt]\noalign{\vskip 2.5pt}
\textit{Deterministic} & \makecell{0.119\\ {\footnotesize $\pm$ 0.0026}} & \makecell{1.189\\ {\footnotesize $\pm$ 0.11}} & \makecell{0.290\\ {\footnotesize $\pm$ 0.0030}} & \makecell{0.273\\ {\footnotesize $\pm$ 0.0062}} & \makecell{4.255\\ {\footnotesize $\pm$ 0.30}} & \makecell{1.332\\ {\footnotesize $\pm$ 0.043}} & \makecell{20.08\\ {\footnotesize $\pm$ 1.5}} & n/a & \makecell{0.00428\\ {\footnotesize $\pm$ 4.6e-5}} \\
\textit{Deep ens. $\times$5} & \makecell{0.115\\ {\footnotesize (n=1)}} & \makecell{1.036\\ {\footnotesize (n=1)}} & \makecell{0.291\\ {\footnotesize (n=1)}} & \makecell{0.261\\ {\footnotesize (n=1)}} & \makecell{2.948\\ {\footnotesize (n=1)}} & \makecell{1.083\\ {\footnotesize (n=1)}} & \makecell{8.106\\ {\footnotesize (n=1)}} & \makecell{0.461\\ {\footnotesize (n=1)}} & \makecell{0.00431\\ {\footnotesize (n=1)}} \\
\midrule
\multicolumn{10}{l}{\emph{Spring chain}} \\
Fresh-mask MC & \makecell{0.654\\ {\footnotesize $\pm$ 0.051}} & \makecell{4.424\\ {\footnotesize $\pm$ 0.049}} & \makecell{0.483\\ {\footnotesize $\pm$ 0.0083}} & \makecell{0.980\\ {\footnotesize $\pm$ 0.055}} & \makecell{\textbf{4.779}\\ {\footnotesize $\pm$ 0.19}} & \makecell{5.221\\ {\footnotesize $\pm$ 0.55}} & \makecell{33.84\\ {\footnotesize $\pm$ 0.77}} & \makecell{0.0464\\ {\footnotesize $\pm$ 0.0022}} & \makecell{1.751\\ {\footnotesize $\pm$ 0.11}} \\
Concrete & \makecell{0.667\\ {\footnotesize $\pm$ 0.037}} & \makecell{4.370\\ {\footnotesize $\pm$ 0.062}} & \makecell{0.252\\ {\footnotesize $\pm$ 0.018}} & \makecell{1.729\\ {\footnotesize $\pm$ 0.12}} & \makecell{15.38\\ {\footnotesize $\pm$ 2.3}} & \makecell{5.013\\ {\footnotesize $\pm$ 0.33}} & \makecell{40.45\\ {\footnotesize $\pm$ 2.1}} & \makecell{0.0661\\ {\footnotesize $\pm$ 0.011}} & \makecell{1.732\\ {\footnotesize $\pm$ 0.21}} \\
Variational & \makecell{1.721\\ {\footnotesize $\pm$ 0.11}} & \makecell{4.430\\ {\footnotesize $\pm$ 0.063}} & \makecell{0.310\\ {\footnotesize $\pm$ 0.058}} & \makecell{1.776\\ {\footnotesize $\pm$ 0.28}} & \makecell{7.711\\ {\footnotesize $\pm$ 1.3}} & \makecell{3.878\\ {\footnotesize $\pm$ 0.51}} & \makecell{17.42\\ {\footnotesize $\pm$ 2.5}} & \makecell{0.426\\ {\footnotesize $\pm$ 0.13}} & \makecell{4.111\\ {\footnotesize $\pm$ 0.58}} \\
Fixed-mask MC & \makecell{\textbf{0.613}\\ {\footnotesize $\pm$ 0.026}} & \makecell{\textbf{4.010}\\ {\footnotesize $\pm$ 0.053}} & \makecell{0.130\\ {\footnotesize $\pm$ 0.0022}} & \makecell{0.989\\ {\footnotesize $\pm$ 0.14}} & \makecell{11.78\\ {\footnotesize $\pm$ 1.1}} & \makecell{\textbf{0.974}\\ {\footnotesize $\pm$ 0.13}} & \makecell{\textbf{11.55}\\ {\footnotesize $\pm$ 1.1}} & \makecell{0.833\\ {\footnotesize $\pm$ 0.028}} & \makecell{\textbf{0.108}\\ {\footnotesize $\pm$ 0.0014}} \\
\noalign{\vskip 2.5pt}\hdashline[1pt/1pt]\noalign{\vskip 2.5pt}
\textit{Deterministic} & \makecell{0.529\\ {\footnotesize $\pm$ 0.0062}} & \makecell{4.441\\ {\footnotesize $\pm$ 0.10}} & \makecell{0.253\\ {\footnotesize $\pm$ 0.0069}} & \makecell{1.370\\ {\footnotesize $\pm$ 0.051}} & \makecell{18.64\\ {\footnotesize $\pm$ 1.1}} & \makecell{5.055\\ {\footnotesize $\pm$ 0.10}} & \makecell{66.14\\ {\footnotesize $\pm$ 3.1}} & n/a & \makecell{0.106\\ {\footnotesize $\pm$ 3.3e-4}} \\
\textit{Deep ens. $\times$5} & \makecell{0.538\\ {\footnotesize (n=1)}} & \makecell{4.105\\ {\footnotesize (n=1)}} & \makecell{0.216\\ {\footnotesize (n=1)}} & \makecell{1.576\\ {\footnotesize (n=1)}} & \makecell{17.24\\ {\footnotesize (n=1)}} & \makecell{3.812\\ {\footnotesize (n=1)}} & \makecell{35.62\\ {\footnotesize (n=1)}} & \makecell{0.271\\ {\footnotesize (n=1)}} & \makecell{0.106\\ {\footnotesize (n=1)}} \\
\bottomrule
\end{tabular}%
\end{table}

\subsection{Detailed Coupled Pendulum OOD table}
\label{app:coupled-pendulum-ood-table}

Table~\ref{tab:coupled-pendulum-ood-energy} gives the detailed
Coupled Pendulum OOD diagnostics that support the main-body combined
OOD figure.

\begin{table}[t]
\centering
\small
\setlength{\tabcolsep}{3pt}
\caption{Coupled-pendulum OOD stress test with mean epistemic variance in and out of distribution, OOD MSE, the Spearman correlation between MC predictive variance and the log distance of the OOD mass ratio from the training range (six ratios, hence coarse), and the sampled-Hamiltonian drift averaged over the rollout and at the final frame (Table~\ref{tab:energy-current-summary}). Var$_\mathrm{epi}$ is computed from $10$ mask samples without IC replicas, so it differs from Table~\ref{tab:decomp}. Variance columns have no preferred direction. The drift columns are self-consistency measures of the model's own Hamiltonian.}
\label{tab:coupled-pendulum-ood-energy}
\begin{tabular}{lcccccc}
\toprule
 & \multicolumn{2}{c}{Var$_\mathrm{epi}$} &  &  &  &  \\
\cmidrule(lr){2-3}
Method & ID & OOD & OOD MSE & \makecell{OOD Spearman\\ $\rho$} & \makecell{Drift\\ mean} & \makecell{Drift\\ final} \\
\midrule
Fresh-mask MC & \makecell{8.6e-4\\ {\footnotesize $\pm$ 4.1e-5}} & \makecell{0.00564\\ {\footnotesize $\pm$ 7.4e-4}} & \makecell{1.097\\ {\footnotesize $\pm$ 0.068}} & \makecell{0.909\\ {\footnotesize $\pm$ 0.030}} & \makecell{0.157\\ {\footnotesize $\pm$ 0.0076}} & \makecell{0.179\\ {\footnotesize $\pm$ 0.0084}} \\
Concrete & \makecell{7.9e-4\\ {\footnotesize $\pm$ 7.7e-5}} & \makecell{0.00598\\ {\footnotesize $\pm$ 0.0011}} & \makecell{1.026\\ {\footnotesize $\pm$ 0.031}} & \makecell{0.851\\ {\footnotesize $\pm$ 0.11}} & \makecell{0.124\\ {\footnotesize $\pm$ 0.0043}} & \makecell{0.147\\ {\footnotesize $\pm$ 0.0060}} \\
Variational & \makecell{0.0133\\ {\footnotesize $\pm$ 0.0046}} & \makecell{0.0339\\ {\footnotesize $\pm$ 0.011}} & \makecell{1.111\\ {\footnotesize $\pm$ 0.046}} & \makecell{0.851\\ {\footnotesize $\pm$ 0.16}} & \makecell{0.530\\ {\footnotesize $\pm$ 0.12}} & \makecell{0.645\\ {\footnotesize $\pm$ 0.16}} \\
Fixed-mask MC & \makecell{0.0176\\ {\footnotesize $\pm$ 0.0053}} & \makecell{0.121\\ {\footnotesize $\pm$ 0.043}} & \makecell{1.032\\ {\footnotesize $\pm$ 0.045}} & \makecell{0.760\\ {\footnotesize $\pm$ 0.096}} & \makecell{\textbf{0.00432}\\ {\footnotesize $\pm$ 5.3e-5}} & \makecell{0.00423\\ {\footnotesize $\pm$ 3.0e-4}} \\
\noalign{\vskip 2.5pt}\hdashline[1pt/1pt]\noalign{\vskip 2.5pt}
\textit{Deterministic} & \makecell{0\\ {\footnotesize $\pm$ 0}} & \makecell{0\\ {\footnotesize $\pm$ 0}} & \makecell{1.189\\ {\footnotesize $\pm$ 0.11}} & n/a & \makecell{0.00428\\ {\footnotesize $\pm$ 4.6e-5}} & \makecell{0.00354\\ {\footnotesize $\pm$ 2.4e-4}} \\
\textit{Deep ens. $\times$5} & \makecell{0.00148\\ {\footnotesize (n=1)}} & \makecell{0.100\\ {\footnotesize (n=1)}} & \makecell{1.036\\ {\footnotesize (n=1)}} & \makecell{0.714\\ {\footnotesize (n=1)}} & \makecell{0.00431\\ {\footnotesize (n=1)}} & \makecell{0.00359\\ {\footnotesize (n=1)}} \\
\bottomrule
\end{tabular}%
\par\smallskip{\footnotesize Seeds 42--51 ($n$=10), mean $\pm$ sd over seeds. Deep ens.\ $\times$5 is a single 5-member ensemble ($n$=1). n/a = not defined for that model (e.g.\ no mask ensemble). Bold indicates the best stochastic single-model arm in a column when its paired tests in Tables~\ref{tab:effect-sizes-classical} and~\ref{tab:effect-sizes-tfim}, all of which involve Fixed-mask MC, are significant (Holm-adjusted $p<0.05$). Paired effect sizes with 95\% confidence intervals are in Table~\ref{tab:effect-sizes-classical} (classical) and Table~\ref{tab:effect-sizes-tfim} (TFIM). Deterministic and deep-ensemble rows (italic, below the dotted rule) are references and are not compared for bold.}
\end{table}

\subsection{All-method Coupled Pendulum OOD decomposition}
\label{app:coupled-pendulum-all-methods}

\begin{figure}[h]
\centering
\includegraphics[width=0.98\textwidth]{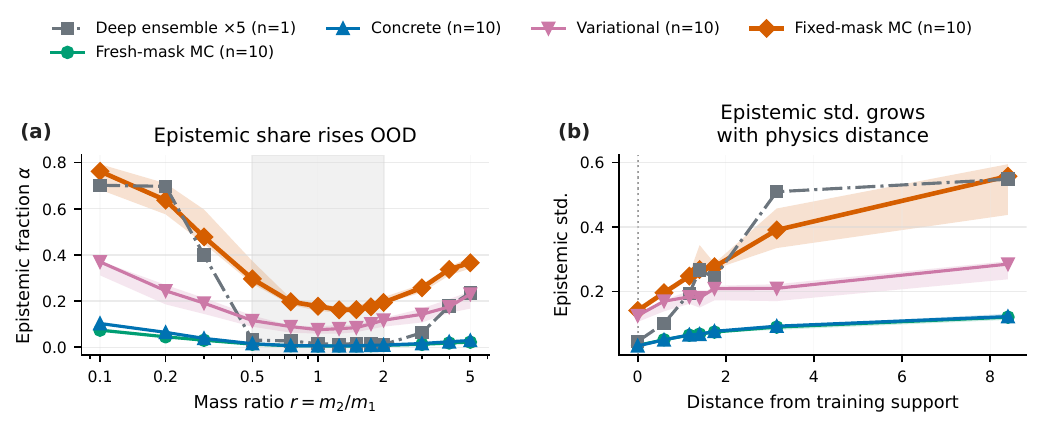}
\caption{All-method Coupled Pendulum OOD decomposition. The left panel
shows the epistemic fraction
$\alpha$ (Equation~\eqref{eq:totalvar}) across the mass-ratio sweep,
and the right panel shows epistemic standard deviation versus distance
from the training support. Deep Ensemble is retained as a
compute-heavy reference. Concrete and Variational dropout are included
here as additional single-model stochastic baselines.}
\label{fig:coupled-pendulum-ood-all-methods}
\end{figure}

Figure~\ref{fig:coupled-pendulum-ood-all-methods} repeats the main
Coupled Pendulum OOD decomposition with the additional stochastic
dropout families.

\subsection{Spring Chain OOD diagnostic}
\label{app:spring-chain-ood-support}

\begin{figure}[h]
\centering
\includegraphics[width=0.98\textwidth]{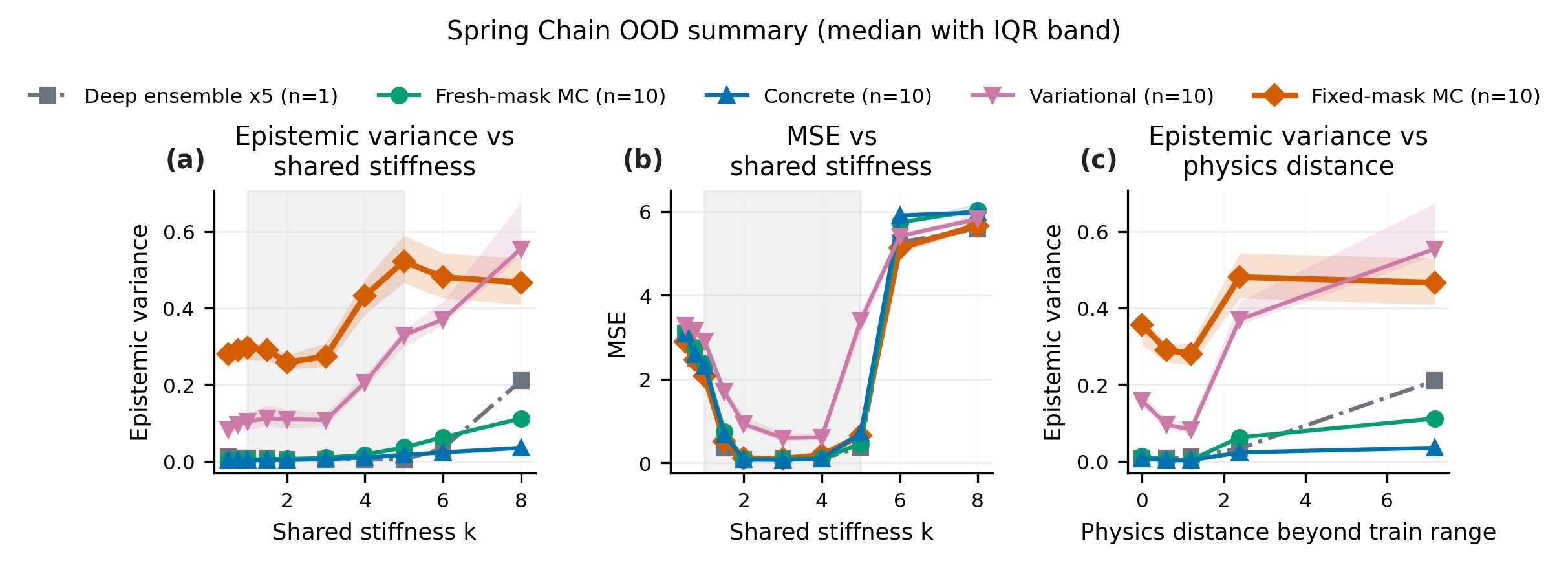}
\caption{Spring-chain OOD diagnostic. Epistemic variance and MSE
versus shared stiffness $k$, and epistemic variance versus physics
distance. Shaded bands mark the training support. The positive distance response supports the
structured-system stress test, while the remaining topology-dependent
scatter shows that stiffness alone is an incomplete OOD coordinate.}
\label{fig:spring-chain-ood}
\end{figure}

Figure~\ref{fig:spring-chain-ood} records the Spring Chain OOD
diagnostic. This plot supports the intermediate-complexity claim.
Epistemic variance changes across OOD stiffness values and increases
with pooled distance from the training support. It is less central than
the Coupled Pendulum because a single stiffness-distance proxy does not
capture all topology-dependent interaction changes.

\subsection{TFIM quantitative summary}
\label{app:tfim-quantitative-summary}

Table~\ref{tab:tfim-main} gives the TFIM quantitative summary. Fixed-mask MC is not the universal winner
on point prediction, norm drift, energy drift, or Gaussian NLL in this
more complex latent-dynamics setting.

\begin{figure}[h]
\centering
\includegraphics[width=0.98\textwidth]{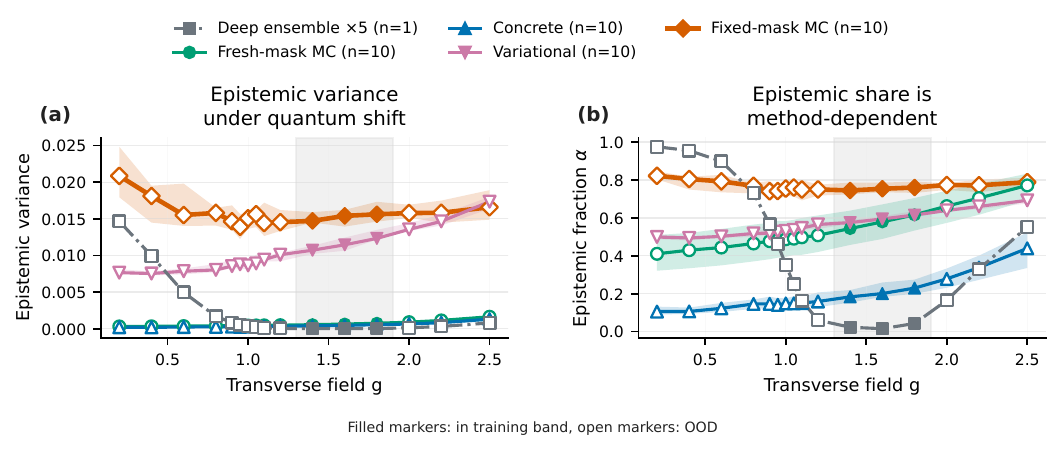}
\caption{All-method TFIM decomposition diagnostic. The figure repeats
the main TFIM decomposition plot with Concrete and Variational dropout
included alongside Fixed-mask MC, Fresh-mask MC, and the Deep Ensemble
reference. The TFIM setting remains a
method-dependent stress test rather than a clean dominance result.}
\label{fig:tfim-decomposition-all-methods}
\end{figure}

\begin{table}[t]
\centering
\small
\setlength{\tabcolsep}{3pt}
\caption{Transverse-field Ising model (operator-structured HNN backbone with energy built from learned local operator terms, $L$=4, $g$-scan, $M$=200). State RMSE of the predicted wavefunction in and out of the training band of $g$. The IC $\times$ mask ensemble is scored with the state-preparation noise $\epsilon$ fitted per run on a validation grid ($\hat\epsilon$, a grid value) and with $\epsilon$ fixed at the true 0.10. Norm and energy drift are measured on the predicted wavefunction. $\alpha$ is the mask-ensemble fraction of predictive variance.}
\label{tab:tfim-main}
\begin{tabular}{lccccc}
\toprule
 & \multicolumn{2}{c}{State RMSE} &  & \multicolumn{2}{c}{G-NLL ($\hat\epsilon$)} \\
\cmidrule(lr){2-3}
\cmidrule(lr){5-6}
Method & ID & OOD & $\hat\epsilon$ & ID & OOD \\
\midrule
Fresh-mask MC & \textbf{0.0202} {\footnotesize $\pm$9.9e-4} & 0.0694 {\footnotesize $\pm$0.013} & 0.140 {\footnotesize $\pm$0.052} & \textbf{$-$2.276} {\footnotesize $\pm$0.13} & 2.720 {\footnotesize $\pm$2.5} \\
Concrete & 0.0264 {\footnotesize $\pm$0.0021} & 0.0769 {\footnotesize $\pm$0.021} & 0.265 {\footnotesize $\pm$0.058} & $-$1.939 {\footnotesize $\pm$0.13} & 0.584 {\footnotesize $\pm$1.9} \\
Variational & 0.147 {\footnotesize $\pm$0.0039} & 0.173 {\footnotesize $\pm$0.0014} & 0.595 {\footnotesize $\pm$0.016} & $-$0.611 {\footnotesize $\pm$0.026} & $-$0.287 {\footnotesize $\pm$0.040} \\
Fixed-mask MC & 0.0575 {\footnotesize $\pm$0.0065} & 0.0768 {\footnotesize $\pm$0.013} & 0.585 {\footnotesize $\pm$0.047} & $-$0.994 {\footnotesize $\pm$0.047} & $-$0.937 {\footnotesize $\pm$0.048} \\
\noalign{\vskip 2.5pt}\hdashline[1pt/1pt]\noalign{\vskip 2.5pt}
\textit{Deterministic} & 0.0189 {\footnotesize $\pm$5.7e-4} & 0.0487 {\footnotesize $\pm$0.023} & 0.150 {\footnotesize $\pm$0} & $-$2.456 {\footnotesize $\pm$0.021} & 2.395 {\footnotesize $\pm$5.5} \\
\bottomrule
\end{tabular}%
\par\medskip
\begin{tabular}{lccccc}
\toprule
 & \multicolumn{2}{c}{G-NLL ($\epsilon$=0.10)} &  &  &  \\
\cmidrule(lr){2-3}
Method & ID & OOD & \makecell{Norm\\ drift} & \makecell{Energy\\ drift} & OOD $\alpha$ \\
\midrule
Fresh-mask MC & \textbf{$-$2.363} {\footnotesize $\pm$0.023} & 3.343 {\footnotesize $\pm$2.5} & 0.0371 {\footnotesize $\pm$0.0014} & \textbf{0.0994} {\footnotesize $\pm$0.0019} & 0.527 {\footnotesize $\pm$0.16} \\
Concrete & $-$2.211 {\footnotesize $\pm$0.084} & 5.339 {\footnotesize $\pm$5.0} & \textbf{0.0328} {\footnotesize $\pm$0.0057} & 0.107 {\footnotesize $\pm$0.017} & 0.201 {\footnotesize $\pm$0.055} \\
Variational & $-$0.618 {\footnotesize $\pm$0.065} & 0.416 {\footnotesize $\pm$0.098} & 0.291 {\footnotesize $\pm$0.051} & 0.726 {\footnotesize $\pm$0.10} & 0.567 {\footnotesize $\pm$0.011} \\
Fixed-mask MC & $-$1.350 {\footnotesize $\pm$0.055} & \textbf{$-$1.250} {\footnotesize $\pm$0.11} & 0.146 {\footnotesize $\pm$0.041} & 0.299 {\footnotesize $\pm$0.086} & 0.768 {\footnotesize $\pm$0.034} \\
\noalign{\vskip 2.5pt}\hdashline[1pt/1pt]\noalign{\vskip 2.5pt}
\textit{Deterministic} & $-$2.495 {\footnotesize $\pm$0.046} & 8.327 {\footnotesize $\pm$12} & 0.0123 {\footnotesize $\pm$0.0048} & 0.0318 {\footnotesize $\pm$0.014} & 0 {\footnotesize $\pm$0} \\
\bottomrule
\end{tabular}%
\end{table}

\subsection{Poisson-bracket symmetry diagnostic on TFIM}
\label{app:poisson-bracket}

The TFIM Hamiltonian conserves $G(q,p)=\sum_i(q_i^2+p_i^2)$, so the Poisson
bracket $\{G,H\}$ vanishes for the exact $H$. For a learned $H$ we report
the normalised residual $|\{G,H\}|/(\|\nabla G\|\,\|\nabla H\|)$ of the
operator-structured backbone, with gradients by automatic differentiation.
It is evaluated at all $23$ test controls $g$, five time indices and the
first $10$ intended initial conditions ($1150$ states, identical for every
model), for seeds $42$--$51$. Fixed-mask MC uses $10$ masks of its bank,
Fresh-mask MC $10$ fresh draws and the deterministic HNN a single pass.
Two Fixed-mask banks are compared. The bank used throughout the paper
redraws its mask index at every leapfrog sub-step during training. The
second bank is trained with one index per rollout and is otherwise
identical. At evaluation both hold one index for the whole rollout, so
Corollary~\ref{prop:per-mask} applies to both and their contrast isolates
the training-time part of the effect. Per seed we average the log
residual over draws and states, and Table~\ref{tab:poisson-bracket}
reports geometric means. The exact Hamiltonian reaches $6\times10^{-8}$
on rotated states, close to float32 machine precision
($\epsilon\approx1.2\times10^{-7}$), so the residuals of the learned
models are not a numerical floor.

The deterministic HNN has the smallest residual, below every stochastic
arm in all ten seeds. The dropout mask does not act on $G$, so a
difference between stochastic arms can arise only indirectly through
training. Holding the index per rollout during training lowers the
residual by $22\%$ relative to per-sub-step training (eight of ten seeds)
and by $24\%$ relative to Fresh-mask MC, while the per-sub-step bank
sits $3\%$ below Fresh-mask MC, not significantly. This is consistent
with per-sub-step training producing a more diverse bank whose sampled
Hamiltonians lie further from the symmetric mean, and with per-rollout
training keeping each sampled Hamiltonian closer to it.

\begin{table}[t]
\caption{Poisson-bracket residual on TFIM ($L=4$, operator-structured
backbone, seeds $42$--$51$). Top: geometric mean over seeds of the
normalised residual, with the range over seeds. Bottom: seed-paired
differences of the log residual (first minus second) with 95\% $t$
intervals and two-sided paired $t$-test $p$-values, unadjusted.
Per-sub-step is the Fixed-mask MC bank used throughout the paper,
per-rollout the bank trained with one mask index per rollout.}
\label{tab:poisson-bracket}
\centering
\small
\begin{tabular}{lcc}
\toprule
Method & Geometric mean & Range over seeds \\
\midrule
Deterministic & $0.0036$ & $0.0021$--$0.0060$ \\
Fresh-mask MC & $0.0199$ & $0.0188$--$0.0207$ \\
Fixed-mask MC, per-sub-step training & $0.0193$ & $0.0140$--$0.0291$ \\
Fixed-mask MC, per-rollout training & $0.0151$ & $0.0107$--$0.0214$ \\
\bottomrule
\end{tabular}
\par\medskip
\begin{tabular}{lccc}
\toprule
Comparison & Mean log difference & 95\% CI & $p$ \\
\midrule
Per-rollout $-$ Per-sub-step & $-0.243$ & $[-0.424,-0.062]$ & $0.014$ \\
Per-rollout $-$ Fresh & $-0.273$ & $[-0.403,-0.143]$ & $0.001$ \\
Per-sub-step $-$ Fresh & $-0.030$ & $[-0.171,+0.112]$ & $0.648$ \\
Per-rollout $-$ Deterministic & $+1.428$ & $[+1.098,+1.758]$ & $4\times10^{-6}$ \\
Per-sub-step $-$ Deterministic & $+1.671$ & $[+1.363,+1.979]$ & $6\times10^{-7}$ \\
Fresh $-$ Deterministic & $+1.701$ & $[+1.451,+1.951]$ & $9\times10^{-8}$ \\
\bottomrule
\end{tabular}
\end{table}

\subsection{Mask-bank size on the Spring Chain}
\label{app:mask-bank-size}

Table~\ref{tab:mask-bank-size} varies the mask-bank size $M$ for
Fixed-mask MC on the Spring Chain (three seeds per $M$, descriptive).
The fitted IC-noise scale falls from $\hat\sigma=0.277$ at $M=1$ to
$0.131$ at $M=50$ and stays at $0.127$--$0.129$ for $M=100$--$200$. The
OOD G-NLL at $\sigma=0.1$ falls from $63.73$ to $12.33$ and then
plateaus ($11.74$--$11.77$). OOD MSE changes little beyond $M=20$
($4.126$ to $4.006$). A bank of $M=200$, used throughout, is therefore
past the point where the decomposition and likelihood change.
On the Coupled Pendulum (ten seeds), Fixed-mask MC evaluated with $M$
of its masks has a median OOD MSE $4.4\%$, $0.8\%$ and $0.7\%$ above the
$M=50$ value at $M=5$, $10$ and $20$, against at most $0.12\%$ for
Fresh-mask MC. Both are converged well below the $M=200$ used throughout.

\begin{table}[t]
\centering
\small
\setlength{\tabcolsep}{2.2pt}
\caption{Effect of the mask-bank size $M$ on the Spring Chain, scored as in Table~\ref{tab:ic-noise-conventions} (IC ensemble with $\hat\sigma$ fitted and with $\sigma$=0.1, masks-only NLL includes measurement noise, $n_\mathrm{mc}=\min(M,50)$). Descriptive only, with three seeds (42--44) per $M$ and no significance test. $M$=1 has a single mask, so mask-ensemble quantities are n/a.}
\label{tab:mask-bank-size}
\begin{tabular}{lccccccc}
\toprule
 & \multicolumn{2}{c}{MSE} &  & \multicolumn{2}{c}{G-NLL ($\hat\sigma$)} & \multicolumn{2}{c}{G-NLL ($\sigma$=0.1)} \\
\cmidrule(lr){2-3}
\cmidrule(lr){5-6}
\cmidrule(lr){7-8}
Mask bank & ID & OOD & $\hat\sigma$ & ID & OOD & ID & OOD \\
\midrule
$M$=1 & 0.652 {\footnotesize $\pm$0.036} & 4.369 {\footnotesize $\pm$0.068} & 0.277 {\footnotesize $\pm$0.015} & 1.450 {\footnotesize $\pm$0.10} & 14.99 {\footnotesize $\pm$1.7} & 6.184 {\footnotesize $\pm$0.50} & 63.73 {\footnotesize $\pm$0.98} \\
$M$=5 & 0.589 {\footnotesize $\pm$0.026} & 4.181 {\footnotesize $\pm$0.088} & 0.158 {\footnotesize $\pm$0.0059} & 1.513 {\footnotesize $\pm$0.36} & 18.55 {\footnotesize $\pm$3.5} & 1.887 {\footnotesize $\pm$0.57} & 23.04 {\footnotesize $\pm$5.2} \\
$M$=20 & 0.582 {\footnotesize $\pm$0.016} & 4.126 {\footnotesize $\pm$0.076} & 0.139 {\footnotesize $\pm$0.0062} & 1.006 {\footnotesize $\pm$0.18} & 13.17 {\footnotesize $\pm$0.34} & 1.034 {\footnotesize $\pm$0.17} & 13.77 {\footnotesize $\pm$0.28} \\
$M$=50 & 0.592 {\footnotesize $\pm$0.013} & 4.095 {\footnotesize $\pm$0.070} & 0.131 {\footnotesize $\pm$0.0028} & 1.007 {\footnotesize $\pm$0.17} & 12.50 {\footnotesize $\pm$1.3} & 0.997 {\footnotesize $\pm$0.17} & 12.33 {\footnotesize $\pm$1.3} \\
$M$=100 & 0.598 {\footnotesize $\pm$0.0048} & 4.044 {\footnotesize $\pm$0.055} & 0.127 {\footnotesize $\pm$0.0031} & 0.998 {\footnotesize $\pm$0.17} & 12.12 {\footnotesize $\pm$1.1} & 0.978 {\footnotesize $\pm$0.17} & 11.74 {\footnotesize $\pm$0.96} \\
$M$=200 & 0.619 {\footnotesize $\pm$0.040} & 4.006 {\footnotesize $\pm$0.067} & 0.129 {\footnotesize $\pm$0.0034} & 0.983 {\footnotesize $\pm$0.15} & 12.07 {\footnotesize $\pm$0.79} & 0.967 {\footnotesize $\pm$0.15} & 11.77 {\footnotesize $\pm$0.52} \\
\bottomrule
\end{tabular}%
\par\medskip
\begin{tabular}{lcccccc}
\toprule
 & \multicolumn{2}{c}{NLL masks-only} & \multicolumn{2}{c}{Cov90 err ($\hat\sigma$)} & \multicolumn{2}{c}{Cov90 err ($\sigma$=0.1)} \\
\cmidrule(lr){2-3}
\cmidrule(lr){4-5}
\cmidrule(lr){6-7}
Mask bank & ID & OOD & ID & OOD & ID & OOD \\
\midrule
$M$=1 & n/a & n/a & 0.124 {\footnotesize $\pm$0.0054} & 0.560 {\footnotesize $\pm$0.015} & 0.307 {\footnotesize $\pm$0.015} & 0.704 {\footnotesize $\pm$0.0019} \\
$M$=5 & 5.155 {\footnotesize $\pm$2.1} & 56.44 {\footnotesize $\pm$18} & 0.120 {\footnotesize $\pm$0.011} & 0.591 {\footnotesize $\pm$0.016} & 0.136 {\footnotesize $\pm$0.021} & 0.611 {\footnotesize $\pm$0.019} \\
$M$=20 & 1.619 {\footnotesize $\pm$0.25} & 20.58 {\footnotesize $\pm$0.41} & 0.108 {\footnotesize $\pm$0.0031} & 0.544 {\footnotesize $\pm$0.0024} & 0.109 {\footnotesize $\pm$0.0018} & 0.545 {\footnotesize $\pm$0.0072} \\
$M$=50 & 1.449 {\footnotesize $\pm$0.26} & 17.57 {\footnotesize $\pm$2.2} & 0.104 {\footnotesize $\pm$0.0066} & 0.533 {\footnotesize $\pm$0.013} & 0.104 {\footnotesize $\pm$0.0059} & 0.527 {\footnotesize $\pm$0.014} \\
$M$=100 & 1.405 {\footnotesize $\pm$0.27} & 16.65 {\footnotesize $\pm$1.7} & 0.104 {\footnotesize $\pm$0.0035} & 0.525 {\footnotesize $\pm$0.0066} & 0.104 {\footnotesize $\pm$0.0026} & 0.516 {\footnotesize $\pm$0.0047} \\
$M$=200 & 1.389 {\footnotesize $\pm$0.19} & 16.66 {\footnotesize $\pm$0.74} & 0.103 {\footnotesize $\pm$0.0094} & 0.533 {\footnotesize $\pm$0.0044} & 0.103 {\footnotesize $\pm$0.0094} & 0.525 {\footnotesize $\pm$0.0024} \\
\bottomrule
\end{tabular}%
\par\medskip
\begin{tabular}{lccccc}
\toprule
 &  &  & \multicolumn{2}{c}{Phys. E-drift} &  \\
\cmidrule(lr){4-5}
Mask bank & OOD $\alpha$ & \makecell{Var$_\mathrm{epi}$/Var$_\mathrm{alea}$\\ (OOD)} & ID & OOD & H-drift \\
\midrule
$M$=1 & n/a & n/a & 0.657 {\footnotesize $\pm$0.034} & 3.815 {\footnotesize $\pm$0.15} & 0.103 {\footnotesize $\pm$0.010} \\
$M$=5 & 0.590 {\footnotesize $\pm$0.14} & 1.620 {\footnotesize $\pm$0.79} & 0.704 {\footnotesize $\pm$0.052} & 3.894 {\footnotesize $\pm$0.046} & 0.104 {\footnotesize $\pm$0.0050} \\
$M$=20 & 0.766 {\footnotesize $\pm$0.0075} & 3.270 {\footnotesize $\pm$0.14} & 0.740 {\footnotesize $\pm$0.0026} & 4.026 {\footnotesize $\pm$0.070} & 0.108 {\footnotesize $\pm$0.0026} \\
$M$=50 & 0.802 {\footnotesize $\pm$0.026} & 4.108 {\footnotesize $\pm$0.68} & 0.766 {\footnotesize $\pm$0.017} & 3.966 {\footnotesize $\pm$0.026} & 0.106 {\footnotesize $\pm$0.0013} \\
$M$=100 & 0.836 {\footnotesize $\pm$0.0056} & 5.087 {\footnotesize $\pm$0.21} & 0.784 {\footnotesize $\pm$0.058} & 4.098 {\footnotesize $\pm$0.17} & 0.107 {\footnotesize $\pm$0.0012} \\
$M$=200 & 0.833 {\footnotesize $\pm$0.014} & 5.002 {\footnotesize $\pm$0.52} & 0.760 {\footnotesize $\pm$0.027} & 4.047 {\footnotesize $\pm$0.15} & 0.108 {\footnotesize $\pm$0.0019} \\
\bottomrule
\end{tabular}%
\end{table}

\subsection{Per-mask and mean-trajectory energy views}
\label{app:per-mask-mean-energy}

A methodological caveat accompanies Corollary~\ref{prop:per-mask}. The
corollary gives a trajectory interpretation and symplecticity
conditional on a fixed mask. It does not guarantee that the mean of
mask trajectories conserves energy, because averaging trajectories that
each live on a different energy shell is not itself a symplectic
operation. In the $1000$-step Spring Chain rollouts of
Appendix~\ref{app:energy}, the true-energy drift of the Fixed-mask MC
ensemble-mean trajectory reaches $0.89$ at $t=1000$ in distribution,
whereas its individual rollouts drift by $0.0552$. We therefore evaluate
energy only per sampled rollout, never on the ensemble-mean trajectory, and discuss the long-horizon
results in Appendix~\ref{app:energy}.

\subsection{Efficiency cost profile}
\label{app:efficiency-cost-profile}

Table~\ref{tab:efficiency} summarises the cost profile. Deep Ensembles are expensive accuracy references, while
fixed-mask dropout is the single-model trajectory-consistent uncertainty
mechanism.

\begin{table}[t]
\centering
\small
\setlength{\tabcolsep}{3pt}
\caption{Efficiency comparison on the Coupled Pendulum benchmark. Relative values are normalised to the deterministic HNN. The Deep Ensemble row is extrapolated from a directly measured deterministic member under a five-member parallel assumption and is separated as a reference row. The sample counts in this table serve the inference-cost profile only. The matched sample counts behind the reported accuracy, likelihood and decomposition metrics are given in Appendix~\ref{app:protocol-lock} and Table~\ref{tab:hparams-system}.}
\label{tab:efficiency}
\begin{tabular}{lcccccc}
\toprule
Method & Models & Samples & \makecell{Train\\ time} & \makecell{Infer\\ time} & Storage & \makecell{Decomp.\\ axes} \\
\midrule
Fresh-mask MC & 1 & 10 & 1.044 & 1.195 & 1.000 & no \\
Fixed-mask MC ($M$=100) & 1 & 100 & 1.050 & 1.295 & 1.000 & yes \\
Fixed-mask MC ($M$=200) & 1 & 200 & 1.049 & 1.528 & 1.000 & yes \\
Concrete & 1 & 10 & 1.274 & 1.330 & 1.031 & no \\
Variational & 1 & 10 & 1.077 & 1.260 & 1.573 & no \\
\noalign{\vskip 2.5pt}\hdashline[1pt/1pt]\noalign{\vskip 2.5pt}
\textit{Det. HNN} & 1 & 1 & 1.000 & 1.000 & 1.000 & no \\
\textit{Deep ens.\ $\times$5} & 5 & 5 & 5.000 & 5.000 & 5.000 & yes \\
\bottomrule
\end{tabular}%
\end{table}

\subsection{Hidden-parameter shift detection}
\label{app:hidden-param-detection}

We ask whether a model can notice that the system it observes has
silently changed. A Coupled Pendulum model is conditioned on a nominal
mass ratio $r_0$, while the observed trajectory is generated at a true
ratio $r_{\mathrm{true}}$. Cases with $r_{\mathrm{true}}=r_0$ are
negatives, mismatches are positives, and we report AUROC. The model
sees only a revealed prefix of $k$ observed steps. All
$r_{\mathrm{true}}$ share one pool of $50$ initial conditions from a
ratio-independent sampler, so at $k=0$ the model input is identical
across conditions. Both scores use $M=50$ samples per method. The
predictive-variance score is the variance of the forecasts launched
from the state at step $k$ and conditioned on $r_0$, averaged over the
remaining steps of a $T=60$ horizon and the state dimensions. The
prefix-drift score evaluates each sampled Hamiltonian $H_m$, conditioned
on $r_0$, on the observed states $t=0,\dots,k$ and takes its standard
deviation over $t$ relative to its mean, averaged over samples. No
integration is involved. Fixed-mask MC keeps one mask per sample along
the prefix. Fresh-mask MC is scored under its native sampling, a fresh
mask at every evaluation. We use $10$ seeds (42--51), paired two-sided
$t$-tests on per-seed AUROC and Holm correction within each family
(Table~\ref{tab:hidden-param-detection}).

As a leakage control, at $k=0$ the pooled predictive-variance
AUROC is $0.499$, inside the chance band $[0.43,0.57]$. Predictive
variance detects the shift only weakly for both schemes. For held-out
ratios at $r_0=1.0$ its seed-mean AUROC peaks at $0.641$ (Fixed-mask
MC) and $0.660$ (Fresh-mask MC), both at $k=10$. At the training-grid
anchors $r_0\in\{0.75,1.0,1.5\}$ with $k=2$--$10$ it stays between
$0.468$ and $0.573$, and no paired difference survives Holm. We regard
detection from predictive variance as an open problem.

The prefix-drift score detects the shift better, but the comparison is
mixed. At $r_0=0.75$ and $1.0$, Fixed-mask MC is significantly higher
for $k=2,3,5$ (at $k=2$, $0.794$ vs.\ $0.640$ and $0.856$ vs.\
$0.651$). The gap vanishes around $k=8$--$10$. At $r_0=1.5$
Fixed-mask MC is higher only at $k=2$, and Fresh-mask MC is higher for
$k\ge5$. The benefit is thus an early-detection effect on short
prefixes, not a uniform advantage.

Flagging anomalies or model change through violations of energy
conservation is not new~\citep{deluca2006collision}.
Our claim is limited to the link with the sampling scheme. A fixed mask
gives each sample one coherent $H_m$ whose drift along the observed
prefix can be read off directly. This benchmark is exploratory and
independent of the $\alpha$ claim of the main text.

\begin{table}[t]
\centering
\footnotesize
\setlength{\tabcolsep}{4pt}
\caption{Exploratory hidden-parameter shift detection on the Coupled Pendulum, reported as the AUROC for detecting that the true mass ratio $r_{\mathrm{true}}$ differs from the conditioning ratio $r_0$, given a revealed prefix of $k$ observed steps.}
\label{tab:hidden-param-detection}
\begin{tabular}{llccccc}
\toprule
 & & \multicolumn{5}{c}{Revealed prefix length $k$} \\
\cmidrule(lr){3-7}
$r_0$ & Method & 2 & 3 & 5 & 8 & 10 \\
\midrule
0.75 & Fixed-mask MC & 0.794 & 0.803 & 0.813 & 0.821 & 0.829 \\
 & Fresh-mask MC & 0.640 & 0.701 & 0.765 & 0.808 & 0.827 \\
 & $\Delta$ (Fixed $-$ Fresh) & 0.154$^{\dagger}$ & 0.103$^{\dagger}$ & 0.049$^{\dagger}$ & 0.013 & 0.003 \\
\midrule
1.0 & Fixed-mask MC & 0.856 & 0.838 & 0.817 & 0.797 & 0.811 \\
 & Fresh-mask MC & 0.651 & 0.705 & 0.767 & 0.810 & 0.830 \\
 & $\Delta$ (Fixed $-$ Fresh) & 0.204$^{\dagger}$ & 0.133$^{\dagger}$ & 0.050$^{\dagger}$ & $-$0.013 & $-$0.019 \\
\midrule
1.5 & Fixed-mask MC & 0.631 & 0.634 & 0.640 & 0.668 & 0.693 \\
 & Fresh-mask MC & 0.609 & 0.650 & 0.695 & 0.728 & 0.743 \\
 & $\Delta$ (Fixed $-$ Fresh) & 0.023$^{\dagger}$ & $-$0.016 & $-$0.055$^{\dagger}$ & $-$0.060$^{\dagger}$ & $-$0.049$^{\dagger}$ \\
\bottomrule
\end{tabular}
\par\smallskip
\begin{tabular}{lcc}
\toprule
Predictive-variance score & Fixed-mask MC & Fresh-mask MC \\
\midrule
Leakage control, $k=0$, $r_0=1.0$ (pooled over both methods) & \multicolumn{2}{c}{0.499} \\
Peak over $k\in\{1,2,5,10\}$, $r_0=1.0$ (held-out $r_{\mathrm{true}}$) & 0.641 ($k=10$) & 0.660 ($k=10$) \\
Range over $r_0\in\{0.75,1.0,1.5\}$ (training-grid $r_{\mathrm{true}}$), $k\in\{2,3,5,8,10\}$ & 0.468--0.572 & 0.483--0.573 \\
\bottomrule
\end{tabular}
\par\smallskip{\footnotesize The top block scores the per-sample Hamiltonian drift along the revealed prefix, with $r_{\mathrm{true}}$ over the six other training mass ratios. $\Delta$ is the mean paired per-seed difference Fixed-mask MC $-$ Fresh-mask MC, and $^{\dagger}$ marks Holm-adjusted $p<0.05$ (Holm over the five $k$ per anchor $r_0$).}
\end{table}

\FloatBarrier
\section{Full variance decomposition notes}
\label{app:decomp}

Table~\ref{tab:decomp} reports the
decomposition values used in the controlled comparison.
The decomposition evidence is carried by the variance components
themselves, $\Var_\epi$ for mask-conditioned model uncertainty,
$\Var_\alea$ for initial-condition sensitivity, and
$\alpha$ (Equation~\eqref{eq:totalvar}) for the epistemic fraction.

The important qualitative pattern is that Fixed-mask MC makes the
model-uncertainty axis visible on the Coupled Pendulum and Spring
Chain without retraining an ensemble. On the Coupled Pendulum, its
OOD epistemic component is larger than in the fresh-mask dropout rows,
which prevents the predictive variance from collapsing into an almost
purely aleatoric explanation. On the Spring Chain, Fixed-mask MC and
Variational dropout both allocate more variance to epistemic
uncertainty than Fresh-mask MC or Concrete dropout, while Fixed-mask MC
also retains the strongest conservation profile among the stochastic
methods.

The ID values in Table~\ref{tab:decomp} are included to make the
ID-to-OOD shift explicit. On the Coupled Pendulum, Fixed-mask MC moves
from $\alpha=0.203$ in distribution to $0.524$ OOD, while
Fresh-mask MC moves from $0.00753$ to $0.0326$, with about $19\times$
less variance on the mask axis
(Section~\ref{sec:coupled-pendulum-experiment}). On the Spring Chain,
Fixed-mask MC has a higher in-distribution epistemic fraction,
$\alpha=0.803$, and still increases to $0.833$ OOD, against
$0.0153$ to $0.0464$ for Fresh-mask MC. How far
$\alpha$ moves with a shift thus depends on where the
decomposition attributes model error (below), and we do not test it as an
OOD detector.

\paragraph{Where the model uncertainty is attributed.}
The difference between the two contracts is one of attribution. Under
fresh masks little variance remains on the mask axis, and the
validation fit widens the IC ensemble instead. At the fitted scale,
Fresh-mask MC on the Coupled Pendulum has $\Var_\alea=0.142$ (ID) and
$0.189$ (OOD), against $0.0798$ and $0.104$ for Fixed-mask MC, in line
with its larger $\hat\sigma$ ($0.331$ vs.\ $0.250$). At the true
$\sigma=0.1$ the IC term is nearly the same for both
($\Var_\alea=0.0131$ vs.\ $0.0128$ ID, $0.0182$ vs.\ $0.0170$ OOD),
while the mask axis still carries $\Var_\epi=0.00096$ vs.\ $0.0186$ ID
and $0.00627$ vs.\ $0.118$ OOD (seed means over the evaluation runs
behind the $\sigma=0.1$ columns of Table~\ref{tab:ic-noise-conventions}).
Model error that a fixed mask exposes on the mask axis is thus, under
fresh masks, absorbed into the replica ensemble and counted as
aleatoric. The likelihood at the true scale does not depend on this
attribution and favours Fixed-mask MC on both systems
(Table~\ref{tab:main}).

The TFIM extension verifies that the nested
mask-vs-initial-condition decomposition can be applied in latent
wavefunction dynamics. We use it as a conservative audit rather than as
the main decomposition evidence, because the Coupled Pendulum setting
provides the cleaner interpretable OOD axis.

\begin{table}[t]
\centering
\small
\setlength{\tabcolsep}{3pt}
\caption{Variance decomposition of the nested IC $\times$ mask predictive ensemble into aleatoric (IC-conditional) and epistemic (mask-conditional at fixed IC) components at the fitted IC-noise scale ($\hat\sigma$, $\hat\epsilon$) in and out of distribution, their OOD ratio, and the epistemic fraction $\alpha$. Deterministic models have no mask ensemble (epistemic terms are 0 or n/a by construction). Variance components have no preferred direction.}
\label{tab:decomp}
\begin{tabular}{lccccccc}
\toprule
 & \multicolumn{2}{c}{Var$_\mathrm{alea}$} & \multicolumn{2}{c}{Var$_\mathrm{epi}$} &  & \multicolumn{2}{c}{$\alpha$} \\
\cmidrule(lr){2-3}
\cmidrule(lr){4-5}
\cmidrule(lr){7-8}
Method & ID & OOD & ID & OOD & \makecell{Var$_\mathrm{epi}$/Var$_\mathrm{alea}$\\ (OOD)} & ID & OOD \\
\midrule
\multicolumn{8}{l}{\emph{Coupled pendulum}} \\
Fresh-mask MC & \makecell{0.142\\ {\footnotesize $\pm$ 0.0041}} & \makecell{0.189\\ {\footnotesize $\pm$ 0.012}} & \makecell{0.00108\\ {\footnotesize $\pm$ 5.1e-5}} & \makecell{0.00637\\ {\footnotesize $\pm$ 8.0e-4}} & \makecell{0.0337\\ {\footnotesize $\pm$ 0.0035}} & \makecell{0.00753\\ {\footnotesize $\pm$ 4.0e-4}} & \makecell{0.0326\\ {\footnotesize $\pm$ 0.0033}} \\
Concrete & \makecell{0.112\\ {\footnotesize $\pm$ 0.0032}} & \makecell{0.145\\ {\footnotesize $\pm$ 0.0071}} & \makecell{9.9e-4\\ {\footnotesize $\pm$ 6.6e-5}} & \makecell{0.00681\\ {\footnotesize $\pm$ 5.2e-4}} & \makecell{0.0469\\ {\footnotesize $\pm$ 0.0034}} & \makecell{0.00880\\ {\footnotesize $\pm$ 6.5e-4}} & \makecell{0.0448\\ {\footnotesize $\pm$ 0.0031}} \\
Variational & \makecell{0.156\\ {\footnotesize $\pm$ 0.023}} & \makecell{0.155\\ {\footnotesize $\pm$ 0.022}} & \makecell{0.0161\\ {\footnotesize $\pm$ 0.0059}} & \makecell{0.0425\\ {\footnotesize $\pm$ 0.014}} & \makecell{0.275\\ {\footnotesize $\pm$ 0.080}} & \makecell{0.0922\\ {\footnotesize $\pm$ 0.025}} & \makecell{0.213\\ {\footnotesize $\pm$ 0.051}} \\
Fixed-mask MC & \makecell{0.0798\\ {\footnotesize $\pm$ 0.0021}} & \makecell{0.104\\ {\footnotesize $\pm$ 0.0044}} & \makecell{0.0203\\ {\footnotesize $\pm$ 0.0022}} & \makecell{0.119\\ {\footnotesize $\pm$ 0.033}} & \makecell{1.135\\ {\footnotesize $\pm$ 0.29}} & \makecell{0.203\\ {\footnotesize $\pm$ 0.018}} & \makecell{0.524\\ {\footnotesize $\pm$ 0.066}} \\
\noalign{\vskip 2.5pt}\hdashline[1pt/1pt]\noalign{\vskip 2.5pt}
\textit{Deterministic} & \makecell{0.110\\ {\footnotesize $\pm$ 0.0021}} & \makecell{0.180\\ {\footnotesize $\pm$ 0.032}} & n/a & n/a & n/a & n/a & n/a \\
\textit{Deep ens. $\times$5} & \makecell{0.109\\ {\footnotesize (n=1)}} & \makecell{0.143\\ {\footnotesize (n=1)}} & \makecell{0.00206\\ {\footnotesize (n=1)}} & \makecell{0.123\\ {\footnotesize (n=1)}} & \makecell{0.856\\ {\footnotesize (n=1)}} & \makecell{0.0185\\ {\footnotesize (n=1)}} & \makecell{0.461\\ {\footnotesize (n=1)}} \\
\midrule
\multicolumn{8}{l}{\emph{Spring chain}} \\
Fresh-mask MC & \makecell{0.561\\ {\footnotesize $\pm$ 0.021}} & \makecell{0.571\\ {\footnotesize $\pm$ 0.023}} & \makecell{0.00871\\ {\footnotesize $\pm$ 5.5e-4}} & \makecell{0.0278\\ {\footnotesize $\pm$ 0.0016}} & \makecell{0.0487\\ {\footnotesize $\pm$ 0.0024}} & \makecell{0.0153\\ {\footnotesize $\pm$ 8.7e-4}} & \makecell{0.0464\\ {\footnotesize $\pm$ 0.0022}} \\
Concrete & \makecell{0.150\\ {\footnotesize $\pm$ 0.022}} & \makecell{0.150\\ {\footnotesize $\pm$ 0.022}} & \makecell{0.00482\\ {\footnotesize $\pm$ 8.3e-4}} & \makecell{0.0106\\ {\footnotesize $\pm$ 0.0024}} & \makecell{0.0710\\ {\footnotesize $\pm$ 0.013}} & \makecell{0.0312\\ {\footnotesize $\pm$ 0.0043}} & \makecell{0.0661\\ {\footnotesize $\pm$ 0.011}} \\
Variational & \makecell{0.271\\ {\footnotesize $\pm$ 0.086}} & \makecell{0.243\\ {\footnotesize $\pm$ 0.080}} & \makecell{0.0985\\ {\footnotesize $\pm$ 0.022}} & \makecell{0.173\\ {\footnotesize $\pm$ 0.041}} & \makecell{0.876\\ {\footnotesize $\pm$ 0.71}} & \makecell{0.281\\ {\footnotesize $\pm$ 0.11}} & \makecell{0.426\\ {\footnotesize $\pm$ 0.13}} \\
Fixed-mask MC & \makecell{0.0373\\ {\footnotesize $\pm$ 0.0011}} & \makecell{0.0374\\ {\footnotesize $\pm$ 0.0012}} & \makecell{0.155\\ {\footnotesize $\pm$ 0.024}} & \makecell{0.192\\ {\footnotesize $\pm$ 0.035}} & \makecell{5.150\\ {\footnotesize $\pm$ 1.0}} & \makecell{0.803\\ {\footnotesize $\pm$ 0.029}} & \makecell{0.833\\ {\footnotesize $\pm$ 0.028}} \\
\noalign{\vskip 2.5pt}\hdashline[1pt/1pt]\noalign{\vskip 2.5pt}
\textit{Deterministic} & \makecell{0.153\\ {\footnotesize $\pm$ 0.0085}} & \makecell{0.152\\ {\footnotesize $\pm$ 0.0085}} & n/a & n/a & n/a & n/a & n/a \\
\textit{Deep ens. $\times$5} & \makecell{0.111\\ {\footnotesize (n=1)}} & \makecell{0.107\\ {\footnotesize (n=1)}} & \makecell{0.00593\\ {\footnotesize (n=1)}} & \makecell{0.0400\\ {\footnotesize (n=1)}} & \makecell{0.372\\ {\footnotesize (n=1)}} & \makecell{0.0507\\ {\footnotesize (n=1)}} & \makecell{0.271\\ {\footnotesize (n=1)}} \\
\midrule
\multicolumn{8}{l}{\emph{TFIM (operator-structured backbone)}} \\
Fresh-mask MC & \makecell{6.4e-4\\ {\footnotesize $\pm$ 4.8e-4}} & \makecell{6.5e-4\\ {\footnotesize $\pm$ 4.8e-4}} & \makecell{6.5e-4\\ {\footnotesize $\pm$ 3.0e-5}} & \makecell{5.9e-4\\ {\footnotesize $\pm$ 3.7e-5}} & \makecell{1.319\\ {\footnotesize $\pm$ 0.69}} & \makecell{0.551\\ {\footnotesize $\pm$ 0.15}} & \makecell{0.527\\ {\footnotesize $\pm$ 0.16}} \\
Concrete & \makecell{0.00201\\ {\footnotesize $\pm$ 8.1e-4}} & \makecell{0.00202\\ {\footnotesize $\pm$ 8.1e-4}} & \makecell{5.0e-4\\ {\footnotesize $\pm$ 1.0e-4}} & \makecell{4.7e-4\\ {\footnotesize $\pm$ 1.3e-4}} & \makecell{0.257\\ {\footnotesize $\pm$ 0.085}} & \makecell{0.211\\ {\footnotesize $\pm$ 0.050}} & \makecell{0.201\\ {\footnotesize $\pm$ 0.055}} \\
Variational & \makecell{0.00785\\ {\footnotesize $\pm$ 3.3e-4}} & \makecell{0.00780\\ {\footnotesize $\pm$ 3.1e-4}} & \makecell{0.0118\\ {\footnotesize $\pm$ 7.8e-4}} & \makecell{0.0102\\ {\footnotesize $\pm$ 4.0e-4}} & \makecell{1.313\\ {\footnotesize $\pm$ 0.056}} & \makecell{0.599\\ {\footnotesize $\pm$ 0.013}} & \makecell{0.567\\ {\footnotesize $\pm$ 0.011}} \\
Fixed-mask MC & \makecell{0.00494\\ {\footnotesize $\pm$ 6.5e-4}} & \makecell{0.00480\\ {\footnotesize $\pm$ 6.4e-4}} & \makecell{0.0155\\ {\footnotesize $\pm$ 0.0017}} & \makecell{0.0160\\ {\footnotesize $\pm$ 0.0019}} & \makecell{3.402\\ {\footnotesize $\pm$ 0.68}} & \makecell{0.757\\ {\footnotesize $\pm$ 0.039}} & \makecell{0.768\\ {\footnotesize $\pm$ 0.034}} \\
\noalign{\vskip 2.5pt}\hdashline[1pt/1pt]\noalign{\vskip 2.5pt}
\textit{Deterministic} & \makecell{6.5e-4\\ {\footnotesize $\pm$ 3.8e-7}} & \makecell{6.5e-4\\ {\footnotesize $\pm$ 1.9e-6}} & \makecell{0\\ {\footnotesize $\pm$ 0}} & \makecell{0\\ {\footnotesize $\pm$ 0}} & \makecell{0\\ {\footnotesize $\pm$ 0}} & \makecell{0\\ {\footnotesize $\pm$ 0}} & \makecell{0\\ {\footnotesize $\pm$ 0}} \\
\bottomrule
\end{tabular}%
\end{table}

\subsection{Sensitivity to the IC-noise scale}
\label{app:ic-noise-sweep}
Table~\ref{tab:ic-noise-sweep} rescales the validation-fitted IC-noise
scale $\hat\sigma$ by $0$, $0.25$, $0.5$, $1$, $2$ and $4$ on the
Coupled Pendulum (seeds 42--44). At $\sigma=0$, $\Var_\alea$ is zero
for Fixed-mask MC and at most $3.5\times10^{-4}$ per mass ratio for Fresh-mask MC,
whose replicas draw independent fresh masks, so their mask means differ
by sampling noise ($\Var_\alea\approx\Var_\epi/50$, hence
$\alpha=0.980$). $\Var_\alea$ is non-decreasing in $\sigma$ for
every seed.

Out of distribution $\Var_\epi$ changes little with $\sigma$, from $0.1285$ to $0.1561$
($1.21\times$) for Fixed-mask MC between $0\times$
and $4\times$, and in distribution it rises from $0.0197$ to $0.0582$. Fixed-mask
MC exceeds Fresh-mask MC at every scale, split and seed, by
$17.7$--$20.3\times$ in seed means. The fraction $\alpha$, by
contrast, falls from $1$ at $\sigma=0$ to $0.095$ (Fixed-mask MC, OOD,
$4\times$). The decomposition is therefore operational and conditioned
on the chosen IC perturbation model. Absolute $\Var_\epi$ is less
sensitive to the IC-noise scale in these experiments.

The sweep fixes the mask and IC random seeds at $42$
for every run, whereas Table~\ref{tab:decomp} uses each run's own
seed. This changes which $50$ of the $200$ masks are evaluated, the IC
draws and $\hat\sigma$, so its values differ from Table~\ref{tab:decomp}.
For seed 42, where the seeds
coincide, the $\Var_\epi$ values agree exactly.

\paragraph{Ten seeds at the fitted scale.}
With seeds 42--51 at $1\times\hat\sigma$, Fixed-mask MC has higher
$\Var_\epi$ and lower $\Var_\alea$ than Fresh-mask MC in both splits
(Table~\ref{tab:effect-sizes-classical}, family (iii): $\Var_\epi$
$+0.0192$ $[0.0179,0.0205]$ ID and $+0.113$ $[0.0936,0.132]$ OOD,
$\Var_\alea$ $-0.0623$ $[-0.0646,-0.0598]$ ID and $-0.0846$
$[-0.0910,-0.0757]$ OOD, all $p_{\mathrm{Holm}}<0.05$).
$\Var_{\mathrm{total}}$ is lower in distribution ($-0.0431$
$[-0.0456,-0.0402]$), while the OOD difference ($+0.0281$
$[0.00475,0.0545]$) is not significant after Holm.
The effect is thus one of attribution, not a uniformly smaller
predictive variance.

\begin{table}[t]
\centering
\small
\setlength{\tabcolsep}{4pt}
\caption{Sensitivity of the variance decomposition to the IC-noise scale on the Coupled Pendulum, showing epistemic and aleatoric components and the epistemic fraction for Fixed-mask MC and Fresh-mask MC, in and out of distribution, at $0$--$4\times$ the validation-fitted scale. Seeds 42--44, $t=0$ excluded, descriptive (no tests).}
\label{tab:ic-noise-sweep}
\begin{tabular}{lllcccccc}
\toprule
 & & & \multicolumn{6}{c}{IC-noise scale (multiple of the fitted $\hat\sigma$)} \\
\cmidrule(lr){4-9}
Method & Split & Quantity & 0$\times$ & 0.25$\times$ & 0.5$\times$ & 1$\times$ & 2$\times$ & 4$\times$ \\
\midrule
Fixed-mask MC & ID & Var$_\mathrm{epi}$ & 0.0197 & 0.0198 & 0.0202 & 0.0219 & 0.0290 & 0.0582 \\
 &  & Var$_\mathrm{alea}$ & 0 & 0.0050 & 0.0202 & 0.0803 & 0.3167 & 1.228 \\
 &  & $\alpha$ & 1.000 & 0.797 & 0.501 & 0.215 & 0.084 & 0.045 \\
\cmidrule(lr){2-9}
 & OOD & Var$_\mathrm{epi}$ & 0.1285 & 0.1286 & 0.1289 & 0.1302 & 0.1349 & 0.1561 \\
 &  & Var$_\mathrm{alea}$ & 0 & 0.0067 & 0.0267 & 0.1055 & 0.4064 & 1.484 \\
 &  & $\alpha$ & 1.000 & 0.950 & 0.827 & 0.551 & 0.249 & 0.095 \\
\midrule
Fresh-mask MC & ID & Var$_\mathrm{epi}$ & 9.7e-4 & 9.8e-4 & 0.0010 & 0.0011 & 0.0015 & 0.0032 \\
 &  & Var$_\mathrm{alea}$ & 1.9e-5 & 0.0090 & 0.0358 & 0.1421 & 0.5564 & 2.143 \\
 &  & $\alpha$ & 0.980 & 0.098 & 0.027 & 0.008 & 0.003 & 0.001 \\
\cmidrule(lr){2-9}
 & OOD & Var$_\mathrm{epi}$ & 0.0071 & 0.0071 & 0.0071 & 0.0072 & 0.0074 & 0.0088 \\
 &  & Var$_\mathrm{alea}$ & 1.4e-4 & 0.0132 & 0.0516 & 0.1971 & 0.7152 & 2.463 \\
 &  & $\alpha$ & 0.980 & 0.350 & 0.121 & 0.035 & 0.010 & 0.004 \\
\bottomrule
\end{tabular}
\end{table}

\FloatBarrier
\section{Energy conservation across averaging modes}
\label{app:energy}

For stochastic Hamiltonian
models, the relevant conservation question depends on the averaging
mode. Each fixed mask defines its own Hamiltonian flow, whereas the
mean of several mask-conditioned trajectories need not lie on any
single energy shell.

\begin{table}[t]
\centering
\small
\setlength{\tabcolsep}{3pt}
\caption{Drift along the rollout. For the Coupled Pendulum and Spring Chain, drift of the model's own sampled Hamiltonian (self-consistency, not physical energy, see Table~\ref{tab:long-horizon-energy}) averaged over the rollout steps and at the final frame, rescored with the mask that produced each rollout. For TFIM, norm and energy drift of the predicted wavefunction (from Table~\ref{tab:tfim-main}).}
\label{tab:energy-current-summary}
\begin{tabular}{lcc}
\toprule
Method & \makecell{Mean\\ H-drift} & \makecell{Final\\ H-drift} \\
\midrule
\multicolumn{3}{l}{\emph{Coupled pendulum}} \\
Fresh-mask MC & 0.157 {\footnotesize $\pm$0.0076} & 0.179 {\footnotesize $\pm$0.0084} \\
Concrete & 0.124 {\footnotesize $\pm$0.0043} & 0.147 {\footnotesize $\pm$0.0060} \\
Variational & 0.530 {\footnotesize $\pm$0.12} & 0.645 {\footnotesize $\pm$0.16} \\
Fixed-mask MC & \textbf{0.00432} {\footnotesize $\pm$5.3e-5} & 0.00423 {\footnotesize $\pm$3.0e-4} \\
\noalign{\vskip 2.5pt}\hdashline[1pt/1pt]\noalign{\vskip 2.5pt}
\textit{Deterministic} & 0.00428 {\footnotesize $\pm$4.6e-5} & 0.00354 {\footnotesize $\pm$2.4e-4} \\
\textit{Deep ens. $\times$5} & 0.00431 {\footnotesize (n=1)} & 0.00359 {\footnotesize (n=1)} \\
\midrule
\multicolumn{3}{l}{\emph{Spring chain}} \\
Fresh-mask MC & 1.751 {\footnotesize $\pm$0.11} & 1.854 {\footnotesize $\pm$0.11} \\
Concrete & 1.732 {\footnotesize $\pm$0.21} & 1.761 {\footnotesize $\pm$0.27} \\
Variational & 4.111 {\footnotesize $\pm$0.58} & 4.739 {\footnotesize $\pm$0.64} \\
Fixed-mask MC & \textbf{0.108} {\footnotesize $\pm$0.0014} & 0.104 {\footnotesize $\pm$0.0047} \\
\noalign{\vskip 2.5pt}\hdashline[1pt/1pt]\noalign{\vskip 2.5pt}
\textit{Deterministic} & 0.106 {\footnotesize $\pm$3.3e-4} & 0.0791 {\footnotesize $\pm$0.0020} \\
\textit{Deep ens. $\times$5} & 0.106 {\footnotesize (n=1)} & 0.0774 {\footnotesize (n=1)} \\
\bottomrule
\end{tabular}%
\par\medskip
\begin{tabular}{lcc}
\toprule
Method & \makecell{Norm\\ drift} & \makecell{Energy\\ drift} \\
\midrule
\multicolumn{3}{l}{\emph{TFIM (operator-structured backbone)}} \\
Fresh-mask MC & 0.0371 {\footnotesize $\pm$0.0014} & \textbf{0.0994} {\footnotesize $\pm$0.0019} \\
Concrete & \textbf{0.0328} {\footnotesize $\pm$0.0057} & 0.107 {\footnotesize $\pm$0.017} \\
Variational & 0.291 {\footnotesize $\pm$0.051} & 0.726 {\footnotesize $\pm$0.10} \\
Fixed-mask MC & 0.146 {\footnotesize $\pm$0.041} & 0.299 {\footnotesize $\pm$0.086} \\
\noalign{\vskip 2.5pt}\hdashline[1pt/1pt]\noalign{\vskip 2.5pt}
\textit{Deterministic} & 0.0123 {\footnotesize $\pm$0.0048} & 0.0318 {\footnotesize $\pm$0.014} \\
\bottomrule
\end{tabular}%
\end{table}

\begin{figure}[t]
  \centering
  \includegraphics[width=0.98\textwidth]{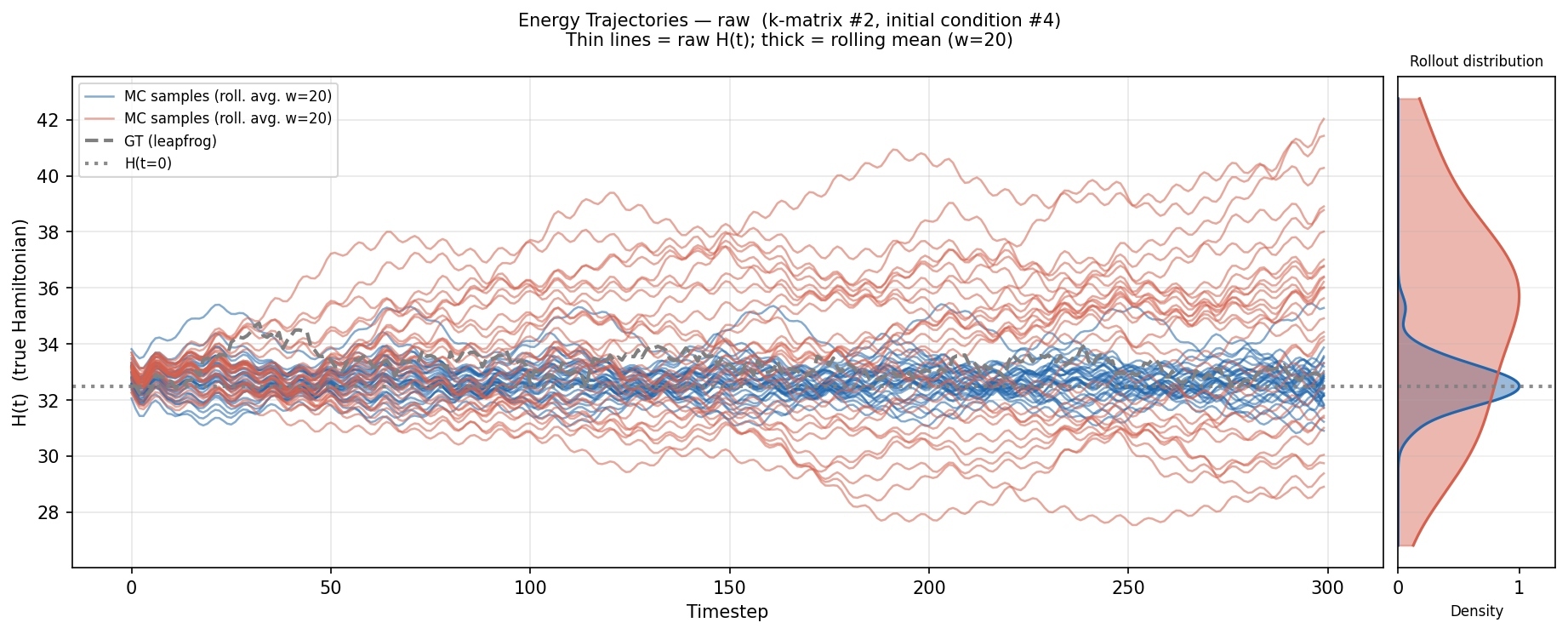}
  \caption{Example Spring Chain energy trajectories for stochastic
  rollouts. Thin curves show raw Hamiltonian traces and thick curves show
  rolling averages (blue Fixed-mask MC, red Fresh-mask MC). Fixed-mask MC keeps the sampled trajectories
  concentrated near the initial energy shell, while fresh-mask sampling
  produces visibly broader energy drift over the same rollout. This
  single-case visualisation complements the aggregate drift values in
  Table~\ref{tab:energy-current-summary}.}
  \label{fig:appendix-energy-rollout-trajectories}
\end{figure}

\paragraph{How to read the drift column.}
The H-drift entry should be read as a self-consistency measure of the
sampled Hamiltonian, not as physical energy conservation and
not as a replacement for OOD MSE or Gaussian NLL. Fixed-mask rows are
designed to conserve a sampled Hamiltonian along each rollout.
Fresh-mask rows can have competitive mean trajectories, but the
Hamiltonian sampled by the network changes inside a rollout, which is
the modelling-contract failure that motivates the method.
Table~\ref{tab:effect-sizes-classical} gives the paired differences in
physical energy drift at the evaluation horizon (Phys.\ E-drift, the
absolute drift $|E(z_T)-E(z_1)|$ of the true Hamiltonian from the first
predicted frame to the last step, averaged over masks and the full test
set).

\begin{figure}[t]
  \centering
  \includegraphics[width=0.98\textwidth]{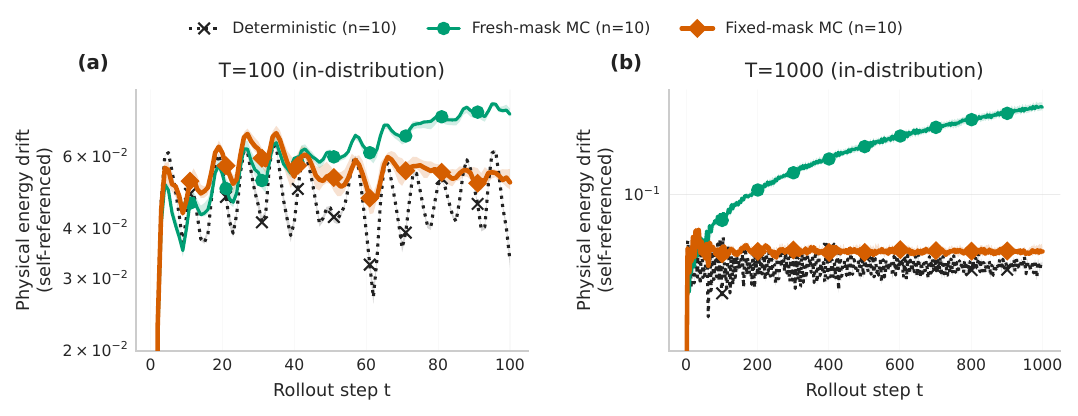}
  \caption{Spring-chain physical energy drift versus rollout step, in
  distribution. Drift is the true Hamiltonian along each predicted
  rollout relative to its first predicted frame, evaluated per sampled
  rollout and never on the ensemble-mean trajectory. Median and
  interquartile range over ten seeds. (a) $T=100$. (b) $T=1000$. Values at $t=100$
  and $t=1000$ are in Table~\ref{tab:long-horizon-energy}.}
  \label{fig:appendix-energy-horizon}
\end{figure}

\paragraph{Long-horizon physical energy.}
H-drift measures whether a rollout follows the Hamiltonian the network
sampled. It says nothing about the true energy. We therefore evaluate
the true Hamiltonian along each sampled rollout, relative to that
rollout's own first predicted frame and divided by its magnitude
(self-referenced and target-free),
for $T=1000$ steps with $10$ masks per stochastic arm on both classical
systems (Table~\ref{tab:long-horizon-energy} and
Figure~\ref{fig:appendix-energy-horizon}). On the Spring
Chain ($1200$ test cases per split) the per-rollout physical energy
error of Fresh-mask MC relative to Fixed-mask MC grows from $1.46\times$
at $t=100$ to $4.71\times$ at $t=1000$ in distribution, and from
$1.18\times$ to $3.46\times$ out of distribution (ten seeds, and at
$T=1000$ Fixed-mask MC is lower on 10/10 seeds, unadjusted paired $t$-test
$p=3\times10^{-11}$ and $4\times10^{-11}$). On the Coupled Pendulum (all
$1400$ in-distribution and $1200$ OOD test cases) the same ratio grows
from $0.82\times$ to $1.94\times$ in distribution and from $0.89\times$
to $1.88\times$ out of distribution (10/10 seeds at $T=1000$,
$p=1\times10^{-13}$ and $4\times10^{-9}$). Fixed-mask MC is slightly
worse at $t=100$ and overtakes Fresh-mask MC after about $t=200$ in
distribution and $t=400$ out of distribution. Four
caveats apply. In distribution the deterministic network still drifts
least (Fixed-mask MC has $1.15\times$ its drift at $T=1000$ on the
Spring Chain and $1.28\times$ on the Coupled Pendulum). Out of
distribution Fixed-mask MC is lower on the Spring Chain ($0.79\times$)
and not distinguishable from it on the Coupled Pendulum ($p=0.12$). At
the usual evaluation horizon the benefit is absent or reversed on the
Coupled Pendulum. Finally, this is not an accuracy claim. From
$t\approx400$ the ensemble-mean MSE of every arm is dominated by
dephasing, and energy is meaningful only along each sampled rollout,
not along the ensemble-mean trajectory (Appendix~\ref{app:per-mask-mean-energy}).

\begin{table}[p]
\centering
\small
\setlength{\tabcolsep}{3pt}
\caption{Long-horizon physical energy drift. Relative drift $|E(z_t)-E(z_1)|/|E(z_1)|$ of the true Hamiltonian along each sampled rollout at $t$=100 and $t$=1000 of 1000-step rollouts with 10 masks, mean $\pm$ sd over ten seeds. Ratios quoted in the text are means of per-seed ratios.}
\label{tab:long-horizon-energy}
\begin{tabular}{lcccc}
\toprule
 & \multicolumn{2}{c}{$T$=100} & \multicolumn{2}{c}{$T$=1000} \\
\cmidrule(lr){2-3}
\cmidrule(lr){4-5}
Method & ID & OOD & ID & OOD \\
\midrule
\multicolumn{5}{l}{\emph{Long horizon, Spring Chain (self-referenced physical drift, ten seeds)}} \\
Fresh-mask MC & 0.0770 {\footnotesize $\pm$0.0025} & 0.482 {\footnotesize $\pm$0.10} & 0.259 {\footnotesize $\pm$0.015} & 1.500 {\footnotesize $\pm$0.11} \\
Fixed-mask MC & 0.0531 {\footnotesize $\pm$0.0042} & 0.406 {\footnotesize $\pm$0.044} & 0.0552 {\footnotesize $\pm$0.0032} & 0.433 {\footnotesize $\pm$0.025} \\
\noalign{\vskip 2.5pt}\hdashline[1pt/1pt]\noalign{\vskip 2.5pt}
\textit{Deterministic} & 0.0329 {\footnotesize $\pm$0.0019} & 0.533 {\footnotesize $\pm$0.14} & 0.0479 {\footnotesize $\pm$0.0018} & 0.550 {\footnotesize $\pm$0.12} \\
\midrule
\multicolumn{5}{l}{\emph{Long horizon, Coupled Pendulum (self-referenced physical drift, ten seeds)}} \\
Fresh-mask MC & 0.0811 {\footnotesize $\pm$0.0020} & 0.463 {\footnotesize $\pm$0.048} & 0.186 {\footnotesize $\pm$0.0040} & 0.911 {\footnotesize $\pm$0.039} \\
Fixed-mask MC & 0.0995 {\footnotesize $\pm$0.0066} & 0.527 {\footnotesize $\pm$0.061} & 0.0963 {\footnotesize $\pm$0.0037} & 0.491 {\footnotesize $\pm$0.053} \\
\noalign{\vskip 2.5pt}\hdashline[1pt/1pt]\noalign{\vskip 2.5pt}
\textit{Deterministic} & 0.0656 {\footnotesize $\pm$0.0044} & 0.412 {\footnotesize $\pm$0.044} & 0.0752 {\footnotesize $\pm$0.0027} & 0.434 {\footnotesize $\pm$0.091} \\
\bottomrule
\end{tabular}%
\end{table}

\paragraph{Deep Ensembles.}
Deep Ensemble rows are included as reference estimates in
Table~\ref{tab:energy-current-summary}. They are useful as a compute-heavy
benchmark, but they are not part of the paired tests because the
paper's main comparison is
between single-model stochastic mechanisms.

\FloatBarrier
\section{Protocol lock and sanity checks}
\label{app:protocol-lock}

\paragraph{Validation and test horizons.}
Model selection uses the same rollout length as the reported
evaluation, so checkpoint choice and learning-rate scheduling are
aligned with the reported long-horizon metric.

\paragraph{Mask interpretation.}
The fixed-mask condition means one sampled mask index per trajectory,
held fixed across every leapfrog sub-step of that trajectory. Fresh-mask
baselines resample inside the rollout and are therefore not
interpreted as samples from a single Hamiltonian. Concrete and
Variational variants are only labelled fixed-mask when their
inference-time stochastic realisation is drawn once and reused across
the whole rollout. This consistency check is independent of the dropout
family and is the reason the main claim is about trajectory
consistency rather than a universal MC-dropout leaderboard.

\paragraph{TFIM coordinate convention.}
TFIM latent states are $z=\mathrm{concat}(q,p)$ for $\psi=q+ip$, and
the HNN rollout takes them in $[p,q]$ order. The transverse field
$\gctrl$ is a control input, not part of the dynamical state.

\paragraph{TFIM initial-condition grouping.}
When intended initial-condition (IC) metadata is present, train/validation/test selection
is performed by intended initial-state blocks before latent replicas
are flattened into the sample axis. This prevents leakage in which two
latent reconstructions of the same intended state appear in different
splits.

\paragraph{Energy and norm aggregation.}
Classical drift is reported in two forms, the drift of the model's own
sampled Hamiltonian (H-drift, a self-consistency measure) and the physical energy drift of the
true Hamiltonian along each sampled rollout. The main text uses the
H-drift column for readability and sends physical and long-horizon
drift to Appendix~\ref{app:energy}. TFIM reports both
norm drift and energy drift, because preserving the latent pure-state
norm is part of the modelling contract.

\paragraph{Matched sample counts.}
Sample counts are matched across the stochastic arms of a system.
On the Coupled Pendulum, OOD rollouts use $10$ MC
samples and the IC-ensemble metrics $50$ MC samples crossed with $20$
state-preparation replicas. On the Spring Chain, OOD metrics use $50$
MC samples and IC-ensemble metrics $50\times20$. On TFIM, state error
and drift use $10$ MC samples and IC-ensemble metrics $50\times20$
(Appendix~\ref{app:hparams}).

\paragraph{Statistical protocol.}
For every tested column we report the paired effect
size of Fixed-mask MC minus each comparator (Fresh-mask MC, Concrete,
Variational), the mean over the ten matched seeds 42--51 of the
difference of seed-level means, with a 95\% percentile bootstrap
confidence interval over seeds ($10{,}000$ resamples). Each difference
is tested with a two-sided paired $t$-test on the seed-level means, and
$p$-values are Holm-corrected within predefined families, separately for
each system: (i) accuracy and drift (MSE or state error, H-drift,
physical, norm and energy drift), (ii) likelihood and coverage (G-NLL
under both noise conventions and Cov90 error), and (iii) variance
decomposition ($\Var_\epi$, $\Var_\alea$ and
$\Var_{\mathrm{total}}=\Var_\epi+\Var_\alea$, in and out of
distribution). A family contains every comparator $\times$ column test
in it. The Coupled Pendulum, Spring Chain and TFIM are
separate systems. Seed pools and systems are never combined in one
correction. The
fitted noise scales and $\alpha$ are descriptive and untested. The
deterministic HNN is a reference row with an effect size but no test,
and the Deep Ensemble ($n=1$) is not tested. The ten-seed sample size
and this protocol were fixed in advance, and the analysis was run once
(Tables~\ref{tab:effect-sizes-classical}
and~\ref{tab:effect-sizes-tfim}). Results with three seeds
(Tables~\ref{tab:mask-bank-size} and~\ref{tab:ic-noise-sweep}) are descriptive and
carry no significance claims. The long-horizon energy $p$-values in
Appendix~\ref{app:energy} come from a separate paired analysis outside
these families and are reported unadjusted.

\begin{table}[p]
\centering
\small
\setlength{\tabcolsep}{3pt}
\caption{Paired effect sizes for the classical systems (Coupled Pendulum and Spring Chain), computed as Fixed-mask MC minus each comparator, with 95\% bootstrap CIs and Holm-adjusted significance marks. Columns are those of Tables~\ref{tab:main}, \ref{tab:ic-noise-conventions} and \ref{tab:decomp}, and Phys.\ E-drift is defined in Appendix~\ref{app:energy}.}
\label{tab:effect-sizes-classical}
\begin{tabular}{lccc}
\toprule
 & \multicolumn{2}{c}{MSE} &  \\
\cmidrule(lr){2-3}
Comparator & ID & OOD & H-drift \\
\midrule
\multicolumn{4}{l}{\emph{Coupled pendulum, family (i) accuracy and drift}} \\
Fresh-mask MC & \makecell{$-$0.00344\\ {\footnotesize [$-$0.00768, 0.00173]}} & \makecell{$-$0.0650\\ {\footnotesize [$-$0.107, $-$0.0317]}} & \makecell{$-$0.153\textsuperscript{*}\\ {\footnotesize [$-$0.157, $-$0.148]}} \\
Concrete & \makecell{$-$0.00201\\ {\footnotesize [$-$0.00570, 0.00197]}} & \makecell{0.00515\\ {\footnotesize [$-$0.0229, 0.0323]}} & \makecell{$-$0.120\textsuperscript{*}\\ {\footnotesize [$-$0.122, $-$0.117]}} \\
Variational & \makecell{$-$0.0958\textsuperscript{*}\\ {\footnotesize [$-$0.113, $-$0.0792]}} & \makecell{$-$0.0798\textsuperscript{*}\\ {\footnotesize [$-$0.113, $-$0.0459]}} & \makecell{$-$0.525\textsuperscript{*}\\ {\footnotesize [$-$0.593, $-$0.458]}} \\
\noalign{\vskip 2.5pt}\hdashline[1pt/1pt]\noalign{\vskip 2.5pt}
\textit{Deterministic (ref.)} & \makecell{$-$0.00520\\ {\footnotesize [$-$0.00828, $-$0.00206]}} & \makecell{$-$0.158\\ {\footnotesize [$-$0.228, $-$0.0977]}} & \makecell{3.7e-5\\ {\footnotesize [2.7e-6, 7.4e-5]}} \\
\midrule
\multicolumn{4}{l}{\emph{Spring chain, family (i) accuracy and drift}} \\
Fresh-mask MC & \makecell{$-$0.0404\textsuperscript{*}\\ {\footnotesize [$-$0.0686, $-$0.0134]}} & \makecell{$-$0.413\textsuperscript{*}\\ {\footnotesize [$-$0.459, $-$0.366]}} & \makecell{$-$1.643\textsuperscript{*}\\ {\footnotesize [$-$1.705, $-$1.581]}} \\
Concrete & \makecell{$-$0.0534\textsuperscript{*}\\ {\footnotesize [$-$0.0844, $-$0.0272]}} & \makecell{$-$0.360\textsuperscript{*}\\ {\footnotesize [$-$0.398, $-$0.321]}} & \makecell{$-$1.625\textsuperscript{*}\\ {\footnotesize [$-$1.761, $-$1.512]}} \\
Variational & \makecell{$-$1.108\textsuperscript{*}\\ {\footnotesize [$-$1.185, $-$1.039]}} & \makecell{$-$0.420\textsuperscript{*}\\ {\footnotesize [$-$0.446, $-$0.393]}} & \makecell{$-$4.003\textsuperscript{*}\\ {\footnotesize [$-$4.375, $-$3.706]}} \\
\noalign{\vskip 2.5pt}\hdashline[1pt/1pt]\noalign{\vskip 2.5pt}
\textit{Deterministic (ref.)} & \makecell{0.0841\\ {\footnotesize [0.0687, 0.101]}} & \makecell{$-$0.431\\ {\footnotesize [$-$0.490, $-$0.371]}} & \makecell{0.00112\\ {\footnotesize [2.2e-4, 0.00197]}} \\
\bottomrule
\end{tabular}%
\par\medskip
\begin{tabular}{lcc}
\toprule
 & \multicolumn{2}{c}{Phys. E-drift} \\
\cmidrule(lr){2-3}
Comparator & ID & OOD \\
\midrule
\multicolumn{3}{l}{\emph{Coupled pendulum, family (i) accuracy and drift}} \\
Fresh-mask MC & \makecell{0.0143\textsuperscript{*}\\ {\footnotesize [0.00659, 0.0215]}} & \makecell{0.0271\\ {\footnotesize [$-$0.0586, 0.105]}} \\
Concrete & \makecell{0.0191\textsuperscript{*}\\ {\footnotesize [0.0143, 0.0237]}} & \makecell{0.0884\\ {\footnotesize [0.0379, 0.140]}} \\
Variational & \makecell{$-$0.184\textsuperscript{*}\\ {\footnotesize [$-$0.219, $-$0.151]}} & \makecell{$-$0.581\textsuperscript{*}\\ {\footnotesize [$-$0.714, $-$0.477]}} \\
\noalign{\vskip 2.5pt}\hdashline[1pt/1pt]\noalign{\vskip 2.5pt}
\textit{Deterministic (ref.)} & \makecell{0.0301\\ {\footnotesize [0.0241, 0.0368]}} & \makecell{0.0161\\ {\footnotesize [$-$0.0804, 0.0933]}} \\
\midrule
\multicolumn{3}{l}{\emph{Spring chain, family (i) accuracy and drift}} \\
Fresh-mask MC & \makecell{$-$0.332\textsuperscript{*}\\ {\footnotesize [$-$0.354, $-$0.307]}} & \makecell{$-$0.529\textsuperscript{*}\\ {\footnotesize [$-$0.628, $-$0.424]}} \\
Concrete & \makecell{$-$0.119\textsuperscript{*}\\ {\footnotesize [$-$0.146, $-$0.0970]}} & \makecell{0.129\textsuperscript{*}\\ {\footnotesize [0.0712, 0.200]}} \\
Variational & \makecell{$-$2.678\textsuperscript{*}\\ {\footnotesize [$-$2.879, $-$2.505]}} & \makecell{$-$4.124\textsuperscript{*}\\ {\footnotesize [$-$4.761, $-$3.580]}} \\
\noalign{\vskip 2.5pt}\hdashline[1pt/1pt]\noalign{\vskip 2.5pt}
\textit{Deterministic (ref.)} & \makecell{0.129\\ {\footnotesize [0.112, 0.145]}} & \makecell{$-$0.882\\ {\footnotesize [$-$1.350, $-$0.504]}} \\
\bottomrule
\end{tabular}%
\par\smallskip{\footnotesize Cells give the mean paired difference Fixed-mask MC $-$ comparator and the 95\% bootstrap CI, and $^{*}$ marks Holm-adjusted $p<0.05$. The confidence intervals are not adjusted for multiplicity, so an interval can exclude zero while the Holm-adjusted test is not significant. Negative = Fixed-mask MC lower. Var$_\mathrm{total}$ is defined in Equation~\eqref{eq:totalvar}.}
\end{table}
\begin{table}[p]
\centering
\small
\setlength{\tabcolsep}{3pt}
\ContinuedFloat
\caption{Paired effect sizes for the classical systems (continued).}
\begin{tabular}{lcc}
\toprule
 & \multicolumn{2}{c}{G-NLL ($\hat\sigma$)} \\
\cmidrule(lr){2-3}
Comparator & ID & OOD \\
\midrule
\multicolumn{3}{l}{\emph{Coupled pendulum, family (ii) likelihood: G-NLL}} \\
Fresh-mask MC & \makecell{$-$0.0501\textsuperscript{*}\\ {\footnotesize [$-$0.0596, $-$0.0399]}} & \makecell{$-$0.524\textsuperscript{*}\\ {\footnotesize [$-$0.678, $-$0.384]}} \\
Concrete & \makecell{$-$0.0426\textsuperscript{*}\\ {\footnotesize [$-$0.0485, $-$0.0366]}} & \makecell{$-$1.063\textsuperscript{*}\\ {\footnotesize [$-$1.175, $-$0.944]}} \\
Variational & \makecell{$-$0.293\textsuperscript{*}\\ {\footnotesize [$-$0.342, $-$0.249]}} & \makecell{$-$0.0973\\ {\footnotesize [$-$0.311, 0.116]}} \\
\noalign{\vskip 2.5pt}\hdashline[1pt/1pt]\noalign{\vskip 2.5pt}
\textit{Deterministic (ref.)} & \makecell{$-$0.0487\\ {\footnotesize [$-$0.0537, $-$0.0441]}} & \makecell{$-$1.481\\ {\footnotesize [$-$1.697, $-$1.269]}} \\
\midrule
\multicolumn{3}{l}{\emph{Spring chain, family (ii) likelihood: G-NLL}} \\
Fresh-mask MC & \makecell{0.00911\\ {\footnotesize [$-$0.0668, 0.0950]}} & \makecell{7.001\textsuperscript{*}\\ {\footnotesize [6.388, 7.630]}} \\
Concrete & \makecell{$-$0.740\textsuperscript{*}\\ {\footnotesize [$-$0.843, $-$0.625]}} & \makecell{$-$3.605\textsuperscript{*}\\ {\footnotesize [$-$5.218, $-$2.062]}} \\
Variational & \makecell{$-$0.787\textsuperscript{*}\\ {\footnotesize [$-$1.021, $-$0.590]}} & \makecell{4.069\textsuperscript{*}\\ {\footnotesize [3.044, 5.103]}} \\
\noalign{\vskip 2.5pt}\hdashline[1pt/1pt]\noalign{\vskip 2.5pt}
\textit{Deterministic (ref.)} & \makecell{$-$0.382\\ {\footnotesize [$-$0.473, $-$0.287]}} & \makecell{$-$6.865\\ {\footnotesize [$-$7.862, $-$5.950]}} \\
\bottomrule
\end{tabular}%
\par\medskip
\begin{tabular}{lcc}
\toprule
 & \multicolumn{2}{c}{G-NLL ($\sigma$=0.1)} \\
\cmidrule(lr){2-3}
Comparator & ID & OOD \\
\midrule
\multicolumn{3}{l}{\emph{Coupled pendulum, family (ii) likelihood: G-NLL}} \\
Fresh-mask MC & \makecell{$-$0.587\textsuperscript{*}\\ {\footnotesize [$-$0.611, $-$0.560]}} & \makecell{$-$9.714\textsuperscript{*}\\ {\footnotesize [$-$10.30, $-$9.210]}} \\
Concrete & \makecell{$-$0.614\textsuperscript{*}\\ {\footnotesize [$-$0.636, $-$0.593]}} & \makecell{$-$8.614\textsuperscript{*}\\ {\footnotesize [$-$8.874, $-$8.331]}} \\
Variational & \makecell{$-$0.863\textsuperscript{*}\\ {\footnotesize [$-$0.975, $-$0.746]}} & \makecell{$-$3.031\textsuperscript{*}\\ {\footnotesize [$-$3.975, $-$2.164]}} \\
\noalign{\vskip 2.5pt}\hdashline[1pt/1pt]\noalign{\vskip 2.5pt}
\textit{Deterministic (ref.)} & \makecell{$-$0.855\\ {\footnotesize [$-$0.868, $-$0.839]}} & \makecell{$-$15.34\\ {\footnotesize [$-$16.32, $-$14.53]}} \\
\midrule
\multicolumn{3}{l}{\emph{Spring chain, family (ii) likelihood: G-NLL}} \\
Fresh-mask MC & \makecell{$-$4.247\textsuperscript{*}\\ {\footnotesize [$-$4.565, $-$3.929]}} & \makecell{$-$22.29\textsuperscript{*}\\ {\footnotesize [$-$22.91, $-$21.71]}} \\
Concrete & \makecell{$-$4.039\textsuperscript{*}\\ {\footnotesize [$-$4.201, $-$3.857]}} & \makecell{$-$28.90\textsuperscript{*}\\ {\footnotesize [$-$29.90, $-$27.71]}} \\
Variational & \makecell{$-$2.904\textsuperscript{*}\\ {\footnotesize [$-$3.155, $-$2.646]}} & \makecell{$-$5.873\textsuperscript{*}\\ {\footnotesize [$-$7.050, $-$4.591]}} \\
\noalign{\vskip 2.5pt}\hdashline[1pt/1pt]\noalign{\vskip 2.5pt}
\textit{Deterministic (ref.)} & \makecell{$-$4.081\\ {\footnotesize [$-$4.159, $-$4.004]}} & \makecell{$-$54.59\\ {\footnotesize [$-$56.24, $-$52.90]}} \\
\bottomrule
\end{tabular}%
\end{table}
\begin{table}[p]
\centering
\small
\setlength{\tabcolsep}{3pt}
\ContinuedFloat
\caption{Paired effect sizes for the classical systems (continued).}
\begin{tabular}{lcc}
\toprule
 & \multicolumn{2}{c}{Cov90 err ($\hat\sigma$)} \\
\cmidrule(lr){2-3}
Comparator & ID & OOD \\
\midrule
\multicolumn{3}{l}{\emph{Coupled pendulum, family (ii) likelihood: Cov90 error}} \\
Fresh-mask MC & \makecell{0.00121\\ {\footnotesize [$-$0.00260, 0.00496]}} & \makecell{$-$0.0207\\ {\footnotesize [$-$0.0362, $-$0.00481]}} \\
Concrete & \makecell{$-$0.00207\\ {\footnotesize [$-$0.00510, 0.00142]}} & \makecell{$-$0.0520\textsuperscript{*}\\ {\footnotesize [$-$0.0662, $-$0.0363]}} \\
Variational & \makecell{$-$0.0115\textsuperscript{*}\\ {\footnotesize [$-$0.0177, $-$0.00555]}} & \makecell{0.0292\\ {\footnotesize [0.00791, 0.0504]}} \\
\noalign{\vskip 2.5pt}\hdashline[1pt/1pt]\noalign{\vskip 2.5pt}
\textit{Deterministic (ref.)} & \makecell{$-$0.0300\\ {\footnotesize [$-$0.0338, $-$0.0268]}} & \makecell{$-$0.101\\ {\footnotesize [$-$0.118, $-$0.0828]}} \\
\midrule
\multicolumn{3}{l}{\emph{Spring chain, family (ii) likelihood: Cov90 error}} \\
Fresh-mask MC & \makecell{0.0646\textsuperscript{*}\\ {\footnotesize [0.0581, 0.0710]}} & \makecell{0.175\textsuperscript{*}\\ {\footnotesize [0.163, 0.185]}} \\
Concrete & \makecell{$-$0.0106\\ {\footnotesize [$-$0.0185, $-$0.00196]}} & \makecell{$-$0.0113\\ {\footnotesize [$-$0.0260, 0.00411]}} \\
Variational & \makecell{$-$0.0499\textsuperscript{*}\\ {\footnotesize [$-$0.0715, $-$0.0306]}} & \makecell{0.0793\textsuperscript{*}\\ {\footnotesize [0.0647, 0.0941]}} \\
\noalign{\vskip 2.5pt}\hdashline[1pt/1pt]\noalign{\vskip 2.5pt}
\textit{Deterministic (ref.)} & \makecell{$-$0.00723\\ {\footnotesize [$-$0.0128, $-$5.9e-4]}} & \makecell{$-$0.0602\\ {\footnotesize [$-$0.0698, $-$0.0512]}} \\
\bottomrule
\end{tabular}%
\par\medskip
\begin{tabular}{lcc}
\toprule
 & \multicolumn{2}{c}{Cov90 err ($\sigma$=0.1)} \\
\cmidrule(lr){2-3}
Comparator & ID & OOD \\
\midrule
\multicolumn{3}{l}{\emph{Coupled pendulum, family (ii) likelihood: Cov90 error}} \\
Fresh-mask MC & \makecell{$-$0.0783\textsuperscript{*}\\ {\footnotesize [$-$0.0818, $-$0.0748]}} & \makecell{$-$0.160\textsuperscript{*}\\ {\footnotesize [$-$0.178, $-$0.142]}} \\
Concrete & \makecell{$-$0.0826\textsuperscript{*}\\ {\footnotesize [$-$0.0869, $-$0.0789]}} & \makecell{$-$0.151\textsuperscript{*}\\ {\footnotesize [$-$0.168, $-$0.133]}} \\
Variational & \makecell{$-$0.130\textsuperscript{*}\\ {\footnotesize [$-$0.143, $-$0.117]}} & \makecell{$-$0.0700\textsuperscript{*}\\ {\footnotesize [$-$0.0956, $-$0.0441]}} \\
\noalign{\vskip 2.5pt}\hdashline[1pt/1pt]\noalign{\vskip 2.5pt}
\textit{Deterministic (ref.)} & \makecell{$-$0.149\\ {\footnotesize [$-$0.152, $-$0.145]}} & \makecell{$-$0.213\\ {\footnotesize [$-$0.230, $-$0.194]}} \\
\midrule
\multicolumn{3}{l}{\emph{Spring chain, family (ii) likelihood: Cov90 error}} \\
Fresh-mask MC & \makecell{$-$0.123\textsuperscript{*}\\ {\footnotesize [$-$0.134, $-$0.111]}} & \makecell{$-$0.114\textsuperscript{*}\\ {\footnotesize [$-$0.125, $-$0.105]}} \\
Concrete & \makecell{$-$0.131\textsuperscript{*}\\ {\footnotesize [$-$0.138, $-$0.123]}} & \makecell{$-$0.134\textsuperscript{*}\\ {\footnotesize [$-$0.143, $-$0.126]}} \\
Variational & \makecell{$-$0.182\textsuperscript{*}\\ {\footnotesize [$-$0.191, $-$0.172]}} & \makecell{$-$0.0497\textsuperscript{*}\\ {\footnotesize [$-$0.0615, $-$0.0355]}} \\
\noalign{\vskip 2.5pt}\hdashline[1pt/1pt]\noalign{\vskip 2.5pt}
\textit{Deterministic (ref.)} & \makecell{$-$0.174\\ {\footnotesize [$-$0.178, $-$0.170]}} & \makecell{$-$0.189\\ {\footnotesize [$-$0.197, $-$0.181]}} \\
\bottomrule
\end{tabular}%
\end{table}
\begin{table}[p]
\centering
\small
\setlength{\tabcolsep}{3pt}
\ContinuedFloat
\caption{Paired effect sizes for the classical systems (continued).}
\begin{tabular}{lccc}
\toprule
Comparator & Var$_\mathrm{epi}$ (ID) & Var$_\mathrm{alea}$ (ID) & Var$_\mathrm{total}$ (ID) \\
\midrule
\multicolumn{4}{l}{\emph{Coupled pendulum, family (iii) variance decomposition, ID}} \\
Fresh-mask MC & \makecell{0.0192\textsuperscript{*}\\ {\footnotesize [0.0179, 0.0205]}} & \makecell{$-$0.0623\textsuperscript{*}\\ {\footnotesize [$-$0.0646, $-$0.0598]}} & \makecell{$-$0.0431\textsuperscript{*}\\ {\footnotesize [$-$0.0456, $-$0.0402]}} \\
Concrete & \makecell{0.0193\textsuperscript{*}\\ {\footnotesize [0.0180, 0.0206]}} & \makecell{$-$0.0319\textsuperscript{*}\\ {\footnotesize [$-$0.0338, $-$0.0298]}} & \makecell{$-$0.0126\textsuperscript{*}\\ {\footnotesize [$-$0.0150, $-$0.0102]}} \\
Variational & \makecell{0.00421\\ {\footnotesize [8.0e-7, 0.00798]}} & \makecell{$-$0.0764\textsuperscript{*}\\ {\footnotesize [$-$0.0902, $-$0.0630]}} & \makecell{$-$0.0722\textsuperscript{*}\\ {\footnotesize [$-$0.0884, $-$0.0565]}} \\
\noalign{\vskip 2.5pt}\hdashline[1pt/1pt]\noalign{\vskip 2.5pt}
\textit{Deterministic (ref.)} & n/a & \makecell{$-$0.0306\\ {\footnotesize [$-$0.0323, $-$0.0288]}} & n/a \\
\midrule
\multicolumn{4}{l}{\emph{Spring chain, family (iii) variance decomposition, ID}} \\
Fresh-mask MC & \makecell{0.146\textsuperscript{*}\\ {\footnotesize [0.132, 0.160]}} & \makecell{$-$0.524\textsuperscript{*}\\ {\footnotesize [$-$0.536, $-$0.511]}} & \makecell{$-$0.378\textsuperscript{*}\\ {\footnotesize [$-$0.393, $-$0.363]}} \\
Concrete & \makecell{0.150\textsuperscript{*}\\ {\footnotesize [0.136, 0.164]}} & \makecell{$-$0.113\textsuperscript{*}\\ {\footnotesize [$-$0.125, $-$0.101]}} & \makecell{0.0370\textsuperscript{*}\\ {\footnotesize [0.0137, 0.0584]}} \\
Variational & \makecell{0.0564\textsuperscript{*}\\ {\footnotesize [0.0415, 0.0732]}} & \makecell{$-$0.234\textsuperscript{*}\\ {\footnotesize [$-$0.284, $-$0.183]}} & \makecell{$-$0.178\textsuperscript{*}\\ {\footnotesize [$-$0.229, $-$0.127]}} \\
\noalign{\vskip 2.5pt}\hdashline[1pt/1pt]\noalign{\vskip 2.5pt}
\textit{Deterministic (ref.)} & n/a & \makecell{$-$0.116\\ {\footnotesize [$-$0.121, $-$0.111]}} & n/a \\
\bottomrule
\end{tabular}%
\par\medskip
\begin{tabular}{lccc}
\toprule
Comparator & \makecell{Var$_\mathrm{epi}$\\ (OOD)} & \makecell{Var$_\mathrm{alea}$\\ (OOD)} & \makecell{Var$_\mathrm{total}$\\ (OOD)} \\
\midrule
\multicolumn{4}{l}{\emph{Coupled pendulum, family (iii) variance decomposition, OOD}} \\
Fresh-mask MC & \makecell{0.113\textsuperscript{*}\\ {\footnotesize [0.0936, 0.132]}} & \makecell{$-$0.0846\textsuperscript{*}\\ {\footnotesize [$-$0.0910, $-$0.0757]}} & \makecell{0.0281\\ {\footnotesize [0.00475, 0.0545]}} \\
Concrete & \makecell{0.112\textsuperscript{*}\\ {\footnotesize [0.0933, 0.132]}} & \makecell{$-$0.0411\textsuperscript{*}\\ {\footnotesize [$-$0.0449, $-$0.0376]}} & \makecell{0.0712\textsuperscript{*}\\ {\footnotesize [0.0500, 0.0927]}} \\
Variational & \makecell{0.0766\textsuperscript{*}\\ {\footnotesize [0.0565, 0.0968]}} & \makecell{$-$0.0504\textsuperscript{*}\\ {\footnotesize [$-$0.0645, $-$0.0367]}} & \makecell{0.0261\\ {\footnotesize [$-$2.4e-4, 0.0557]}} \\
\noalign{\vskip 2.5pt}\hdashline[1pt/1pt]\noalign{\vskip 2.5pt}
\textit{Deterministic (ref.)} & n/a & \makecell{$-$0.0755\\ {\footnotesize [$-$0.0942, $-$0.0582]}} & n/a \\
\midrule
\multicolumn{4}{l}{\emph{Spring chain, family (iii) variance decomposition, OOD}} \\
Fresh-mask MC & \makecell{0.164\textsuperscript{*}\\ {\footnotesize [0.145, 0.184]}} & \makecell{$-$0.534\textsuperscript{*}\\ {\footnotesize [$-$0.547, $-$0.520]}} & \makecell{$-$0.369\textsuperscript{*}\\ {\footnotesize [$-$0.390, $-$0.348]}} \\
Concrete & \makecell{0.182\textsuperscript{*}\\ {\footnotesize [0.161, 0.202]}} & \makecell{$-$0.113\textsuperscript{*}\\ {\footnotesize [$-$0.126, $-$0.0999]}} & \makecell{0.0685\textsuperscript{*}\\ {\footnotesize [0.0403, 0.0942]}} \\
Variational & \makecell{0.0192\\ {\footnotesize [$-$0.00508, 0.0414]}} & \makecell{$-$0.206\textsuperscript{*}\\ {\footnotesize [$-$0.251, $-$0.158]}} & \makecell{$-$0.186\textsuperscript{*}\\ {\footnotesize [$-$0.229, $-$0.147]}} \\
\noalign{\vskip 2.5pt}\hdashline[1pt/1pt]\noalign{\vskip 2.5pt}
\textit{Deterministic (ref.)} & n/a & \makecell{$-$0.114\\ {\footnotesize [$-$0.120, $-$0.109]}} & n/a \\
\bottomrule
\end{tabular}%
\end{table}

\begin{table}[p]
\centering
\small
\setlength{\tabcolsep}{3pt}
\caption{Paired effect sizes for the transverse-field Ising model, computed as Fixed-mask MC minus each comparator, with 95\% bootstrap CIs and Holm-adjusted significance marks. Columns are those of Tables~\ref{tab:tfim-main}, \ref{tab:tfim-noise-conventions} and \ref{tab:decomp} (TFIM block).}
\label{tab:effect-sizes-tfim}
\begin{tabular}{lcc}
\toprule
 & \multicolumn{2}{c}{State RMSE} \\
\cmidrule(lr){2-3}
Comparator & ID & OOD \\
\midrule
\multicolumn{3}{l}{\emph{TFIM, family (i) accuracy and drift}} \\
Fresh-mask MC & \makecell{0.0373\textsuperscript{*}\\ {\footnotesize [0.0334, 0.0415]}} & \makecell{0.00739\\ {\footnotesize [2.9e-5, 0.0147]}} \\
Concrete & \makecell{0.0311\textsuperscript{*}\\ {\footnotesize [0.0267, 0.0355]}} & \makecell{$-$7.3e-5\\ {\footnotesize [$-$0.0155, 0.0160]}} \\
Variational & \makecell{$-$0.0893\textsuperscript{*}\\ {\footnotesize [$-$0.0942, $-$0.0839]}} & \makecell{$-$0.0963\textsuperscript{*}\\ {\footnotesize [$-$0.103, $-$0.0889]}} \\
\noalign{\vskip 2.5pt}\hdashline[1pt/1pt]\noalign{\vskip 2.5pt}
\textit{Deterministic (ref.)} & \makecell{0.0386\\ {\footnotesize [0.0349, 0.0425]}} & \makecell{0.0281\\ {\footnotesize [0.0198, 0.0367]}} \\
\bottomrule
\end{tabular}%
\par\medskip
\begin{tabular}{lcc}
\toprule
Comparator & \makecell{Norm\\ drift} & \makecell{Energy\\ drift} \\
\midrule
\multicolumn{3}{l}{\emph{TFIM, family (i) accuracy and drift}} \\
Fresh-mask MC & \makecell{0.109\textsuperscript{*}\\ {\footnotesize [0.0856, 0.134]}} & \makecell{0.199\textsuperscript{*}\\ {\footnotesize [0.150, 0.250]}} \\
Concrete & \makecell{0.113\textsuperscript{*}\\ {\footnotesize [0.0890, 0.140]}} & \makecell{0.192\textsuperscript{*}\\ {\footnotesize [0.146, 0.238]}} \\
Variational & \makecell{$-$0.145\textsuperscript{*}\\ {\footnotesize [$-$0.185, $-$0.111]}} & \makecell{$-$0.427\textsuperscript{*}\\ {\footnotesize [$-$0.522, $-$0.340]}} \\
\noalign{\vskip 2.5pt}\hdashline[1pt/1pt]\noalign{\vskip 2.5pt}
\textit{Deterministic (ref.)} & \makecell{0.134\\ {\footnotesize [0.109, 0.160]}} & \makecell{0.267\\ {\footnotesize [0.213, 0.322]}} \\
\bottomrule
\end{tabular}%
\par\smallskip{\footnotesize Cells as in Table~\ref{tab:effect-sizes-classical}.}
\end{table}
\begin{table}[p]
\centering
\small
\setlength{\tabcolsep}{3pt}
\ContinuedFloat
\caption{Paired effect sizes for the transverse-field Ising model (continued).}
\begin{tabular}{lcc}
\toprule
 & \multicolumn{2}{c}{G-NLL ($\hat\epsilon$)} \\
\cmidrule(lr){2-3}
Comparator & ID & OOD \\
\midrule
\multicolumn{3}{l}{\emph{TFIM, family (ii) likelihood: G-NLL}} \\
Fresh-mask MC & \makecell{1.281\textsuperscript{*}\\ {\footnotesize [1.187, 1.361]}} & \makecell{$-$3.657\textsuperscript{*}\\ {\footnotesize [$-$5.042, $-$2.073]}} \\
Concrete & \makecell{0.944\textsuperscript{*}\\ {\footnotesize [0.876, 1.009]}} & \makecell{$-$1.521\\ {\footnotesize [$-$2.709, $-$0.443]}} \\
Variational & \makecell{$-$0.383\textsuperscript{*}\\ {\footnotesize [$-$0.416, $-$0.348]}} & \makecell{$-$0.649\textsuperscript{*}\\ {\footnotesize [$-$0.679, $-$0.616]}} \\
\noalign{\vskip 2.5pt}\hdashline[1pt/1pt]\noalign{\vskip 2.5pt}
\textit{Deterministic (ref.)} & \makecell{1.461\\ {\footnotesize [1.436, 1.486]}} & \makecell{$-$3.332\\ {\footnotesize [$-$6.778, $-$0.450]}} \\
\bottomrule
\end{tabular}%
\par\medskip
\begin{tabular}{lcc}
\toprule
 & \multicolumn{2}{c}{G-NLL ($\epsilon$=0.10)} \\
\cmidrule(lr){2-3}
Comparator & ID & OOD \\
\midrule
\multicolumn{3}{l}{\emph{TFIM, family (ii) likelihood: G-NLL}} \\
Fresh-mask MC & \makecell{1.013\textsuperscript{*}\\ {\footnotesize [0.975, 1.049]}} & \makecell{$-$4.594\textsuperscript{*}\\ {\footnotesize [$-$5.914, $-$3.002]}} \\
Concrete & \makecell{0.861\textsuperscript{*}\\ {\footnotesize [0.794, 0.927]}} & \makecell{$-$6.589\textsuperscript{*}\\ {\footnotesize [$-$9.599, $-$3.625]}} \\
Variational & \makecell{$-$0.731\textsuperscript{*}\\ {\footnotesize [$-$0.781, $-$0.679]}} & \makecell{$-$1.666\textsuperscript{*}\\ {\footnotesize [$-$1.726, $-$1.606]}} \\
\noalign{\vskip 2.5pt}\hdashline[1pt/1pt]\noalign{\vskip 2.5pt}
\textit{Deterministic (ref.)} & \makecell{1.145\\ {\footnotesize [1.105, 1.181]}} & \makecell{$-$9.578\\ {\footnotesize [$-$17.26, $-$3.147]}} \\
\bottomrule
\end{tabular}%
\end{table}
\begin{table}[p]
\centering
\small
\setlength{\tabcolsep}{3pt}
\ContinuedFloat
\caption{Paired effect sizes for the transverse-field Ising model (continued).}
\begin{tabular}{lcc}
\toprule
 & \multicolumn{2}{c}{Cov90 err ($\hat\epsilon$)} \\
\cmidrule(lr){2-3}
Comparator & ID & OOD \\
\midrule
\multicolumn{3}{l}{\emph{TFIM, family (ii) likelihood: Cov90 error}} \\
Fresh-mask MC & \makecell{0.0156\textsuperscript{*}\\ {\footnotesize [0.00853, 0.0225]}} & \makecell{$-$0.132\textsuperscript{*}\\ {\footnotesize [$-$0.177, $-$0.0774]}} \\
Concrete & \makecell{0.0126\\ {\footnotesize [0.00482, 0.0217]}} & \makecell{$-$0.0581\\ {\footnotesize [$-$0.100, $-$0.0157]}} \\
Variational & \makecell{0.0821\textsuperscript{*}\\ {\footnotesize [0.0771, 0.0860]}} & \makecell{$-$0.00276\\ {\footnotesize [$-$0.00995, 0.00341]}} \\
\noalign{\vskip 2.5pt}\hdashline[1pt/1pt]\noalign{\vskip 2.5pt}
\textit{Deterministic (ref.)} & \makecell{0.0703\\ {\footnotesize [0.0665, 0.0744]}} & \makecell{$-$0.107\\ {\footnotesize [$-$0.165, $-$0.0560]}} \\
\bottomrule
\end{tabular}%
\par\medskip
\begin{tabular}{lcc}
\toprule
 & \multicolumn{2}{c}{Cov90 err ($\epsilon$=0.10)} \\
\cmidrule(lr){2-3}
Comparator & ID & OOD \\
\midrule
\multicolumn{3}{l}{\emph{TFIM, family (ii) likelihood: Cov90 error}} \\
Fresh-mask MC & \makecell{0.0162\textsuperscript{*}\\ {\footnotesize [0.0130, 0.0195]}} & \makecell{$-$0.182\textsuperscript{*}\\ {\footnotesize [$-$0.201, $-$0.159]}} \\
Concrete & \makecell{0.0470\textsuperscript{*}\\ {\footnotesize [0.0389, 0.0550]}} & \makecell{$-$0.250\textsuperscript{*}\\ {\footnotesize [$-$0.280, $-$0.219]}} \\
Variational & \makecell{$-$0.0293\textsuperscript{*}\\ {\footnotesize [$-$0.0420, $-$0.0172]}} & \makecell{$-$0.180\textsuperscript{*}\\ {\footnotesize [$-$0.185, $-$0.174]}} \\
\noalign{\vskip 2.5pt}\hdashline[1pt/1pt]\noalign{\vskip 2.5pt}
\textit{Deterministic (ref.)} & \makecell{$-$0.0160\\ {\footnotesize [$-$0.0240, $-$0.00872]}} & \makecell{$-$0.243\\ {\footnotesize [$-$0.294, $-$0.197]}} \\
\bottomrule
\end{tabular}%
\end{table}
\begin{table}[p]
\centering
\small
\setlength{\tabcolsep}{3pt}
\ContinuedFloat
\caption{Paired effect sizes for the transverse-field Ising model (continued).}
\begin{tabular}{lccc}
\toprule
Comparator & Var$_\mathrm{epi}$ (ID) & Var$_\mathrm{alea}$ (ID) & Var$_\mathrm{total}$ (ID) \\
\midrule
\multicolumn{4}{l}{\emph{TFIM, family (iii) variance decomposition, ID}} \\
Fresh-mask MC & \makecell{0.0149\textsuperscript{*}\\ {\footnotesize [0.0139, 0.0159]}} & \makecell{0.00430\textsuperscript{*}\\ {\footnotesize [0.00394, 0.00462]}} & \makecell{0.0192\textsuperscript{*}\\ {\footnotesize [0.0181, 0.0202]}} \\
Concrete & \makecell{0.0150\textsuperscript{*}\\ {\footnotesize [0.0141, 0.0160]}} & \makecell{0.00293\textsuperscript{*}\\ {\footnotesize [0.00225, 0.00362]}} & \makecell{0.0180\textsuperscript{*}\\ {\footnotesize [0.0172, 0.0187]}} \\
Variational & \makecell{0.00377\textsuperscript{*}\\ {\footnotesize [0.00239, 0.00500]}} & \makecell{$-$0.00291\textsuperscript{*}\\ {\footnotesize [$-$0.00335, $-$0.00256]}} & \makecell{8.7e-4\\ {\footnotesize [$-$4.8e-4, 0.00218]}} \\
\noalign{\vskip 2.5pt}\hdashline[1pt/1pt]\noalign{\vskip 2.5pt}
\textit{Deterministic (ref.)} & \makecell{0.0155\\ {\footnotesize [0.0145, 0.0165]}} & \makecell{0.00429\\ {\footnotesize [0.00386, 0.00461]}} & \makecell{0.0198\\ {\footnotesize [0.0189, 0.0207]}} \\
\bottomrule
\end{tabular}%
\par\medskip
\begin{tabular}{lccc}
\toprule
Comparator & \makecell{Var$_\mathrm{epi}$\\ (OOD)} & \makecell{Var$_\mathrm{alea}$\\ (OOD)} & \makecell{Var$_\mathrm{total}$\\ (OOD)} \\
\midrule
\multicolumn{4}{l}{\emph{TFIM, family (iii) variance decomposition, OOD}} \\
Fresh-mask MC & \makecell{0.0154\textsuperscript{*}\\ {\footnotesize [0.0144, 0.0166]}} & \makecell{0.00415\textsuperscript{*}\\ {\footnotesize [0.00377, 0.00451]}} & \makecell{0.0196\textsuperscript{*}\\ {\footnotesize [0.0184, 0.0208]}} \\
Concrete & \makecell{0.0155\textsuperscript{*}\\ {\footnotesize [0.0145, 0.0167]}} & \makecell{0.00278\textsuperscript{*}\\ {\footnotesize [0.00215, 0.00343]}} & \makecell{0.0183\textsuperscript{*}\\ {\footnotesize [0.0172, 0.0194]}} \\
Variational & \makecell{0.00575\textsuperscript{*}\\ {\footnotesize [0.00462, 0.00706]}} & \makecell{$-$0.00300\textsuperscript{*}\\ {\footnotesize [$-$0.00343, $-$0.00270]}} & \makecell{0.00275\textsuperscript{*}\\ {\footnotesize [0.00149, 0.00418]}} \\
\noalign{\vskip 2.5pt}\hdashline[1pt/1pt]\noalign{\vskip 2.5pt}
\textit{Deterministic (ref.)} & \makecell{0.0160\\ {\footnotesize [0.0150, 0.0171]}} & \makecell{0.00415\\ {\footnotesize [0.00373, 0.00447]}} & \makecell{0.0201\\ {\footnotesize [0.0191, 0.0212]}} \\
\bottomrule
\end{tabular}%
\end{table}

\end{document}